\documentclass[11pt]{article}
\usepackage[margin=1in]{geometry}
\usepackage{amsmath,amssymb,amsthm,mathtools}
\usepackage{xcolor}
\usepackage{tikz}
\usetikzlibrary{arrows.meta}
\usepackage[colorlinks=true,linkcolor=blue,citecolor=blue]{hyperref}
\newtheorem{theorem}{Theorem}
\newtheorem{lemma}{Lemma}
\newtheorem{corollary}{Corollary}
\theoremstyle{definition}
\newtheorem{definition}{Definition}
\newtheorem{assumption}{Assumption}
\newtheorem{setting}{Setting}
\theoremstyle{remark}
\newtheorem{remark}{Remark}
\newcommand{\R}{\mathbb R}
\newcommand{\N}{\mathbb N}
\newcommand{\norm}[1]{\left\lVert#1\right\rVert}
\newcommand{\bu}{\mathbf{u}}
\newcommand{\bw}{\mathbf{w}}
\newcommand{\cC}{\mathcal C}
\newcommand{\bz}{\mathbf{z}}
\newcommand{\cM}{\mathcal M}
\newcommand{\cF}{\mathcal F}
\allowdisplaybreaks
\newcommand{\Z}{\mathbb Z}
\newcommand{\ReLU}{\mathrm{ReLU}}
\newcommand{\supp}{\operatorname{supp}}
\newcommand{\dist}{\operatorname{dist}}
\newcommand{\abs}[1]{\lvert#1\rvert}
\newcommand{\vv}{\vee}

\title{
	Multimodal Machine Learning Fusion: Error Analysis for Neural Networks with General Activation Functions and Local Spline Basis
}
\author{%
  Zecheng Zhang\textsuperscript{1}\hspace{1.4em}%
  Hao Liu\textsuperscript{2}\hspace{1.4em}%
  Yahong Yang\textsuperscript{3}\\[0.5em]
  \small\textsuperscript{1}Department of Applied and Computational Mathematics and Statistics,\\
  \small University of Notre Dame, Notre Dame, IN, USA\enspace
  {\footnotesize\href{mailto:zecheng.zhang.math@gmail.com}{\textcolor{black}{\texttt{zecheng.zhang.math@gmail.com}}}}\\
  \small\textsuperscript{2}\textit{Co-corresponding author}, Department of Mathematics,\\
  \small Hong Kong Baptist University, Hong Kong SAR, China\enspace
  {\footnotesize\href{mailto:haoliu@hkbu.edu.hk}{\textcolor{black}{\texttt{haoliu@hkbu.edu.hk}}}}%
  \\
  \small\textsuperscript{3}\textit{Co-corresponding author}, Department of Mathematics and Statistics,\\
  \small Binghamton University, Binghamton, NY, USA\enspace
  {\footnotesize\href{mailto:yyang66@binghamton.edu}{\textcolor{black}{\texttt{yyang66@binghamton.edu}}}}
}
\date{}

\begin{document}
	\maketitle
	
	\begin{abstract}
		Multimodal machine learning combines information from different
		sources to make predictions. 
        In many scientific applications such as PDE solving, the inputs are functions that may differ in both domain dimension and smoothness and jointly determine an output function, this system is formulated as the multi-input multi-operator learning where we use neural network to approximate this system.
        In this work, we investigate how these differences in input functions, output functions and operator affect the network size required for an accurate approximation and the generalization error of the learned operator.
		For Lipschitz operators with input classes bounded in $C^{s_i}([0,1]^{d_i})$, we construct a ReLU neural operator that encodes each input by local B-spline quasi-interpolation and combines the resulting features through tensor-product fusion.
		To achieve a uniform approximation error of at most $\varepsilon$, the construction uses $O(\varepsilon^{-d_i/s_i})$ point evaluations of input $i$ and at most $\exp\{C\varepsilon^{-\alpha_*}\log(2/\varepsilon)\}$ nonzero parameters, where $\alpha_*=\max_i d_i/s_i$.
		Thus, the largest dimension-to-smoothness ratio among the input modalities determines the leading exponent in the parameter bound.
		We further show that an empirical risk minimizer trained on noisy pointwise observations achieves an expected squared $L^2$ error of $O((\log\log n_1/\log n_1)^{2/\alpha_*})$, where $n_1$ is the number of independent outer samples in a hierarchical sampling scheme.
		Finally, we extend both results to a broader class of activation functions, including $\tanh$ and GELU, while preserving the order of the parameter bound and the generalization rate.
	\end{abstract}

\noindent\textbf{Keywords:} Multimodal machine learning,
multi-input multi operator learning, general activation functions.
	
	\section{Introduction}
	Multimodal machine learning combines inputs from different sources
	to perform one or more tasks.
	Each type of input is called a \emph{modality}. Models that combine
	information from several modalities to make a prediction are often
	called \emph{fusion models}~\cite{baltrusaitis2019multimodal}.
	One early example is the Tensor Fusion Network, which uses an outer
	product to capture interactions among language, acoustic, and visual
	features for sentiment analysis~\cite{zadeh2017tensorfusionnetworkmultimodal}.
	More recent transformer models use cross-attention to connect different
	modalities~\cite{tsai2019multimodal,xu2023multimodal,alayrac2022flamingo}.
	Tensor fusion and its low-rank variants~\cite{liu2018efficient} also
	remain useful in applications such as combining histological images
	and genomic data for survival prediction~\cite{chen2022pathomic}.
	
	Multimodal models play an important role in scientific machine
	learning.
	In particular, predicting a physical quantity often
	requires several inputs with very different mathematical properties.
	For example, the solution of a partial differential equation (PDE) may
	depend on the initial condition, the source term, the boundary conditions,
	and the geometry of the domain. 
	More generally speaking, the multimodal machine learning formulates the popular multi-input multi operator learning (MIMO) foundation model for science.
	
	Specifically, firstly, in (single) operator learning \cite{chen1995universal, lu2021learning,lin2023b, li2020fourier, hao2024newton, yang2026deeponet, yang2022approximation}, the goal is to approximate a mapping
	$G:U\to V$ between two function spaces, both of which are typically
	infinite-dimensional~\cite{lu2021learning,li2020fourier,kovachki2023neural}. 
	Many problems in
	computational mathematics admit this formulation.
	For example, given a
	PDE with fixed coefficients, source term, and boundary conditions, one
	may learn the mapping from the initial condition to the solution.
	In multifidelity operator learning, the network may approximate the
	mapping from a coarse-scale solution to a fine-scale
	solution~\cite{lu2022multifidelity,zhang2024bayesian, howard2023multifidelity}.
	
	Multi-input multi-operator (MIMO) learning extends single-operator
	learning with the goal of generalizing to physical systems unseen during
	training~\cite{sun2025towards, yang2024pde}.
	The early mathematical formulation of MIMO is
	of multi-operator learning (MOL), which was theoretically proposed and studied in \cite{back2002universal}.
	In this formulation, a function
	$w$ indexes an operator $G_w$, so that $G_w(u)=\cM(w)(u)$.
	More generally, several functions may jointly index an operator that
	itself takes several input functions yield the MIMO model \cite{yang2026generalization, jin2022mionet}. 
	Specifically, we consider
	\[
	M:U_1\times\cdots\times U_{N_{\rm in}}\longrightarrow V.
	\]
	For $1\le r<N_{\rm in}$, fixing the last $N_{\rm in}-r$ inputs selects
	an operator on $U_1\times\cdots\times U_r$. Varying these inputs gives
	a family of operators. 
	In particular, $M(u,w)=\cM(w)(u)$ recovers the
	indexed formulation.
	
	The numerical success of these models raises the question of how the
	approximation error depends on the input discretization and network size.
	Constructive approximation results have guided the design of neural
	operators. For example,
	the universal approximation theorem for continuous nonlinear operators
	in~\cite{chen1995universal} motivated DeepONet~\cite{lu2021learning}.
	Universal approximation results were also established for indexed
	families of operators~\cite{back2002universal} and single operator with
	multiple inputs~\cite{jin2022mionet}. 
	Subsequent work derived convergence rates for specific PDE operators~\cite{lanthaler2022error,deng2022approximation}
	and lower bounds on the number of parameters for broad classes of
	operators~\cite{lanthaler2025parametric}.
	The authors of~\cite{liu2026neural}
	studied neural scaling laws for general Lipschitz operator.
	Another class of deep neural operators uses encoders and decoders to
	represent input and output functions in finite-dimensional latent
	spaces~\cite{bhattacharya2021model,lanthaler2023operator,LYCZL2024, liu2025generalization, liu2024deep}.
	The approximation error then depends on both the choice of these
	representations and the accuracy of the learned mapping between them.
	
	For multi-input operator learning, the authors of~\cite{yang2026generalization}
	established approximation and generalization error estimates for neural
	networks with ReLU activation functions in Sobolev spaces.
	However, due to the use of global polynomial interpolation, the analysis
	requires additional smoothness assumptions on the input functions when
	higher-order Sobolev norms are considered and introduces additional
	logarithmic factors in the error estimates even in the $L^\infty$ norm.
	Moreover, the analysis is restricted to ReLU activation functions,
	which limits its applicability to more general multimodal machine
	learning models employing other activation functions.
	
	Our main contributions are as follows.
	We construct a ReLU neural operator that encodes each input separately
	by local B-spline quasi-interpolation and combines the resulting features
	through tensor-product fusion, as in the Tensor Fusion Network
	(TFN)~\cite{yang2026generalization}.
	For input modality $i$, let $d_i$ denote its domain dimension and $s_i$
	its smoothness. Under Assumptions~\ref{assumption_inputs}
	and~\ref{assumption_multi_input_operator}, the network approximates $M$
	with uniform error at most $\varepsilon$ using
	$N_i=O(\varepsilon^{-d_i/s_i})$ spline coefficients for input $i$
	and $N_v=O(\varepsilon^{-d_v/s_v})$ for the output.
	Each input encoding requires only $O(N_i)$ point evaluations
	(Remark~\ref{rem:explicit_spline_coefficients}).
	Theorem~\ref{theorem_mimo_main} and Remark~\ref{rem:tensor_formulation}
	give the following bound on the total number of nonzero parameters:
	\[
	K_{\rm tot}\le
	\exp\!\left\{C\left(\sum_{i=1}^{N_{\rm in}}\varepsilon^{-d_i/s_i}\right)
	\log(2/\varepsilon)\right\}
	\le \exp\!\left\{C'\varepsilon^{-\alpha_*}\log(2/\varepsilon)\right\},
	\quad \alpha_*:=\max_{1\le i\le N_{\rm in}}\frac{d_i}{s_i}.
	\]
	For a fixed number of inputs, the modalities with the largest
	dimension-to-smoothness ratio determine the leading exponent in this bound.

	The local B-spline construction also connects neural operator learning
	with the finite element method (FEM)~\cite{zhang2025finite,zhang2026numerical}.
	The ReLU networks that approximate the output B-splines vanish outside
	the supports of the corresponding splines. In particular, when $d_v=1$
	and $k_v=2$, the output basis functions are the standard $P_1$ finite
	element nodal basis functions on a uniform mesh, which ReLU networks
	can represent exactly (Definition~\ref{def:Sk} and
	Lemma~\ref{lemma_relu_approximation_to_spline}).

	We next show how the same ratio $\alpha_*$ governs the generalization
	bound for ReLU neural operators trained on noisy pointwise observations.
	Under hierarchical sampling, observations that share the same outer
	input can be dependent. Theorem~\ref{theorem_generalization_main} shows
	that, with $n_1$ independent outer samples, an empirical risk minimizer
	achieves an expected squared $L^2$ error of
	$O((\log\log n_1/\log n_1)^{2/\alpha_*})$.

	Finally, we extend both the approximation and generalization results
	to a broader class of activation functions, including $\tanh$ and GELU.
	We construct networks that approximate B-splines and explicitly bound
	their size and weight magnitudes. This construction preserves the order
	of the parameter bound for ReLU networks (Corollary~\ref{cor:ga_mol}).
	By tracking how the Lipschitz constant of the activation function enters
	the covering number bound, we obtain the same generalization rate
	(Corollary~\ref{thm:mol_gated_generalization}).

	The remainder of the paper is organized as follows.
	Section~\ref{sec:spline_preliminaries} introduces B-spline quasi-interpolation
	and its implementation with ReLU networks.
	Section~\ref{sec:single_approximation} develops approximation results for
	functionals and single operators, which we use in
	Section~\ref{sec:mimo_approximation} to construct approximations for
	indexed and multi-input operators.
	Section~\ref{sec:generalization_error} establishes the generalization
	bound under hierarchical sampling.
	Section~\ref{sec:general_activation} extends both the approximation
	and generalization results to a broader class of activation functions.
	Section~\ref{app:concentration_proofs} collects the lemmas
	and their proofs, and Section~\ref{sec:conclusion} concludes the paper.

	\section{Preliminaries on splines and ReLU approximation}
	\label{sec:spline_preliminaries}

	\begin{figure}[htbp]
		\centering
		\hypersetup{hidelinks}
		\definecolor{proofink}{HTML}{173956}
		\definecolor{proofteal}{HTML}{096760}
		\begin{tikzpicture}[
			x=1mm,y=-1mm,
			block/.style={rounded corners=2pt,align=center,font=\sffamily\footnotesize,
				minimum width=65mm,minimum height=7mm,inner sep=1.5pt},
			shared/.style={block,minimum width=145mm,draw=proofink!35,
				fill=proofink!4,text=proofink},
			step/.style={block,draw=#1!55,fill=#1!3,text=#1},
			result/.style={block,draw=#1,fill=#1,text=white},
			flow/.style={-{Stealth[length=1.45mm]},draw=#1,line width=.65pt,shorten >=.4pt}
			]
			\node[shared] (spline) at (0,0)
			{\textbf{Local B-spline quasi-interpolation}};
			\tikzset{extend/.style={flow=proofink,dash pattern=on 2pt off 1.5pt},
				basis/.style={step=proofink,minimum width=45mm,minimum height=10mm}}
			\node[basis] (function) at (-50,12.5)
			{\textbf{Function approximation}\\
				Lemma~\ref{lemma_new_function_by_spline_network}};
			\node[basis] (functional) at (0,12.5)
			{\textbf{Functional approximation}\\
				Lemma~\ref{lemma_functional}};
			\node[step=proofteal,minimum width=45mm,minimum height=10mm] (general) at (50,12.5)
			{\textbf{General activation $\varphi$}\\
				Grid weights and B-splines};
			\foreach \partnode in {function,functional}{
				\draw[flow=proofink] (\partnode.north |- spline.south) -- (\partnode.north);
			}
			\draw[flow=proofteal] (general.north |- spline.south) -- (general.north);
			\node[result=proofink] (one) at (-37.5,25)
			{\textbf{Theorem~\ref{theorem_single_operator}}\quad Single operator};
			\node[step=proofink] (family) at (-37.5,36)
			{\textbf{Corollary~\ref{lem:operators}}\quad Shared subnetworks for $\{G_w\}$};
			\node[result=proofink] (indexed) at (-37.5,47)
			{\textbf{Theorem~\ref{theorem_index_mol}}\quad Indexed operators};
			\node[result=proofink] (approx) at (-37.5,60)
			{\textbf{Theorem~\ref{theorem_mimo_main}}\quad Multi-input approximation};
			\draw[flow=proofink] (function.south) -- (function.south |- one.north);
			\draw[flow=proofink] ([xshift=-12mm]functional.south) -- ([xshift=25.5mm]one.north);
			\draw[extend] (one) -- (family);
			\draw[flow=proofink] (family) -- (indexed);
			\draw[flow=proofink,rounded corners=1.3mm] (functional.south) |- (indexed.east);
			\draw[extend] (indexed) -- node[right=1mm,font=\sffamily\scriptsize,text=proofink]
			{Induction on $N_{\rm in}$} (approx);
			\node[step=proofteal,minimum width=54mm,minimum height=13mm] (tensor) at (42,36)
			{\textbf{Tensor product error}\\
				Replace one factor at a time\\
				and sum the resulting errors.};
			\node[result=proofteal] (extension) at (37.5,60)
			{\textbf{Corollary~\ref{cor:ga_mol}}\quad Multi-input approximation};
			\draw[flow=proofteal] (general.south) -- (general.south |- tensor.north);
			\draw[flow=proofteal] (tensor.south) -- (tensor.south |- extension.north);
			\draw[flow=proofteal] (approx) -- (extension);
			\node[step=proofink] (cover) at (-37.5,71)
			{\textbf{ReLU covering number (Lemma~\ref{lem:mimo_covering_number})}};
			\node[step=proofteal] (entropy) at (37.5,71)
			{\textbf{$\varphi$-network covering number (Lemma~\ref{lem:mol_lipschitz_entropy})}};
			\node[shared] (split) at (0,82)
			{\textbf{Risk decomposition}\quad Empirical risk $\mathcal T_1$ and concentration $\mathcal T_2$ (Lemmas~\ref{lem:T1_bound} and~\ref{lem:T2_bound}).};
			\node[result=proofink] (risk) at (-37.5,93)
			{\textbf{Theorem~\ref{theorem_generalization_main}}\quad Generalization error};
			\node[result=proofteal] (generalrisk) at (37.5,93)
			{\textbf{Corollary~\ref{thm:mol_gated_generalization}}\quad Generalization error};
			\foreach \midnode/\boundnode/\endnode/\ink in
			{approx/cover/risk/proofink,extension/entropy/generalrisk/proofteal}{
				\draw[flow=\ink] (\midnode) -- (\boundnode);
				\draw[flow=\ink] (\boundnode.south) -- (\boundnode.south |- split.north);
				\draw[flow=\ink] (\endnode.north |- split.south) -- (\endnode.north);
			}
		\end{tikzpicture}
		\caption{Solid arrows show proof dependencies. Dashed arrows show extensions.}
		\label{fig:proof_dependencies}
	\end{figure}
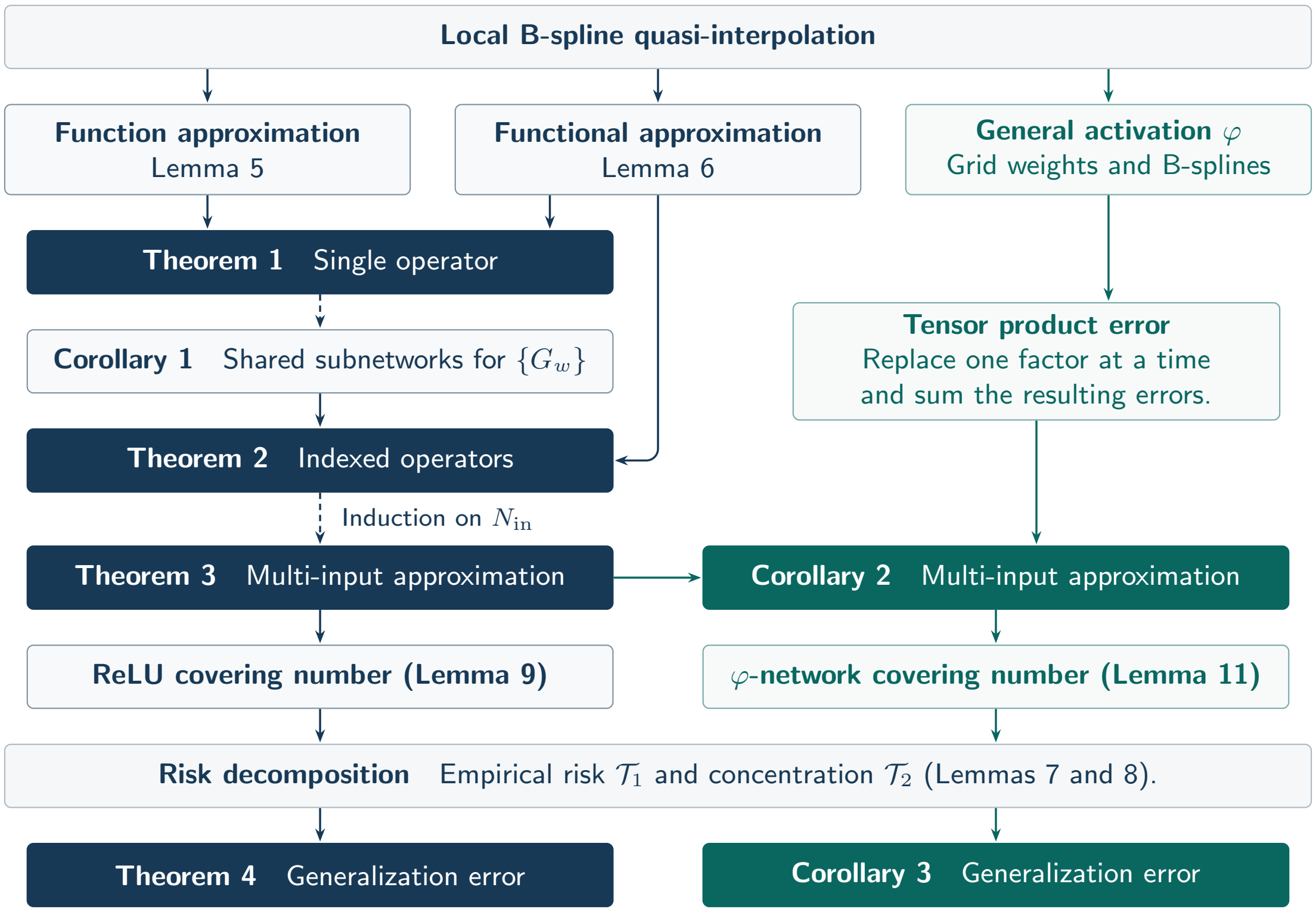
	
	\begin{definition}[ReLU]
		Let $\ReLU(x):=\max\{x,0\}$ for $x\in\R$. For vector inputs, $\ReLU$ is applied componentwise.
	\end{definition}
	
	\begin{definition}[Clipping network $\mathrm{Clip}_{(a,b)}$]
		For $a<b$, define
		\[
		\mathrm{Clip}_{(a,b)}(x):=\ReLU(x-a)-\ReLU(x-b).
		\]
		Then $\mathrm{Clip}_{(a,b)}(x)=0$ for $x\le a$, $\mathrm{Clip}_{(a,b)}(x)=x-a$ for $a\le x\le b$,
		and $\mathrm{Clip}_{(a,b)}(x)=b-a$ for $x\ge b$.
	\end{definition}

	\begin{definition}[Network class and terminology]
		Let $d_{\rm in},d_{\rm out},L,p,K$ be positive integers and let
		$\kappa,\zeta>0$. A function belongs to
		$\cF(d_{\rm in},d_{\rm out},L,p,K,\kappa,\zeta)$ if it is represented by
		a ReLU network with input dimension $d_{\rm in}$, output dimension
		$d_{\rm out}$, at most $L$ hidden layers with ReLU activation and an affine output layer, width at most $p$, at most
		$K$ nonzero weights and biases, all parameter magnitudes bounded by
		$\kappa$, and the output bounded in the maximum norm on $\R^{d_{\rm in}}$ by $\zeta$.
		The parameter count includes all nonzero entries of the layer
		weight matrices and all nonzero biases.
		\textcolor{black}{For scalar output and $p\ge d_{\rm in}$, a fully connected
		network has $O(Lp^2)$ parameter positions. The bound $K$ counts only
		the nonzero parameters and can be smaller.}
		Networks acting on an encoded input function
		are called \emph{modality networks}, and networks acting on the output
		location are called \emph{output networks}. Products of their outputs
		are taken in a multilinear readout, whose coefficients are counted separately.
		Lipschitz constants are denoted by $\Lambda_i$ or $\Lambda_f$;
		the symbols $L_i,p_i,K_i,\kappa_i,\zeta_i$ denote the size parameters of
		the input network class $\cF_i$.
		For real numbers $a,b$, we write $a\vv b := \max\{a,b\}$.
	\end{definition}
	
	\begin{assumption}\label{assumption_inputs}
		Let $N_{\rm in}$ be a positive integer. For $i=1,\ldots,N_{\rm in}$, let
		$U_i\subset C^{s_i}([0,1]^{d_i})$ be nonempty, where $d_i,s_i$ are
		positive integers, and assume
$\sup_{u_i\in U_i}\norm{u_i}_{C^{s_i}([0,1]^{d_i})}
		\le A_i<\infty.$
		Fix integer spline orders $k_i\ge\max\{2,s_i\}$.
		All function-space supremum norms below are taken on the corresponding
		full cubes.
	\end{assumption}

	\subsection{Approximation by spline atoms and ReLU networks}
	In this section, we introduce the cardinal B-spline and its approximation by the network.
	\begin{definition}[Cardinal spline $S_k$ and shifts/dilations]
		\label{def:Sk}
		For an integer $k\ge 2$, define the cardinal B-spline of order $k$ by 
		\begin{align}\label{eq:defSn}
			S_k(x) := \frac{1}{(k-1)!}\sum_{j=0}^k (-1)^j \binom{k}{j}\,\ReLU(x-j)^{\,k-1},
			\quad x\in\R.
		\end{align}
		Let $\ell\in\N\cup\{0\}$ and $t\in\R$. Define $h:=2^{-\ell}$ and define the shifted and scaled spline function as
		$S_{\ell,t,k}(x):=S_k\bigl(2^\ell(x-t)\bigr),\quad x\in\R.$
		For $d\in\N$, $\mathbf{x}=(x_1,\dots,x_d)\in\R^d$, and $\mathbf{t}=(t_1,\dots,t_d)\in\R^d$, define the tensor product spline on $\R^d$ by
		$S_{\ell,\mathbf{t},k}^d(\mathbf{x}):=\prod_{i=1}^d S_{\ell,t_i,k}(x_i).$
	\end{definition}
	
	\begin{remark}[Support and boundedness]
		The spline $S_k$ is supported on $[0,k]$ and satisfies $0\le S_k\le 1$.
		Consequently, \textcolor{black}{$0\le S_{\ell,\mathbf{t},k}^d\le1$ and
		$\supp(S_{\ell,\mathbf{t},k}^d)\subset\prod_{i=1}^d[t_i,t_i+kh]$.}
	\end{remark}

	The next lemma studies using network to approximate one spline basis.
	\begin{lemma}[ReLU approximation of $S_{\ell,\mathbf{t},k}^d$ on $\R^d$]
		\label{lemma_relu_approximation_to_spline}
		Fix $k,d\in\N$ with $k\ge 2$, $\ell\in\N\cup\{0\}$, and $\mathbf{t}=(t_1,\dots,t_d)\in\R^d$. Define
		$r:=k-1,
		h:=2^{-\ell},
		C_k:=\frac{2^k k^{r}}{r!}.$
		For any $\varepsilon\in(0,1)$, there exists a ReLU network $\widehat S_{\ell,\mathbf{t},k}^d \in \mathcal{F}(d,1,L_0,p_0,K_0,\kappa_0,\zeta_0)$
		such that
		\begin{align*}
			\|S_{\ell,\mathbf{t},k}^d-\widehat S_{\ell,\mathbf{t},k}^d\|_{L^\infty(\R^d)}
			\le\varepsilon, 0\le\widehat S_{\ell,\mathbf{t},k}^d\le1,
			\widehat S_{\ell,\mathbf{t},k}^d(\mathbf{x})=0,
			\text{ for }\mathbf{x}\notin\prod_{i=1}^d[t_i,t_i+kh].
		\end{align*}
		For fixed $d,k$, one may take
		\textcolor{black}{$L_0=O(\log\tfrac{2}{\varepsilon})$, \textcolor{black}{$p_0=O(1)$}, $K_0=O(\log\tfrac{2}{\varepsilon})$, \mbox{$\kappa_0=O(2^\ell(1+\norm{\mathbf{t}}_\infty))$}, $\zeta_0=1$.}
		The implicit constants depend only on $d,k$.
	\end{lemma}
	We give the proof in Section \ref{sec_proof_of_lemma_relu_approximation_to_spline}.
	\begin{remark}
		The approximating network vanishes outside the support box of the spline. For $d=1$ and $k=2$, the power and product networks are exact, so
		$\widehat S_{\ell,t,2}^1(x)=\ReLU(1-|x-(t+h)|/h)$.
		For $t=hm$, the nonzero restrictions to $[0,1]$ are precisely the
		$P_1$ finite element nodal basis functions on the uniform mesh. 
	\end{remark}

	\subsection{Spline quasi-interpolation on $[0,1]^d$}
	In this section, we will study the approximation to a function by network.
	We will use the spline interpolation as surrogates, hence will first review some classical spline approximation results.
	\begin{definition}
		\label{def_B_lm_notation}
		Fix $\ell\in\N\cup\{0\}$ and set $h:=2^{-\ell}$. For $\mathbf{m}\in\Z^d$ define $\mathbf{t}_{\mathbf{m}}:=h\mathbf{m}$ and
$B_{\ell,\mathbf{m}}(\mathbf{x}):=S^d_{\ell,\mathbf{t}_{\mathbf{m}},k}(\mathbf{x})=S^d_{\ell,h\mathbf{m},k}(\mathbf{x}).$
		Define a set of indices
$I_\ell := \{\mathbf{m}\in\Z^d:\ \supp(B_{\ell,\mathbf{m}})\cap [0,1]^d\neq\emptyset\}.$
	\end{definition}
	
	\begin{lemma}[Cardinality, overlap, and partition of unity]
		\label{lemma_I_l_estimate}
		There exist constants $C_I=C_I(d,k)>0$ and $J=J(d,k)>0$ such that for all $\ell\in\N\cup\{0\}$, $2^{\ell d}\le |I_\ell| \le C_I\,2^{\ell d}$. Moreover, one may take $J=(k+1)^d$, so that for each \textcolor{black}{$\mathbf{x}\in\R^d$},
$\bigl|\{\mathbf{m}=(m_1,\dots,m_d)\in I_\ell:\ \mathbf{x}\in\prod_{j=1}^d[hm_j,hm_j+kh]\}\bigr|\le (k+1)^d.$
		Finally,
		$\sum_{\mathbf{m}\in I_\ell} B_{\ell,\mathbf{m}}(\mathbf{x})=1, \forall \mathbf{x}\in[0,1]^d.$
	\end{lemma}
	The proof is given in Section \ref{sec_proof_of_lemma_I_l_estimate}.
	The next two lemmas are standard spline approximation results. See \cite{de1990quasiinterpolants, marzouk2024distribution} for the reference.
	\begin{lemma}[Stable local quasi-interpolant \cite{de1990quasiinterpolants, lyche1975local, marzouk2024distribution}]
		\label{lemma_de_boor}
		Fix integers $d\ge 1$ and $k\ge 2$. For each $\ell\in\N\cup\{0\}$ let $\{B_{\ell,\mathbf{m}}\}_{\mathbf{m}\in I_\ell}$ be as in Definition~\ref{def_B_lm_notation}.
		Then there exist linear functionals on $C([0,1]^d)$, requiring no derivative information,
		$\lambda_{\ell,\mathbf{m}}: C([0,1]^d)\to\R, \mathbf{m}\in I_\ell,$
		and sets $V_{\ell,\mathbf{m}}\subset[0,1]^d$ such that for every $f\in C([0,1]^d)$ the operator
		\begin{equation}\label{eqn_def_Ql}
			(Q_\ell f)(\mathbf{x}):=\sum_{\mathbf{m}\in I_\ell}\lambda_{\ell,\mathbf{m}}(f)\,B_{\ell,\mathbf{m}}(\mathbf{x}), \mathbf{x}\in[0,1]^d,
		\end{equation}
		is linear and satisfies:
		
		\begin{enumerate}
			\item \textbf{Locality.} There exists $c_1=c_1(d,k)>0$ such that for all $\mathbf{m}\in I_\ell$,
			\[
			f=g \ \text{on } V_{\ell,\mathbf{m}}\ \Longrightarrow\ \lambda_{\ell,\mathbf{m}}(f)=\lambda_{\ell,\mathbf{m}}(g),
			\quad
			V_{\ell,\mathbf{m}}\subset \{\mathbf{y}\in[0,1]^d:\ \dist(\mathbf{y},\supp(B_{\ell,\mathbf{m}}))\le c_1 h\}.
			\]
			
			\item \textbf{Stability.} There exists $C_\lambda=C_\lambda(d,k)>0$, independent of $\ell$, such that
			\begin{equation}\label{eqn_stab_Ql}
				\abs{\lambda_{\ell,\mathbf{m}}(f)}\le C_\lambda\,\sup_{\mathbf{y}\in V_{\ell,\mathbf{m}}}\abs{f(\mathbf{y})}
				\le C_\lambda\,\norm{f}_{L^\infty([0,1]^d)}.
			\end{equation}
			\item \textbf{Polynomial reproduction.} If $P$ is a polynomial
			of degree at most $k-1$ in each variable, then $Q_\ell P=P$ on $[0,1]^d$.
			
		\end{enumerate}
	\end{lemma}
	
	\begin{remark}[Explicit coefficients and network inputs]
		\label{rem:explicit_spline_coefficients}
		In the operator approximation results below, the coefficients
		$\lambda_{\ell_i,\mathbf{m}_i}(u_i)$ form the input vector of each modality
		network, so their evaluation must be specified. Classical discrete
		spline quasi-interpolants use finite linear combinations of point
		values; see \cite{de1990quasiinterpolants, lyche1975local}.
		In particular, the functionals in the preceding lemma
		can be chosen in the form
\begin{align*}
    		\lambda_{\ell,\mathbf{m}}(u)=\sum_{r=1}^{k^d}
		\beta_{\ell,\mathbf{m},r}u(\mathbf{x}_{\ell,\mathbf{m},r}),\quad
		\mathbf{x}_{\ell,\mathbf{m},r}\in[0,1]^d,\quad
		\sum_{r=1}^{k^d}|\beta_{\ell,\mathbf{m},r}|\le C(d,k),
\end{align*}
		with points and weights determined by the spline grid and order,
		independently of $u$ and its smoothness index $s$.
		For example, in one dimension put $p:=k-1$, $h:=2^{-\ell}$, and
		$c_m:=\min\{\max\{m,0\},2^\ell-1\}$. Define
$\lambda_{\ell,m}(u):=\sum_{j=0}^{p}\beta_{m,j}
		u\!\left(h\left(c_m+\frac jp\right)\right),$
		where the weights are the unique solution of the fixed Vandermonde
		system
		\[
		\sum_{j=0}^{p}\beta_{m,j}\left(\frac jp\right)^r
		=\frac{e_r(m+1-c_m,\ldots,m+p-c_m)}{\binom pr},
		\quad r=0,\ldots,p.
		\]
		Here $e_r$ is the elementary symmetric polynomial of degree $r$,
		with $e_0=1$. To verify polynomial reproduction, recall Marsden's identity
		$(y-t)^p=\sum_{m\in\Z} S_k(t-m)\prod_{j=1}^p(y-m-j).$
		Comparing the coefficients of $(y-c)^{p-r}$ gives the B-spline
		coefficient of $(t-c)^r$ at index $m$ as
		$e_r(m+1-c,\ldots,m+p-c)/\binom pr$.
		For the $m$-th functional, take $t=x/h$ and $c=c_m$.
		The Vandermonde system gives the correct coefficient for each
		$(x/h-c_m)^r$, $0\le r\le p$, and hence for all polynomials
		of degree at most $p$ by linearity.
		The weights can therefore be
		precomputed, and all sampling points lie in $[0,1]$, including at
		the boundary. Since $m-c_m$ takes only finitely many values depending
		on $k$, their absolute sums are uniformly bounded. Taking tensor
		products gives the stated $k^d$-point formula in dimension $d$,
		with the locality, stability, and polynomial reproduction properties
		of Lemma~\ref{lemma_de_boor}.
		
		Thus, if $N_i=|I_{\ell_i}|$, at most $k_i^{d_i}N_i$ distinct point
		values are sufficient to compute the entire coefficient vector by
		a known fixed linear map; shared sampling points may reduce this
		number. The factor $k_i^{d_i}$ depends only on the dimension and
		spline order, not separately on $s_i$, the resolution, or the target
		accuracy. For fixed $d_i,k_i$, replacing the coefficient count by
		the required point-sample count therefore leaves the powers of the
		accuracy in the network estimates unchanged. If $k_i$ is chosen as
		a function of $s_i$, this factor depends on $s_i$ through that choice.
		The approximation rate for this construction is given in the next
		lemma, Lemma~\ref{lemma_spline_approx}, for every $1\le s\le k$.
	\end{remark}
	
	\begin{lemma}[Spline approximation rate \cite{de1990quasiinterpolants, lyche1975local, marzouk2024distribution}]
		\label{lemma_spline_approx}
		Fix $s\in\N$ with $1\le s\le k$ and let $f\in C^s([0,1]^d)$.
		Let $Q_\ell$ be as in Lemma~\ref{lemma_de_boor}.
		Then there exists $C_Q=C_Q(d,k,s)>0$, independent of $\ell$ and $f$, such that for $h:=2^{-\ell}$,
		\[
		\|f-Q_\ell f\|_{L^\infty([0,1]^d)}\le C_Q\,h^s\,\|f\|_{C^s([0,1]^d)}.
		\]
	\end{lemma}

	The following lemma gives the ReLU approximation to $f\in C^s([0,1]^d)$ with splines as the surrogate.
	
	\begin{lemma}[Function approximated by Splines]		
		\label{lemma_new_function_by_spline_network}
		Fix integers $d\ge1$, $k\ge2$, and $s\in\N$ with $1\le s\le k$.
		Let $A\ge0$ and let $f\in C^s([0,1]^d)$ satisfy
		$\norm{f}_{C^s([0,1]^d)}\le A$.
		Assume $Q_\ell$ is a spline quasi-interpolant as in Lemma~\ref{lemma_spline_approx}.
		Let $C_Q$ be the constant in Lemma~\ref{lemma_spline_approx},
		let $C_I$ be the constant in Lemma~\ref{lemma_I_l_estimate},
		and let $C_\lambda$ be the stability constant in \eqref{eqn_stab_Ql}.
		For any $\varepsilon\in(0,1)$, there exist a nonnegative integer $\ell$,
		an index set $I_\ell$ as in Definition~\ref{def_B_lm_notation} with $N:=|I_\ell|$,
		and a ReLU network
		$\mathcal N_\varepsilon\in\cF(d,1,L_\varepsilon,p_\varepsilon,K_\varepsilon,\kappa_\varepsilon,\zeta_\varepsilon)$
		such that $ \norm{\mathcal N_\varepsilon-f}_{L^\infty([0,1]^d)}\le\varepsilon.$
		One may choose
		\begin{equation}\label{eq:ell_choice_where}
			\ell:=\min\left\{j\in\N\cup\{0\}:
			C_QA2^{-js}\le\frac{\varepsilon}{2}\right\},
		\end{equation}
		and then $N\le C_N\left[1+\left(\frac{A}{\varepsilon}\right)^{d/s}\right]\textcolor{black}{=O(\varepsilon^{-d/s})},$
		where $C_N$ depends only on $d,k,s,C_Q,C_I$.
		Set $\tau_\varepsilon:=\frac{\varepsilon}{2(k+1)^d(1\vv C_\lambda A)}$.
		Moreover, $\mathcal N_\varepsilon$ can be chosen in the form
		$ \mathcal N_\varepsilon(\mathbf{x})
		:=\sum_{\mathbf{m}\in I_\ell}\lambda_{\ell,\mathbf{m}}(f)\widehat B_{\ell,\mathbf{m}}(\mathbf{x}),$
		where the networks $\widehat B_{\ell,\mathbf{m}}:\R^d\to[0,1]$ satisfy
$\norm{B_{\ell,\mathbf{m}}-\widehat B_{\ell,\mathbf{m}}}_{L^\infty(\R^d)}
			\le\tau_\varepsilon,$
		\textcolor{black}{and $\supp(\widehat B_{\ell,\mathbf{m}})
		\subset\prod_{i=1}^d[hm_i,hm_i+kh]$, where $h:=2^{-\ell}$.}
		Each scalar network $\widehat B_{\ell,\mathbf{m}}$ belongs to a network class
		$\cF(d,1,L_0,p_0,K_0,\kappa_0,\zeta_0)$ with
		\textcolor{black}{$L_0=O(\log\tfrac{2}{\tau_\varepsilon})=O(\log\tfrac{2}{\varepsilon})$, $p_0=O(1)$, $K_0=O(\log\tfrac{2}{\tau_\varepsilon})=O(\log\tfrac{2}{\varepsilon})$, \mbox{$\kappa_0=O(2^\ell)=O(\varepsilon^{-1/s})$}, $\zeta_0=1$.}
		The full network satisfies
		\begin{equation}\label{eq:Lpk_where}
			\color{black}
			\begin{gathered}
				L_\varepsilon=O(\log\tfrac{2}{\tau_\varepsilon})=O(\log\tfrac{2}{\varepsilon}), p_\varepsilon=O(N)=O(\varepsilon^{-d/s}), \zeta_\varepsilon=O(1\vv C_\lambda A)=O(1),\\
				K_\varepsilon=O(N\log\tfrac{2}{\tau_\varepsilon})=O(\varepsilon^{-d/s}\log\tfrac{2}{\varepsilon}), \kappa_\varepsilon=O(2^\ell+C_\lambda A)=O(\varepsilon^{-1/s}).
			\end{gathered}
		\end{equation}
		The level $\ell$ and the networks $\widehat B_{\ell,\mathbf{m}}$
		can be chosen simultaneously for all $f$ with $\norm{f}_{C^s}\le A$.
		\textcolor{black}{The implicit constants in the network estimates before substitution
		depend only on $d,k$. Those in the final bounds in terms of $\varepsilon$
		may also depend on $s,A$.}
	\end{lemma}
	We give the proof in Section \ref{sec_proof_of_lemma_function}.
	The reconstruction using the spline basis will create a new space. In this section, we define some enlarged function spaces.
	For input $i$, write $C_{I,i},C_{\lambda,i},C_{Q,i}$ for the constants
	in Lemmas~\ref{lemma_I_l_estimate}, \ref{lemma_de_boor}, and~\ref{lemma_spline_approx} with $(d,s,k)=(d_i,s_i,k_i)$.
	Write $Q_{\ell_i},I_{\ell_i},B_{\ell_i,\mathbf{m}_i}$, and
	$\lambda_{\ell_i,\mathbf{m}_i}$ for this input's spline approximation,
	index set, spline functions, and coefficient functionals.
	The subscript $\ell_i$ identifies both the input space and its
	resolution; two equal numerical resolutions may therefore refer
	to different spline systems.
	
	\begin{definition}[Enlarged input modality]\label{definition_enlarged_space_U}
		For each input modality $i$, let $A_i$ be the fixed bound on
		$\norm{u_i}_{C^{s_i}}$ in Assumption~\ref{assumption_inputs}, and let
		$C_{\lambda,i}=C_\lambda(d_i,k_i)$ be the coefficient stability
		constant in Lemma~\ref{lemma_de_boor}, so that
		$|\lambda_{\ell_i,\mathbf{m}_i}(u)|\le C_{\lambda,i}\norm{u}_\infty,
		u\in C([0,1]^{d_i}),$
		uniformly in $\ell_i$ and $\mathbf{m}_i$. Set
		$		R_i:=\max\{1,A_i,C_{\lambda,i}A_i\},
		\widetilde U_i:=
		\{u_i\in C([0,1]^{d_i}):\norm{u_i}_\infty\le R_i\}.$
		The radius $R_i$ depends only on $A_i,d_i,k_i$ and the fixed
		choice of quasi-interpolant. In particular, $R_i$ is independent
		of $\varepsilon$, the functional accuracy $\delta$, and the spline level $\ell_i$;
		the enlarged space $\widetilde U_i$ is fixed throughout.
		Let $Q_{\ell_i}$ be a spline approximation for $u_i\in U_i$ as in Lemma \ref{lemma_de_boor}.
		Define $I_{\ell_i}$ as in Definition \ref{def_B_lm_notation}, and for any nonnegative integer $\ell_i$ and
		$\bz=(z_{\mathbf{m}_i})_{\mathbf{m}_i\in I_{\ell_i}}
		\in[-R_i,R_i]^{|I_{\ell_i}|}$, define
		$		\mathcal R_{\ell_i}\bz
		:=\sum_{\mathbf{m}_i\in I_{\ell_i}}z_{\mathbf{m}_i}B_{\ell_i,\mathbf{m}_i}.$
		Coefficient stability and the partition of unity imply
		$ U_i\subset\widetilde U_i, 
		Q_{\ell_i}u_i\in\widetilde U_i \text{ for any } u_i\in U_i,
		\mathcal R_{\ell_i}\bz\in\widetilde U_i.$
	\end{definition}
	
	\begin{assumption}[Operator on the enlarged domain]\label{assumption_multi_input_operator}
		Let $d_v,s_v$ be positive integers and let
		$V\subset C^{s_v}([0,1]^{d_v})$ satisfy
		$\sup_{v\in V}\norm{v}_{C^{s_v}([0,1]^{d_v})}\le A_v<\infty.$
		Fix an integer $k_v\ge\max\{2,s_v\}$.
		Assume that the operator on $U_1\times\cdots\times U_{N_{\rm in}}$ extends to
$	M:\widetilde U_1\times\cdots\times\widetilde U_{N_{\rm in}}
		\longrightarrow V.$
		For each $i$, assume that there exists $\Lambda_i\ge0$ such that
		\begin{equation}\label{eq:extended_lipschitz}
			\norm{M(u_1,\ldots,u_i,\ldots,u_{N_{\rm in}})
				-M(u_1,\ldots,\widetilde u_i,\ldots,u_{N_{\rm in}})}_\infty
			\le \Lambda_i\norm{u_i-\widetilde u_i}_\infty, \text{ for all }  u_i,\widetilde u_i\in\widetilde U_i,
		\end{equation}
		and all fixed
		$u_j\in\widetilde U_j$, $j\ne i$. The same symbol $M$ denotes the
		operator and its extension.
	\end{assumption}
	
	For the output space, 
	we define the spline approximation and use the standard notations as in Lemma \ref{lemma_de_boor}, \ref{lemma_I_l_estimate}:
	$Q_{\ell_v},I_{\ell_v},B_{\ell_v,\mathbf{m}},\lambda_{\ell_v,\mathbf{m}}$.
	We also write $C_{I,v},C_{\lambda,v},C_{Q,v}$ for the
	constants in Lemmas~\ref{lemma_I_l_estimate}, \ref{lemma_de_boor}, and~\ref{lemma_spline_approx} with
	$(d,s,k)=(d_v,s_v,k_v)$. 
	Moreover,
$\lambda_{\ell_i,\mathbf{m}_i}:C([0,1]^{d_i})\to\R,
	\quad
	\lambda_{\ell_v,\mathbf{m}}:C([0,1]^{d_v})\to\R$
	are the corresponding coefficient functionals.

	\section{Approximation of functionals and single operators}
	\label{sec:single_approximation}
	In this section, we will study the approximation to a functional and a single operator, a key step to study the MIMO.
	\begin{definition}
		\label{definition_functional}
		Let $U$ satisfy Assumption~\ref{assumption_inputs}, and let
		$\widetilde U$ and $R$ be as in Definition~\ref{definition_enlarged_space_U} (with $N_{\rm in}=1$ and the subscript $i$ omitted).
		Let $\Lambda\ge0$, $B\ge1$, and define the family of functionals
		\[
		\mathcal H:=\left\{f:\widetilde U\to\R:
		|f(u)|\le B,\quad
		|f(u)-f(\widetilde u)|
		\le \Lambda\norm{u-\widetilde u}_\infty
		\text{ for all }u,\widetilde u\in\widetilde U\right\}.
		\]
	\end{definition}
	
	\begin{lemma}[Functional results]
		\label{lemma_functional}
		Let us assume Assumption \ref{assumption_inputs} and let $\widetilde{U}, \mathcal{H}, R$ be as in Definition \ref{definition_functional}.
		Let $\delta\in(0,1)$ be arbitrary.
		Let $Q_{\ell}$ be the spline approximation in
		Lemma~\ref{lemma_spline_approx}, where $\ell$ is the smallest nonnegative
		integer satisfying
		$ (1\vv\Lambda)C_{Q}A2^{-\ell s}\le\delta/2.$
		Write $N:=|I_{\ell}|$. Then
		\begin{equation}\label{eq:functional_counts}
			N\le C_u\left[1+
			\left(\frac{(1\vv\Lambda)A}{\delta}\right)^{d/s}\right]
			=O(\delta^{-d/s}).
		\end{equation}
		Set
		\[
		H:=\left(\left\lceil
		\frac{6R(1\vv\Lambda)\sqrt{N}}{\delta}\right\rceil+1\right)^{N}
		\le\left(\frac{CR(1\vv\Lambda)\sqrt{N}}{\delta}\right)^{N}
		=\exp\!\left\{O\!\left(\delta^{-d/s}
		\log\frac{2}{\delta}\right)\right\}.
		\]
		There exist functions
		$\{u_{r}\}_{r=1}^{H}\subset\widetilde U$, a network class
		$ \cF_u:=\cF(N,1,L,p,K,\kappa,\zeta),$
		and networks
		$\{p_{r}:\R^{N}\to[0,1]\}_{r=1}^{H}\subset\cF_u$
		whose sizes satisfy
		{
		\begin{equation}\label{eq:functional_sizes}
			\color{black}
			\begin{gathered}
				L=O(\log(2N)\log\tfrac{6NBH}{\delta})=O(\delta^{-d/s}\log^2\tfrac{2}{\delta}), p=O(N)=O(\delta^{-d/s}), \zeta=1,\\
				K=O(N\log(2N)\log\tfrac{6NBH}{\delta})=O(\delta^{-2d/s}\log^2\tfrac{2}{\delta}), \kappa=O(NBH/\delta)=\exp\{O(\delta^{-d/s}\log\tfrac{2}{\delta})\}.
			\end{gathered}
		\end{equation}}
		The functions $u_{r}$, a spline approximation $Q_{\ell}$ to $u$ as in Lemma \ref{lemma_de_boor}, and networks $p_{r}$ may be chosen
		the same for every $f\in\mathcal H$.
		For every such $f$, define
$f_{\boldsymbol{\theta}}(\bz):=
			\sum_{r=1}^{H}f(u_{r})p_{r}(\bz),\quad \bz\in\R^N,\qquad
			\bu:=
			\bigl(\lambda_{\ell,\mathbf{m}}(u)\bigr)_{\mathbf{m}\in I_{\ell}},$
		where $\lambda_{\ell,\mathbf{m}}$ are the functionals on $u$ as in Lemma \ref{lemma_de_boor}.
		Then $\bu\in[-R,R]^{N}$ for $u\in U$, and the following hold:
		\begin{equation}\label{eq:functional_stability}
			\color{black}
			\sup_{u\in U}|f(u)-f_{\boldsymbol{\theta}}(\bu)|\le\delta, \sup_{\bz\in[-R,R]^N}|f(\mathcal R_{\ell}\bz)-f_{\boldsymbol{\theta}}(\bz)|\le\frac{\delta}{2}, \sup_{\bz\in\R^N}\sum_{r=1}^H p_r(\bz)\le1+\frac{\delta}{4B}\le1+B^{-1}.
		\end{equation}
		More precisely, the functions may be chosen as
		$u_{r}=\mathcal R_{\ell}\bz_{r}$, where
		$\{\bz_{r}\}_{r=1}^{H}\subset[-R,R]^{N}$ are the
		vertices of the uniform grid with $\lceil 6R(1\vv\Lambda)\sqrt{N}/\delta\rceil$ subintervals in each coordinate.
		The constant $C_u$ depends only on $d,s,k$, while $C$ and
		the implicit constants in \eqref{eq:functional_sizes}
		before substituting the bounds for $N$ and $H$
		are absolute.
		The implicit constants in the final bounds expressed
		in terms of $\delta$ may depend on $d,s,k,A,R,\Lambda,B$,
		but are independent of $\delta$.
	\end{lemma}
	The proof is given in Section \ref{sec_functional_proof}.
	
	\begin{remark}[Dependence on the functional accuracy]
		\label{rem:functional_accuracy}
		Let $\alpha:=d/s$ and keep the problem data fixed.
		The bound \eqref{eq:functional_counts} gives
		$N=O(\delta^{-\alpha})$. Consequently,
		\begin{align*}
			\log H
			&\le N\left[\log(CR(1\vv\Lambda))
			+\tfrac12\log N+\log(\delta^{-1})\right]=O\bigl(\delta^{-\alpha}\log(2/\delta)\bigr).
		\end{align*}
		Thus $H\le\exp\{C\delta^{-\alpha}\log(2/\delta)\}$.
		The $H$ networks and their $H$ scalar coefficients
		require at most $H(K+1)$ parameters.
	\end{remark}

	\subsection{Approximation of a single operator}
	In this section, we derive a uniform approximation for a single operator $G$ defined on $\widetilde U$, and build the connection of single operator approximation with the numerical methods.
	\begin{assumption}
		\label{assumption_operator}
		Let $U,\widetilde U$ satisfy
		Assumption~\ref{assumption_inputs} and Definition~\ref{definition_enlarged_space_U} (with $N_{\rm in}=1$ and the subscript $i$ omitted for simplification of the notations), and let
		$V$ satisfy the output assumptions in Assumption~\ref{assumption_multi_input_operator}.
		Assume that $G:\widetilde U\to V$ satisfies, for some $\Lambda\ge0$,
$\norm{G(u)-G(\widetilde u)}_\infty
			\le\Lambda\norm{u-\widetilde u}_\infty, u,\widetilde u\in\widetilde U.$
	\end{assumption}
	
	\begin{theorem}[Single operator approximation]
		\label{theorem_single_operator}\label{thm_new_operator}
		Let $U,\widetilde U,V$ and $G$ satisfy
		Assumptions~\ref{assumption_inputs} and~\ref{assumption_operator}.
		Let $k\ge\max\{2,s\}$ and $k_v\ge\max\{2,s_v\}$.
		Set $J_v:=(k_v+1)^{d_v}$. For any $\varepsilon\in(0,1)$, set
$\delta_v=\frac{\varepsilon}{2},
		\delta=\frac{\varepsilon}{2J_v}.$
		There exists a spline approximation $Q_{\ell_v}$ to $v\in V$,
		with index set $I_{\ell_v}$ and coefficient functionals
		$\lambda_{\ell_v,\mathbf{m}}$ as in Lemma~\ref{lemma_de_boor}.
		Here $A_v$ is the bound in Assumption~\ref{assumption_multi_input_operator},
		and $C_{\lambda,v},C_{Q,v}$ are the constants in
		Lemmas~\ref{lemma_de_boor} and~\ref{lemma_spline_approx} for $V$.
		Set $B_v:=\max\{1,C_{\lambda,v}A_v\}$ and $B:=\max\{A_v,B_v\}$. Then
		\begin{equation}\label{singleop_output_count}
			N_v:=|I_{\ell_v}|\le C_v[1+(A_v/\delta_v)^{d_v/s_v}]
			=O(\varepsilon^{-d_v/s_v}).
		\end{equation}
		There also exists a spline approximation $Q_{\ell}$ to $u\in U$,
		with index set $I_{\ell}$ and coefficient functionals
		$\lambda_{\ell,\mathbf{m}'}$ as in Lemma~\ref{lemma_de_boor}, such that
		\begin{equation}\label{singleop_input_count}
			N:=|I_{\ell}|\le C_u[1+
			((1\vv\Lambda_{\lambda})A/\delta)^{d/s}]
			=O(\varepsilon^{-d/s}),
		\end{equation}
		where $\Lambda_{\lambda}:=C_{\lambda,v}\Lambda$.
		Here $\ell_v$ and $\ell$ are the smallest nonnegative integers
		satisfying $C_{Q,v}A_v2^{-\ell_vs_v}\le\delta_v/2$ and
		$(1\vv\Lambda_{\lambda})C_{Q}A2^{-\ell s}\le\delta/2$,
		respectively. Denote
		$\bu:=(\lambda_{\ell,\mathbf{m}'}(u))_{\mathbf{m}'\in I_{\ell}}$.
		
		Besides, there exist network classes
		$\cF_v:=\cF(d_v,1,L_v,p_v,K_v,\kappa_v,\zeta_v)$ and
		$\widehat\cF:=\cF(N,1,\widehat L,\widehat p,
		\widehat K,\widehat\kappa,\widehat\zeta)$, and networks
		$\{q_{\mathbf{m}}\}_{\mathbf{m}\in I_{\ell_v}}\subset\cF_v$, $0\le q_{\mathbf{m}}\le1$,
		and $\{\widehat f_{\mathbf{m}}\}_{\mathbf{m}\in I_{\ell_v}}\subset\widehat\cF$,
		such that, for
		\begin{equation}\label{singleop_network}
			G_{\boldsymbol{\theta}}(\bu)(\mathbf{y}):=
			\sum_{\mathbf{m}\in I_{\ell_v}}\widehat f_{\mathbf{m}}(\bu)q_{\mathbf{m}}(\mathbf{y}),
		\end{equation}
		we have
		\begin{equation}\label{singleop_error}
			\sup_{u\in U}\sup_{\mathbf{y}\in[0,1]^{d_v}}
			|G(u)(\mathbf{y})-G_{\boldsymbol{\theta}}(\bu)(\mathbf{y})|\le\varepsilon.
		\end{equation}
		Moreover, we estimate the sizes of $\cF_v$ and $\widehat\cF$
		as follows.
		For $\cF_v$,
		{
		\begin{equation}\label{singleop_output_sizes}
			\color{black}
			L_v=O(\log\tfrac{2}{\delta_v})=O(\log\tfrac{2}{\varepsilon}), p_v=O(1), K_v=O(\log\tfrac{2}{\delta_v})=O(\log\tfrac{2}{\varepsilon}), \kappa_v=O(2^{\ell_v})=O(\varepsilon^{-1/s_v}), \zeta_v=1.
		\end{equation}}
		Each $q_{\mathbf{m}}$ approximates $B_{\ell_v,\mathbf{m}}$ within $\delta_v/(2J_vB_v)$
		and vanishes outside its support box.
		For $\widehat\cF$, let
		\textcolor{black}{$H:=\left(\left\lceil6R(1\vv\Lambda_{\lambda})\sqrt{N}/\delta\right\rceil+1\right)^{N} =\exp\{O(\varepsilon^{-d/s}\log(2/\varepsilon))\}$.}
		Then
		{
		\begin{equation}\label{singleop_combined_sizes}
			\color{black}
			\begin{gathered}
				\widehat L=O(\log(2N)\log\tfrac{6NBH}{\delta})=O(\varepsilon^{-d/s}\log^2\tfrac{2}{\varepsilon}), \widehat p=O(HN)=\exp\{O(\varepsilon^{-d/s}\log\tfrac{2}{\varepsilon})\}, \widehat\zeta=O(B)=O(1),\\
				\widehat K=O(HN\log(2N)\log\tfrac{6NBH}{\delta})=\exp\{O(\varepsilon^{-d/s}\log\tfrac{2}{\varepsilon})\}, \widehat\kappa=O(NBH/\delta+B)=\exp\{O(\varepsilon^{-d/s}\log\tfrac{2}{\varepsilon})\}.
			\end{gathered}
		\end{equation}}
		More specifically, each $\widehat f_{\mathbf{m}}$ is constructed from a
		network class $\cF_u:=\cF(N,1,L,p,K,\kappa,\zeta)$,
		networks $\{p_{r}:\R^{N}\to[0,1]\}_{r=1}^{H}\subset\cF_u$,
		and functions $\{u_{r}\}_{r=1}^{H}\subset\widetilde U$, by
		\begin{equation}\label{singleop_coefficient_network}
			\widehat f_{\mathbf{m}}(\bu)=\sum_{r=1}^{H}c_{\mathbf{m},r}p_{r}(\bu),
			\quad c_{\mathbf{m},r}:=\lambda_{\ell_v,\mathbf{m}}(G(u_{r})).
		\end{equation}
		Here $|c_{\mathbf{m},r}|\le C_{\lambda,v}A_v$, and $\cF_u$ has size
		{
		\begin{equation}\label{singleop_input_sizes}
			\color{black}
			\begin{gathered}
				L=O(\log(2N)\log\tfrac{6NBH}{\delta})=O(\varepsilon^{-d/s}\log^2\tfrac{2}{\varepsilon}), p=O(N)=O(\varepsilon^{-d/s}), \zeta=1,\\
				K=O(N\log(2N)\log\tfrac{6NBH}{\delta})=O(\varepsilon^{-2d/s}\log^2\tfrac{2}{\varepsilon}), \kappa=O(NBH/\delta)=\exp\{O(\varepsilon^{-d/s}\log\tfrac{2}{\varepsilon})\}.
			\end{gathered}
		\end{equation}}
	\end{theorem}
	
	\begin{proof}
		For $v:=G(u)\in V$, we apply the function approximation
		Lemma~\ref{lemma_new_function_by_spline_network}.
		Specifically, for any $\delta_v\in(0,1)$, there exist $Q_{\ell_v}$,
		with index set $I_{\ell_v}$, bounded linear functionals
		$\lambda_{\ell_v,\mathbf{m}}$, a network class $\cF_v$, and networks
		$\{q_{\mathbf{m}}\}_{\mathbf{m}\in I_{\ell_v}}\subset\cF_v$, $0\le q_{\mathbf{m}}\le1$, such that
		\begin{equation}\label{singleop_output_step}
			\sup_{\mathbf{y}\in[0,1]^{d_v}}
			\left|G(u)(\mathbf{y})-\sum_{\mathbf{m}\in I_{\ell_v}}
			\lambda_{\ell_v,\mathbf{m}}(G(u))q_{\mathbf{m}}(\mathbf{y})\right|\le\delta_v.
		\end{equation}
		The lemma gives $\ell_v,N_v$ and the sizes of the scalar networks
		$q_{\mathbf{m}}$ as stated above, using the common bound $A_v$ for $V$.
		Now define the functional $f_{\mathbf{m}}:\widetilde U\to\R$ by
$f_{\mathbf{m}}(u):=\lambda_{\ell_v,\mathbf{m}}(G(u)),
		u\in\widetilde U.$
		The functional $f_{\mathbf{m}}$ is Lipschitz since $\lambda_{\ell_v,\mathbf{m}}$ is
		bounded and linear and $G$ is Lipschitz. By
		Lemma~\ref{lemma_de_boor}, $|f_{\mathbf{m}}(u)|\le C_{\lambda,v}A_v\le B$ and
		\[
		|f_{\mathbf{m}}(u)-f_{\mathbf{m}}(\widetilde u)|
		\le C_{\lambda,v}\Lambda\norm{u-\widetilde u}_\infty
		=\Lambda_{\lambda}\norm{u-\widetilde u}_\infty
		\]
		for any $u,\widetilde u\in\widetilde U$.
		Now by the functional approximation Lemma~\ref{lemma_functional},
		for any $\delta\in(0,1)$, there exist a spline approximation
		$Q_{\ell}$ with index set $I_{\ell}$ and coefficient functionals
		$\lambda_{\ell,\mathbf{m}'}$, functions
		$\{u_{r}\}_{r=1}^{H}\subset\widetilde U$, a network class
		$\cF_u$, and networks $\{p_{r}\}_{r=1}^{H}\subset\cF_u$
		such that
		\begin{equation}\label{singleop_functional_step}
			\sup_{u\in U}
			\left|f_{\mathbf{m}}(u)-\sum_{r=1}^{H}
			f_{\mathbf{m}}(u_{r})p_{r}(\bu)\right|\le\delta,
		\end{equation}
		where $\bu=(\lambda_{\ell,\mathbf{m}'}(u))_{\mathbf{m}'\in I_{\ell}}$.
		All $f_{\mathbf{m}}$ have the common bounds $B,\Lambda_{\lambda}$, so the
		same functions and networks apply to every $\mathbf{m}$.
		The lemma gives $N,H$ and the sizes in
		\eqref{singleop_input_sizes}.
		Combining these networks and denoting
		$\widehat f_{\mathbf{m}}:=\sum_{r=1}^{H}f_{\mathbf{m}}(u_{r})p_{r}$
		gives the class $\widehat\cF$ with sizes
		\eqref{singleop_combined_sizes}. Indeed, placing the $H$ networks
		in parallel gives width $O(HN)$ and depth $O(L)$.
		Retaining their nonnegative outputs in one additional ReLU layer
		before the final affine sum gives the stated weight bound; counting
		all nonzero weights and biases across the $H$ parallel subnetworks gives the stated parameter count. By \eqref{eq:functional_stability}, for every $\bz\in\R^N$,
		$\lvert\widehat f_{\mathbf{m}}(\bz)\rvert\le C_{\lambda,v}A_v\sum_{r=1}^{H}p_{r}(\bz)
		\le B(1+B^{-1})$, which gives $\widehat\zeta=O(B)$.
		
		Since $q_{\mathbf{m}}(\mathbf{y})\in[0,1]$ for any $\mathbf{y}\in[0,1]^{d_v}$, it follows that
		\begin{align*}
			&\left|\sum_{\mathbf{m}\in I_{\ell_v}}f_{\mathbf{m}}(u)q_{\mathbf{m}}(\mathbf{y})
			-\sum_{\mathbf{m}\in I_{\ell_v}}\widehat f_{\mathbf{m}}(\bu)q_{\mathbf{m}}(\mathbf{y})\right|\le\sum_{\mathbf{m}\in I_{\ell_v}}
			|f_{\mathbf{m}}(u)-\widehat f_{\mathbf{m}}(\bu)|q_{\mathbf{m}}(\mathbf{y})
			\le\delta\sum_{\mathbf{m}\in I_{\ell_v}}q_{\mathbf{m}}(\mathbf{y}).
		\end{align*}
		We now claim that $\sum_{\mathbf{m}\in I_{\ell_v}}q_{\mathbf{m}}(\mathbf{y})\le J_v$ for
		$\mathbf{y}\in[0,1]^{d_v}$. Fix such a $\mathbf{y}$. Each $q_{\mathbf{m}}$ vanishes outside
		the support box of $B_{\ell_v,\mathbf{m}}$, so Lemma~\ref{lemma_I_l_estimate}
		gives $|\{\mathbf{m}\in I_{\ell_v}:q_{\mathbf{m}}(\mathbf{y})\ne0\}|\le J_v$.
		Using also $0\le q_{\mathbf{m}}\le1$, we obtain
		\[
		\sum_{\mathbf{m}\in I_{\ell_v}}q_{\mathbf{m}}(\mathbf{y})
		=\sum_{\substack{\mathbf{m}\in I_{\ell_v}\\q_{\mathbf{m}}(\mathbf{y})\ne0}}q_{\mathbf{m}}(\mathbf{y})
		\le\sum_{\substack{\mathbf{m}\in I_{\ell_v}\\q_{\mathbf{m}}(\mathbf{y})\ne0}}1\le J_v.
		\]
		Set $\delta=\varepsilon/(2J_v)$ and $\delta_v=\varepsilon/2$.
		Together with \eqref{singleop_output_step}, this gives
		\[
		\sup_{u\in U}\sup_{\mathbf{y}\in[0,1]^{d_v}}
		|G(u)(\mathbf{y})-G_{\boldsymbol{\theta}}(\bu)(\mathbf{y})|
		\le\delta_v+J_v\delta=\varepsilon,
		\]
		which proves the result.
	\end{proof}
	
	\begin{remark}[Connection with the finite element method]
		In Theorem~\ref{theorem_single_operator}, let $d_v=1$, $k_v=2$, and
		$y_j=j2^{-\ell_v}$ for $0\le j\le 2^{\ell_v}$. We may choose
		$q_{j-1}$ to be the $P_1$ nodal basis function associated with $y_j$.
		By \eqref{singleop_network} and \eqref{singleop_error},
		\[
		G_{\boldsymbol{\theta}}(\bu)(y_j)=\widehat f_{j-1}(\bu),\quad
		\sup_{u\in U}\max_{0\le j\le 2^{\ell_v}}
		\bigl|G(u)(y_j)-\widehat f_{j-1}(\bu)\bigr|\le\varepsilon.
		\]
		Thus the coefficient networks approximate the nodal values of $G(u)$,
		and the output networks interpolate these values linearly on each
		mesh interval. Here the mesh is fixed. The finite element representation
		network (FERN) in~\cite{zhang2025finite} also allows the local basis
		functions to adapt during training.
	\end{remark}
	
	\begin{remark}
		The functions $u_{r}$ and networks $p_{r},q_{\mathbf{m}}$ depend only
		on the classes, bounds, and accuracies. They are the same for every
		operator $G$ satisfying Assumption~\ref{assumption_operator}; only
		$c_{\mathbf{m},r}$ depends on $G$. Lemma~\ref{lemma_functional} also gives
		$\sup_{\bz\in[-R,R]^{N}}\sum_{r=1}^{H}p_{r}(\bz)
		\le1+\delta/(4B)\le 1+B^{-1}$.
		The proof applies to arbitrary $\delta_v,\delta\in(0,1)$, with
		the same size estimates expressed in those accuracies, and gives
		\begin{equation}\label{singleop_error_general}
			\sup_{u\in U}\sup_{\mathbf{y}\in[0,1]^{d_v}}
			|G(u)(\mathbf{y})-G_{\boldsymbol{\theta}}(\bu)(\mathbf{y})|\le\delta_v+J_v\delta.
		\end{equation}
	\end{remark}
	
	\begin{remark}
		\label{remark_single_operator_parameters}
		The constants $C_u,C_v$ depend only on the corresponding dimensions,
		smoothness, and spline orders. For fixed problem data,
		$H=\exp\{O(\varepsilon^{-d/s}\log(2/\varepsilon))\}$.
		These estimates give the stated dependence of the input-network
		sizes on $\varepsilon$. For the output networks, the choice of $\ell_v$ gives the
		stated parameter bound $\kappa_v=O(2^{\ell_v})=O(\varepsilon^{-1/s_v})$.
		The scalar-network bounds count each network separately;
		$\widehat K$ counts all nonzero weights and biases in the
		combined network $\widehat f_{\mathbf{m}}$. All implicit constants are
		independent of $\varepsilon$.
	\end{remark}
	
	\section{Multi-input multi-operator approximation}
	\label{sec:mimo_approximation}
	In this section, we will study the MIMO. 
	We will first review and introduce the indexing function
	MOL formulation firstly proposed  in \cite{back2002universal}.
	Specifically, the error dependency on the smoothness assumptions which mitigate the worst case approximation rate.
	We will then show that this is a special case of the general MIMO, and give the error analysis.

	\begin{definition}[Operators indexed by a function]\label{def:indexed}
		Let $U,\widetilde U$ satisfy
		Assumption~\ref{assumption_inputs} and Definition~\ref{definition_enlarged_space_U}
		(with $N_{\rm in}=1$ and the subscript $i$ omitted),
		and let $V$ satisfy the output assumptions in
		Assumption~\ref{assumption_multi_input_operator}.
		Let $\Lambda\ge0$, and define
		\[
		\cC:=\left\{G:\widetilde U\to V:
		\norm{G(u)-G(\widetilde u)}_\infty
		\le\Lambda\norm{u-\widetilde u}_\infty
		\text{ for all }u,\widetilde u\in\widetilde U\right\}.
		\]
		For $G,\widetilde G\in\cC$, set
$d_{\cC}(G,\widetilde G):=
		\sup_{u\in\widetilde U}
		\norm{G(u)-\widetilde G(u)}_\infty.$
		Besides, let $W$ be a nonempty set of indexing functions.
		Let $\cM:W\to\cC$ and write $G_w:=\cM(w)$.
		Then $G_w(u)\in V$ for every $w\in W$ and
		$u\in\widetilde U$.
	\end{definition}
	
	\begin{assumption}[Indexing functions and the indexed operator]
		\label{assumption_indexing_mol}
		Let $U,\widetilde U,V,\cC$ be as in Definition~\ref{def:indexed}.
		Let $W\subset C^{s_0}([0,1]^{d_0})$ be nonempty and satisfy
$\sup_{w\in W}\norm{w}_{C^{s_0}}\le A_0<\infty, k_0\ge\max\{2,s_0\},$
		where $d_0,s_0$ are positive integers and $k_0$ is an integer spline order. Use
		$C_{I,0},C_{\lambda,0},C_{Q,0}$ for the constants in
		Lemmas~\ref{lemma_I_l_estimate}, \ref{lemma_de_boor},
		and~\ref{lemma_spline_approx} with $(d,s,k)=(d_0,s_0,k_0)$.
		Write $Q_{\ell_0},I_{\ell_0},B_{\ell_0,\mathbf{m}_0}$ and
		$\lambda_{\ell_0,\mathbf{m}_0}$ for the corresponding spline system, and set
$R_0:=\max\{1,A_0,C_{\lambda,0}A_0\},
		\widetilde W:=
		\{w\in C([0,1]^{d_0}):\norm{w}_\infty\le R_0\}.$
		Assume that $\cM:W\to\cC$ extends to
		$\cM:\widetilde W\to\cC$ and that, for some $\Lambda_0\ge0$,
		\begin{equation}\label{mol_index_lipschitz}
			d_{\cC}(\cM(w),\cM(\widetilde w))
			\le\Lambda_0\norm{w-\widetilde w}_\infty,
			\quad w,\widetilde w\in\widetilde W.
		\end{equation}
	\end{assumption}
	
	We aim to construct $\cM_{\boldsymbol{\theta}}$ to approximate $\cM$ such that
	\[
	\sup_{w\in W}\sup_{u\in U}\sup_{\mathbf{y}\in[0,1]^{d_v}}
	|\cM(w)(u)(\mathbf{y})-\cM_{\boldsymbol{\theta}}(\bw)(\bu)(\mathbf{y})|\le\varepsilon,
	\]
	where $\bw$ and $\bu$ are the finite spline coefficient vectors
	specified below. We first prove the following simultaneous
	operator approximation result.
	
	\begin{corollary}[Simultaneous single operator approximation]
		\label{lem:operators}
		Let $\{G_w\}_{w\in\mathcal W}\subset\cC$ be any family of operators,
		where $\mathcal W$ is a nonempty index set and $\cC$ is as in
		Definition~\ref{def:indexed}.
		Let $k\ge\max\{2,s\}$ and $k_v\ge\max\{2,s_v\}$. 
		Let $A_v$ be the bound in Assumption~\ref{assumption_multi_input_operator},
		and let $C_{\lambda,v},C_{Q,v}$ be the constants in
		Lemmas~\ref{lemma_de_boor} and~\ref{lemma_spline_approx}, respectively,
		for the output space $V$; these constants are independent of the spline level.
		Set
		$B_v:=\max\{1,C_{\lambda,v}A_v\}$,
		$B:=\max\{A_v,B_v\}$, and $J_v:=(k_v+1)^{d_v}$.
		For any $\varepsilon\in(0,1)$, set
		$ \delta_v:=\frac{\varepsilon}{2},
		\delta:=\frac{\varepsilon}{2J_v}.$
		Then there exist:
		\begin{enumerate}
			\item A spline approximation $Q_{\ell_v}$ to $V$, with index set
			$I_{\ell_v}$ and
			\begin{equation}\label{mol_cor_output_count}
				N_v:=|I_{\ell_v}|
				\le C_v[1+(A_v/\delta_v)^{d_v/s_v}]
				=O(\varepsilon^{-d_v/s_v}),
			\end{equation}
			where $\ell_v$ is the smallest nonnegative integer satisfying
			$C_{Q,v}A_v2^{-\ell_vs_v}\le\delta_v/2$, and a network class
			$\cF_v:=\cF(d_v,1,L_v,p_v,K_v,\kappa_v,\zeta_v)$, with networks
			$\{q_{\mathbf{m}}:\R^{d_v}\to[0,1]\}_{\mathbf{m}\in I_{\ell_v}}\subset\cF_v$, with
			{
			\begin{equation}\label{mol_cor_output_sizes}
				\color{black}
				L_v=O(\log\tfrac{2}{\delta_v})=O(\log\tfrac{2}{\varepsilon}), p_v=O(1), K_v=O(\log\tfrac{2}{\delta_v})=O(\log\tfrac{2}{\varepsilon}), \kappa_v=O(2^{\ell_v})=O(\varepsilon^{-1/s_v}), \zeta_v=1.
			\end{equation}}
			Each $q_{\mathbf{m}}$ approximates $B_{\ell_v,\mathbf{m}}$ within
			$\delta_v/(2J_vB_v)$ and vanishes outside its support box.
			
			\item A spline approximation $Q_{\ell}$ on the input space $U$,
			with index set $I_{\ell}$ and
			\begin{equation}\label{mol_cor_input_count}
				N:=|I_{\ell}|
				\le C_u[1+((1\vv\Lambda_{\lambda})A/\delta)^{d/s}]
				=O(\varepsilon^{-d/s}),
			\end{equation}
			where $\Lambda_{\lambda}:=C_{\lambda,v}\Lambda$ is a uniform
			Lipschitz bound for
			$f_{\mathbf{m},w}(u):=\lambda_{\ell_v,\mathbf{m}}(G_w(u))$.
			Here $\ell$ is the smallest nonnegative integer satisfying
			$(1\vv\Lambda_{\lambda})C_{Q}A2^{-\ell s}\le\delta/2$.
			Moreover, set
			$H:=(\lceil6R(1\vv\Lambda_{\lambda})\sqrt{N}/\delta\rceil+1)^{N}
			=\exp\{O(\varepsilon^{-d/s}\log(2/\varepsilon))\}$.
			There exist functions
			$\{u_{r}\}_{r=1}^{H}\subset\widetilde U$,
			a network class $\cF_u:=\cF(N,1,L,p,K,\kappa,\zeta)$,
			and networks
			$\{p_{r}:\R^{N}\to[0,1]\}_{r=1}^{H}\subset\cF_u$,
			such that
			{
			\begin{equation}\label{mol_cor_input_sizes}
				\color{black}
				\begin{gathered}
					L=O(\log(2N)\log\tfrac{6NBH}{\delta})=O(\varepsilon^{-d/s}\log^2\tfrac{2}{\varepsilon}), p=O(N)=O(\varepsilon^{-d/s}), \zeta=1,\\
					K=O(N\log(2N)\log\tfrac{6NBH}{\delta})=O(\varepsilon^{-2d/s}\log^2\tfrac{2}{\varepsilon}), \kappa=O(NBH/\delta)=\exp\{O(\varepsilon^{-d/s}\log\tfrac{2}{\varepsilon})\}.
				\end{gathered}
			\end{equation}}
		\end{enumerate}
		The spline approximations, functions, and networks are the same
		for every $w\in\mathcal W$.
		Let $\bu:=(\lambda_{\ell,\mathbf{m}'}(u))_{\mathbf{m}'\in I_{\ell}}$
		and define the neural operator
		\textcolor{black}{ $G_{\boldsymbol{\theta},w}(\bu)(\mathbf{y}):= \sum_{\mathbf{m}\in I_{\ell_v}}\sum_{r=1}^{H} \lambda_{\ell_v,\mathbf{m}}(G_w(u_{r}))p_{r}(\bu)q_{\mathbf{m}}(\mathbf{y})$.}
		Then, for every $w\in\mathcal W$,
		\begin{equation}\label{mol_cor_error}
			\sup_{u\in U}\sup_{\mathbf{y}\in[0,1]^{d_v}}
			|G_w(u)(\mathbf{y})-G_{\boldsymbol{\theta},w}(\bu)(\mathbf{y})|
			\le\delta_v+J_v\delta=\varepsilon.
		\end{equation}
		All implicit constants are independent of $w$ and $\varepsilon$.
	\end{corollary}
	
	\begin{proof}
		For $v:=G_w(u)\in V$, we apply the function approximation
		Lemma~\ref{lemma_new_function_by_spline_network}.
		Specifically, for any $\delta_v\in(0,1)$, there exist
		$Q_{\ell_v}$ with index set $I_{\ell_v}$, bounded linear functionals
		$\lambda_{\ell_v,\mathbf{m}}$, a network class $\cF_v$, and networks
		$\{q_{\mathbf{m}}\}_{\mathbf{m}\in I_{\ell_v}}\subset\cF_v$, $0\le q_{\mathbf{m}}\le1$, such that
		\begin{equation}\label{mol_cor_output_step}
			\sup_{\mathbf{y}\in[0,1]^{d_v}}
			\left|G_w(u)(\mathbf{y})-\sum_{\mathbf{m}\in I_{\ell_v}}
			\lambda_{\ell_v,\mathbf{m}}(G_w(u))q_{\mathbf{m}}(\mathbf{y})\right|\le\delta_v.
		\end{equation}
		Moreover, $N_v$ and the size of $\cF_v$ satisfy
		\eqref{mol_cor_output_count} and~\eqref{mol_cor_output_sizes}.
		The same approximation applies to $G_w(u)\in V$ for every $w\in\mathcal W$.
		
		Now define the functional $f_{\mathbf{m},w}:\widetilde U\to\R$ by
		$ f_{\mathbf{m},w}(u):=\lambda_{\ell_v,\mathbf{m}}(G_w(u)),\ u\in\widetilde U.$
		The functional $f_{\mathbf{m},w}$ is Lipschitz. Indeed, by
		Lemma~\ref{lemma_de_boor} and Definition~\ref{def:indexed},
		\begin{align*}
			|f_{\mathbf{m},w}(u)-f_{\mathbf{m},w}(\widetilde u)|
			&\le C_{\lambda,v}\norm{G_w(u)-G_w(\widetilde u)}_\infty \leq C_{\lambda,v}\Lambda\norm{u-\widetilde u}_\infty
			=\Lambda_{\lambda}\norm{u-\widetilde u}_\infty
		\end{align*}
		for any $u,\widetilde u\in\widetilde U$.
		Also $|f_{\mathbf{m},w}(u)|\le C_{\lambda,v}A_v\le B$.
		Thus $B$ and $\Lambda_{\lambda}$ are uniform bounds for all
		$\mathbf{m}\in I_{\ell_v}$ and $w\in\mathcal W$.
		
		Now for all $w$ and $\mathbf{m}$, by the functional approximation
		Lemma~\ref{lemma_functional}, for any $\delta\in(0,1)$,
		there exist a spline approximation $Q_{\ell}$ with index set
		$I_{\ell}$, functions
		$\{u_{r}\}_{r=1}^{H}\subset\widetilde U$, a network
		class $\cF_u$, and networks
		$\{p_{r}\}_{r=1}^{H}\subset\cF_u$ such that
$		\sup_{u\in U}
		\left|f_{\mathbf{m},w}(u)-\sum_{r=1}^{H}
		f_{\mathbf{m},w}(u_{r})p_{r}(\bu)\right|\le\delta,$
		where $\bu=(\lambda_{\ell,\mathbf{m}'}(u))_{\mathbf{m}'\in I_{\ell}}$.
		The lemma gives $N,H$ and the network sizes stated above.
		Since the construction uses only the common bounds
		$B,\Lambda_{\lambda}$, the same functions $u_{r}$ and
		networks $p_{r}$ work for every $w$ and $\mathbf{m}$.
		Combining these networks and denoting
$\widehat f_{\mathbf{m},w}(\bu):=
		\sum_{r=1}^{H}f_{\mathbf{m},w}(u_{r})p_{r}(\bu),$
		we obtain the combined network class $\widehat\cF$ with the
		sizes in \eqref{singleop_combined_sizes}.
		Since $q_{\mathbf{m}}(\mathbf{y})\in[0,1]$ for any $\mathbf{y}\in[0,1]^{d_v}$, it follows that
		\begin{align*}
			\left|\sum_{\mathbf{m}\in I_{\ell_v}}f_{\mathbf{m},w}(u)q_{\mathbf{m}}(\mathbf{y})
			-\sum_{\mathbf{m}\in I_{\ell_v}}\widehat f_{\mathbf{m},w}(\bu)q_{\mathbf{m}}(\mathbf{y})\right|
			\le\sum_{\mathbf{m}\in I_{\ell_v}}
			|f_{\mathbf{m},w}(u)-\widehat f_{\mathbf{m},w}(\bu)|q_{\mathbf{m}}(\mathbf{y})
			\le\delta\sum_{\mathbf{m}\in I_{\ell_v}}q_{\mathbf{m}}(\mathbf{y}).
		\end{align*}
		We now claim that $\sum_{\mathbf{m}\in I_{\ell_v}}q_{\mathbf{m}}(\mathbf{y})\le J_v$ for
		$\mathbf{y}\in[0,1]^{d_v}$, using the same argument as before.
		Specifically, each $q_{\mathbf{m}}$ vanishes outside the support box of $B_{\ell_v,\mathbf{m}}$.
		By Lemma~\ref{lemma_I_l_estimate}, at most
		$J_v=(k_v+1)^{d_v}$ of these boxes contain a given $\mathbf{y}$.
		Together with $0\le q_{\mathbf{m}}\le1$, this gives
$    		\sum_{\mathbf{m}\in I_{\ell_v}}q_{\mathbf{m}}(\mathbf{y})
		=\sum_{\substack{\mathbf{m}\in I_{\ell_v}\\q_{\mathbf{m}}(\mathbf{y})\ne0}}q_{\mathbf{m}}(\mathbf{y})
		\le J_v.$
		Set $\delta=\varepsilon/(2J_v)$ and $\delta_v=\varepsilon/2$.
		Combining this estimate with \eqref{mol_cor_output_step} proves
		\eqref{mol_cor_error}. Specifically, the network has the form
$G_{\boldsymbol{\theta},w}(\bu)(\mathbf{y})=
		\sum_{\mathbf{m}\in I_{\ell_v}}\sum_{r=1}^{H}
		f_{\mathbf{m},w}(u_{r})p_{r}(\bu)q_{\mathbf{m}}(\mathbf{y}),$. 
        The proof also gives the bound
		$\delta_v+J_v\delta$ for arbitrary
		$\delta_v,\delta\in(0,1)$, with the size estimates expressed
		in those accuracies.
	\end{proof}
	
	The next theorem establishes the network and convergence for the indexing MOL.
	\begin{theorem}
		\label{theorem_index_mol}
		Assume that $\cM$ satisfies Assumption~\ref{assumption_indexing_mol}, with $U$
		and $V$ as in Definition~\ref{def:indexed}.
		Let $k_0\ge\max\{2,s_0\}$, $k\ge\max\{2,s\}$, and
		$k_v\ge\max\{2,s_v\}$. 
		Let $A_v$ be the bound in Assumption~\ref{assumption_multi_input_operator},
		and let $C_{\lambda,v},C_{Q,v}$ be the constants in
		Lemmas~\ref{lemma_de_boor} and~\ref{lemma_spline_approx}, respectively,
		for the output space $V$; these constants are independent of the spline level.
		Set
		$B_v:=\max\{1,C_{\lambda,v}A_v\}$,
		$B:=\max\{A_v,B_v\}$, and
		$J_v:=(k_v+1)^{d_v}$.
		For any $\varepsilon\in(0,1)$, set
		\begin{equation}\label{mol_budget}
			\color{black}
			\delta_0:=\frac{\varepsilon}{2},
			\delta_{\rm op}:=\frac{\varepsilon}{2(1+B^{-1})},
			\delta_v:=\frac{\delta_{\rm op}}2,
			\delta:=\frac{\delta_{\rm op}}{2J_v}.
		\end{equation}
		Then there exist the following structures.
		
		\textnormal{(1)} A spline approximation $Q_{\ell_0}$ to $W$, with index
		set $I_{\ell_0}$ and
		\textcolor{black}{ $N_0:=|I_{\ell_0}| \le C_0[1+((1\vv\Lambda_0)A_0/\delta_0)^{d_0/s_0}] =O(\varepsilon^{-d_0/s_0})$,}
		where $\ell_0$ is
		the smallest nonnegative integer satisfying
		$(1\vv\Lambda_0)C_{Q,0}A_02^{-\ell_0s_0}\le\delta_0/2$.
		Moreover, set
		\textcolor{black}{$H_0:=(\lceil6R_0(1\vv\Lambda_0)\sqrt{N_0}/\delta_0\rceil+1)^{N_0} =\exp\{O(\varepsilon^{-d_0/s_0}\log(2/\varepsilon))\}$.}
		There exist functions $\{w_{r_0}\}_{r_0=1}^{H_0}\subset\widetilde W$,
		a network class $\cF_0:=\cF(N_0,1,L_0,p_0,K_0,\kappa_0,\zeta_0)$,
		and networks
		$\{p_{0,r_0}:\R^{N_0}\to[0,1]\}_{r_0=1}^{H_0}\subset\cF_0$,
		with $\bw:=(\lambda_{\ell_0,\mathbf{m}_0}(w))_{\mathbf{m}_0\in I_{\ell_0}}$.
		The network class $\cF_0$ has size
		{
		\begin{equation}\label{mol_index_sizes}
			\color{black}
			\begin{gathered}
				L_0=O(\log(2N_0)\log\tfrac{6N_0BH_0}{\delta_0})=O(\varepsilon^{-d_0/s_0}\log^2\tfrac{2}{\varepsilon}), p_0=O(N_0)=O(\varepsilon^{-d_0/s_0}), \zeta_0=1,\\
				K_0=O(N_0\log(2N_0)\log\tfrac{6N_0BH_0}{\delta_0})=O(\varepsilon^{-2d_0/s_0}\log^2\tfrac{2}{\varepsilon}), \kappa_0=O(N_0BH_0/\delta_0)=\exp\{O(\varepsilon^{-d_0/s_0}\log\tfrac{2}{\varepsilon})\}.
			\end{gathered}
		\end{equation}}
		
		\textnormal{(2)} A spline approximation $Q_{\ell_v}$ to $V$,
		with index set $I_{\ell_v}$ and
		\[
		N_v:=|I_{\ell_v}|\le C_v[1+(A_v/\delta_v)^{d_v/s_v}]
		=O(\varepsilon^{-d_v/s_v}),
		\]
		where $\ell_v$ is the smallest nonnegative integer satisfying
		$C_{Q,v}A_v2^{-\ell_vs_v}\le\delta_v/2$.
		Moreover, there exist a network class
		$\cF_v:=\cF(d_v,1,L_v,p_v,K_v,\kappa_v,\zeta_v)$ and networks
		$\{q_{\mathbf{m}}:\R^{d_v}\to[0,1]\}_{\mathbf{m}\in I_{\ell_v}}\subset\cF_v$
		with size
		{
		\begin{equation}\label{mol_output_sizes}
			\color{black}
			L_v=O(\log\tfrac{2}{\delta_v})=O(\log\tfrac{2}{\varepsilon}), p_v=O(1), K_v=O(\log\tfrac{2}{\delta_v})=O(\log\tfrac{2}{\varepsilon}), \kappa_v=O(2^{\ell_v})=O(\varepsilon^{-1/s_v}), \zeta_v=1.
		\end{equation}}
		Each $q_{\mathbf{m}}$ approximates $B_{\ell_v,\mathbf{m}}$ within
		$\delta_v/(2J_vB_v)$ and vanishes outside its support box.
		
		\textnormal{(3)} A spline approximation $Q_{\ell}$ for $u\in U$, with index
		set $I_{\ell}$ and
		\[
		N:=|I_{\ell}|
		\le C_u[1+((1\vv\Lambda_{\lambda})A/\delta)^{d/s}]
		=O(\varepsilon^{-d/s}),
		\]
		where $\Lambda_{\lambda}:=C_{\lambda,v}\Lambda$ is a uniform
		Lipschitz bound for
		$f_{\mathbf{m},r_0}(u):=\lambda_{\ell_v,\mathbf{m}}(\cM(w_{r_0})(u))$
		and $\ell$ is the smallest nonnegative integer satisfying
		$(1\vv\Lambda_{\lambda})C_{Q}A2^{-\ell s}\le\delta/2$.
		Denote $\bu:=(\lambda_{\ell,\mathbf{m}'}(u))_{\mathbf{m}'\in I_{\ell}}$.
		Moreover, set
		$H:=(\lceil6R(1\vv\Lambda_{\lambda})\sqrt{N}/\delta\rceil+1)^{N}
		=\exp\{O(\varepsilon^{-d/s}\log(2/\varepsilon))\}$.
		There exist functions
		$\{u_{r}\}_{r=1}^{H}\subset\widetilde U$,
		a network class $\cF_u:=\cF(N,1,L,p,K,\kappa,\zeta)$,
		and networks
		$\{p_{r}:\R^{N}\to[0,1]\}_{r=1}^{H}\subset\cF_u$
		with structure
		{
		\begin{equation}\label{mol_input_sizes}
			\color{black}
			\begin{gathered}
				L=O(\log(2N)\log\tfrac{6NBH}{\delta})=O(\varepsilon^{-d/s}\log^2\tfrac{2}{\varepsilon}), p=O(N)=O(\varepsilon^{-d/s}), \zeta=1,\\
				K=O(N\log(2N)\log\tfrac{6NBH}{\delta})=O(\varepsilon^{-2d/s}\log^2\tfrac{2}{\varepsilon}), \kappa=O(NBH/\delta)=\exp\{O(\varepsilon^{-d/s}\log\tfrac{2}{\varepsilon})\}.
			\end{gathered}
		\end{equation}}
		
		Define the network
		\begin{equation}\label{mol_network}
			\begin{aligned}
				\cM_{\boldsymbol{\theta}}(\bw)(\bu)(\mathbf{y}):={}&
				\sum_{r_0=1}^{H_0}\sum_{\mathbf{m}\in I_{\ell_v}}\sum_{r=1}^{H}
				\lambda_{\ell_v,\mathbf{m}}(\cM(w_{r_0})(u_{r}))  p_{r}(\bu)q_{\mathbf{m}}(\mathbf{y})p_{0,r_0}(\bw).
			\end{aligned}
		\end{equation}
		Then
		\begin{equation}\label{mol_error}
			\sup_{w\in W}\sup_{u\in U}\sup_{\mathbf{y}\in[0,1]^{d_v}}
			|\cM(w)(u)(\mathbf{y})-\cM_{\boldsymbol{\theta}}(\bw)(\bu)(\mathbf{y})|\le\varepsilon.
		\end{equation}
		All implicit constants are independent of $\varepsilon$.
	\end{theorem}
	
	\begin{proof}
		For given $u\in U$ and $\mathbf{y}\in[0,1]^{d_v}$, define the functional
		$f_{u,\mathbf{y}}:\widetilde W\to\R$ by
		$f_{u,\mathbf{y}}(w):=\cM(w)(u)(\mathbf{y})$.
		By \eqref{mol_index_lipschitz},
		\begin{align*}
			|f_{u,\mathbf{y}}(w)-f_{u,\mathbf{y}}(\widetilde w)|
			&\le\norm{\cM(w)(u)-\cM(\widetilde w)(u)}_\infty \leq d_{\cC}(\cM(w),\cM(\widetilde w))
			\le\Lambda_0\norm{w-\widetilde w}_\infty.
		\end{align*}
		Thus $f_{u,\mathbf{y}}$ is Lipschitz with the uniform bound $\Lambda_0$,
		and $|f_{u,\mathbf{y}}(w)|\le A_v\le B$.
		For $\delta_0\in(0,1)$, by Lemma~\ref{lemma_functional}, there exist
		a spline approximation $Q_{\ell_0}$ with index set $I_{\ell_0}$,
		functions $\{w_{r_0}\}_{r_0=1}^{H_0}\subset\widetilde W$, a network
		class $\cF_0$, and networks $\{p_{0,r_0}\}_{r_0=1}^{H_0}\subset\cF_0$
		such that
		\begin{equation}\label{mol_first_step}
			\sup_{w\in W}
			\left|f_{u,\mathbf{y}}(w)-\sum_{r_0=1}^{H_0}
			f_{u,\mathbf{y}}(w_{r_0})p_{0,r_0}(\bw)\right|\le\delta_0,
		\end{equation}
		where $\bw=(\lambda_{\ell_0,\mathbf{m}_0}(w))_{\mathbf{m}_0\in I_{\ell_0}}$.
		The network class $\cF_0$ has the structure in
		\eqref{mol_index_sizes}. The same functions and networks work for
		all $u,\mathbf{y}$ because the bounds $B,\Lambda_0$ are uniform.
		Notably,
		\[
		f_{u,\mathbf{y}}(w_{r_0})=\cM(w_{r_0})(u)(\mathbf{y})=G_{r_0}(u)(\mathbf{y}),
		\]
		where $G_{r_0}:\widetilde U\to V$ is defined by
		$G_{r_0}(u):=\cM(w_{r_0})(u)$.
		
		For any $\delta_{\rm op}\in(0,1)$, we use Corollary~\ref{lem:operators} to approximate $G_{r_0}$ and give the estimate for $G_{\boldsymbol{\theta}, r_0}$,
		$r_0=1,\ldots,H_0$, with accuracy $\delta_{\rm op}$.
		Since $w_{r_0}\in\widetilde W$ and $\cM:\widetilde W\to\cC$,
		all these operators belong to the same class $\cC$.
		Set $\delta_v=\delta_{\rm op}/2$.
		There exist a spline approximation $Q_{\ell_v}$, with index set
		$I_{\ell_v}$ and $N_v\le C_v[1+(A_v/\delta_v)^{d_v/s_v}]$, a
		network class $\cF_v$, and networks
		$\{q_{\mathbf{m}}\}_{\mathbf{m}\in I_{\ell_v}}\subset\cF_v$, with size
		as in \eqref{mol_output_sizes}.
		Now let $\delta:=\delta_{\rm op}/(2J_v)$.
		There also exist a spline approximation $Q_{\ell}$, with index
		set $I_{\ell}$ and
		$ N\le C_u[1+((1\vv\Lambda_{\lambda})A/\delta)^{d/s}],$
		functions $\{u_{r}\}_{r=1}^{H}\subset\widetilde U$,
		a network class $\cF_u$, and networks
		$\{p_{r}\}_{r=1}^{H}\subset\cF_u$, with size
		as in \eqref{mol_input_sizes}.
		These functions and networks are the same for all $r_0$.
		Let $\bu=(\lambda_{\ell,\mathbf{m}'}(u))_{\mathbf{m}'\in I_{\ell}}$.
		Then
		\[
		G_{\boldsymbol{\theta},r_0}(\bu)(\mathbf{y})=
		\sum_{\mathbf{m}\in I_{\ell_v}}\sum_{r=1}^{H}
		f_{\mathbf{m},r_0}(u_{r})p_{r}(\bu)q_{\mathbf{m}}(\mathbf{y}),
		\]
		where $f_{\mathbf{m},r_0}:\widetilde U\to\R$ is given by
		\[
		f_{\mathbf{m},r_0}(u):=\lambda_{\ell_v,\mathbf{m}}(G_{r_0}(u))
		=\lambda_{\ell_v,\mathbf{m}}(\cM(w_{r_0})(u)).
		\]
		By Corollary~\ref{lem:operators},
		\begin{equation}\label{mol_provisional_error}
			\sup_{u\in U}\sup_{\mathbf{y}\in[0,1]^{d_v}}
			|G_{r_0}(u)(\mathbf{y})-G_{\boldsymbol{\theta},r_0}(\bu)(\mathbf{y})|
			\le\delta_v+J_v\delta=\delta_{\rm op}.
		\end{equation}
		Define
		$\cM_{\boldsymbol{\theta}}(\bw)(\bu)(\mathbf{y}):=
		\sum_{r_0=1}^{H_0}G_{\boldsymbol{\theta},r_0}(\bu)(\mathbf{y})p_{0,r_0}(\bw)$.
		For any $w\in W$, $u\in U$, and $\mathbf{y}\in[0,1]^{d_v}$, we have
		\begin{align*}
			&|\cM(w)(u)(\mathbf{y})-\cM_{\boldsymbol{\theta}}(\bw)(\bu)(\mathbf{y})|\\
			\le & \left|f_{u,\mathbf{y}}(w)-\sum_{r_0=1}^{H_0}
			f_{u,\mathbf{y}}(w_{r_0})p_{0,r_0}(\bw)\right| + \left|\sum_{r_0=1}^{H_0}f_{u,\mathbf{y}}(w_{r_0})p_{0,r_0}(\bw)
			-\sum_{r_0=1}^{H_0}G_{\boldsymbol{\theta},r_0}(\bu)(\mathbf{y})p_{0,r_0}(\bw)\right|.
		\end{align*}
		For the second term in the above equation, we have
		\begin{align*}
			&\left|\sum_{r_0=1}^{H_0}f_{u,\mathbf{y}}(w_{r_0})p_{0,r_0}(\bw)
			-\sum_{r_0=1}^{H_0}G_{\boldsymbol{\theta},r_0}(\bu)(\mathbf{y})p_{0,r_0}(\bw)\right| =\left|\sum_{r_0=1}^{H_0}
			\bigl(f_{u,\mathbf{y}}(w_{r_0})-G_{\boldsymbol{\theta},r_0}(\bu)(\mathbf{y})\bigr)
			p_{0,r_0}(\bw)\right|\\
			\le&\sum_{r_0=1}^{H_0}
			|f_{u,\mathbf{y}}(w_{r_0})-G_{\boldsymbol{\theta},r_0}(\bu)(\mathbf{y})|p_{0,r_0}(\bw) \le\delta_{\rm op}\sum_{r_0=1}^{H_0}p_{0,r_0}(\bw).
		\end{align*}
		By Lemma~\ref{lemma_functional},
		$\sum_{r_0=1}^{H_0}p_{0,r_0}(\bw)\le1+\delta_0/(4B)
		\le 1+B^{-1}$, independently of $\varepsilon$.
		Hence we take $\delta_0=\varepsilon/2$ and
		$\delta_{\rm op}=\varepsilon/(2(1+B^{-1}))$.
		Substituting these networks into $\cM_{\boldsymbol{\theta}}$ gives
		\eqref{mol_network}. Therefore,
		\begin{align*}
			|\cM(w)(u)(\mathbf{y})-\cM_{\boldsymbol{\theta}}(\bw)(\bu)(\mathbf{y})|
			&\le\delta_0+\delta_{\rm op}\sum_{r_0=1}^{H_0}p_{0,r_0}(\bw)\le\varepsilon/2+(1+B^{-1})\delta_{\rm op}=\varepsilon.
		\end{align*}
		This completes the proof.
	\end{proof}
	
	\begin{remark}
		The construction also applies to arbitrary
		$\delta_0,\delta,\delta_v\in(0,1)$, with the sizes expressed in
		those accuracies, and the same proof gives
		\begin{equation}\label{mol_error_general}
			\sup_{w\in W}\sup_{u\in U}\sup_{\mathbf{y}\in[0,1]^{d_v}}
			|\cM(w)(u)(\mathbf{y})-\cM_{\boldsymbol{\theta}}(\bw)(\bu)(\mathbf{y})|
			\le\delta_0+(1+B^{-1})(\delta_v+J_v\delta).
		\end{equation}
		The final approximation has $N_vH_0H$ scalar coefficients,
		each bounded by $C_{\lambda,v}A_v$. With the choices
		\eqref{mol_budget}, their number satisfies
		\[
		N_vH_0H\le C\varepsilon^{-d_v/s_v}
		\exp\!\left\{C\bigl(\varepsilon^{-d_0/s_0}
		+\varepsilon^{-d/s}\bigr)
		\log(2/\varepsilon)\right\}.
		\]
		Each network size stated in the theorem counts all nonzero weights
		and biases of one scalar network. The constants depend
		only on the fixed dimensions, smoothness, spline orders, norm
		bounds, and Lipschitz bounds.
	\end{remark}
	
	\subsection{The general multi-input case}
	In this section, we establish the approximation of the general
	multi-input multi-operator $M$ in Assumption~\ref{assumption_multi_input_operator}.
	The indexed operator in Assumption~\ref{assumption_indexing_mol} is the
	special case $N_{\rm in}=2$, with $U_1=U$, $U_2=W$, and
	$M(u_1,w):=\cM(w)(u_1)$. The next theorem is our main approximation result.
	
	\begin{theorem}\label{theorem_mimo_main}
		Assume that Assumptions~\ref{assumption_inputs} and~\ref{assumption_multi_input_operator} hold.
		Let $k_i\ge s_i$, $k_v\ge s_v$, and $k_i,k_v\ge2$ for
		$1\le i\le N_{\rm in}$.
		Let $A_v$ be the bound in Assumption~\ref{assumption_multi_input_operator},
		and let $C_{\lambda,v},C_{Q,v}$ be the constants in
		Lemmas~\ref{lemma_de_boor} and~\ref{lemma_spline_approx}, respectively,
		for the output space $V$; these constants are independent of the spline level.
		For any $\varepsilon\in(0,1)$, set the constants
		$J_v:=(k_v+1)^{d_v}$, $B_v:=\max\{1,C_{\lambda,v}A_v\}$,
		and $B:=\max\{A_v,J_vB_v\}$.
		Choose the same functional accuracy for every
		input:
		\begin{equation}\label{eq:accuracy_choice}
			\color{black}
			\delta:=\frac{\varepsilon}{2\sum_{j=0}^{N_{\rm in}-1}(1+B^{-1})^j},
			\delta_v:=\frac{\varepsilon}{2(1+B^{-1})^{N_{\rm in}}}.
		\end{equation}
		For $1\le i\le N_{\rm in}$, set
		$\Gamma_i:=\max\{1,J_vC_{\lambda,v}\}\Lambda_i$.
		These common bounds cover both output-evaluation functionals and
		the scaled coefficient functionals used below.
		Then there exist the following structures.
		
		(1) For each $i=1,\ldots,N_{\rm in}$, a spline approximation $Q_{\ell_i}$
		as in Lemma~\ref{lemma_spline_approx}, with index set $I_{\ell_i}$ and
		\begin{equation}\label{eq:main_input_count}
			N_i:=|I_{\ell_i}|
			\le C_i\left[1+
			\left(\frac{(1\vv\Gamma_i)A_i}{\delta}\right)^{d_i/s_i}\right]
			=O(\varepsilon^{-d_i/s_i}),
		\end{equation}
		where $\ell_i$ is the smallest nonnegative integer satisfying
		$(1\vv\Gamma_i)C_{Q,i}A_i2^{-\ell_i s_i}\le\delta/2$.
		Moreover, there exist
		\begin{align}\label{eq:main_H}
			H_i:=\left(\left\lceil\frac{6R_i(1\vv\Gamma_i)\sqrt{N_i}}{\delta}\right\rceil+1\right)^{N_i}
			\le\left(\frac{CR_i(1\vv\Gamma_i)\sqrt{N_i}}{\delta}\right)^{N_i}
			=\exp\{O(\varepsilon^{-d_i/s_i}\log(2/\varepsilon))\},
		\end{align}
		functions $\{u_{i,r_i}\}_{r_i=1}^{H_i}\subset\widetilde U_i$,
		a network class
		$\cF_i:=\cF(N_i,1,L_i,p_i,K_i,\kappa_i,\zeta_i)$,
		and networks
		$\{p_{i,r_i}:\R^{N_i}\to[0,1]\}_{r_i=1}^{H_i}\subset\cF_i$\textcolor{black}{.}
		The network class $\cF_i$ has size
		{
		\begin{equation}\label{eq:main_modality_sizes}
			\color{black}
			\begin{gathered}
				L_i=O(\log(2N_i)\log\tfrac{6N_iBH_i}{\delta})=O(\varepsilon^{-d_i/s_i}\log^2\tfrac{2}{\varepsilon}), p_i=O(N_i)=O(\varepsilon^{-d_i/s_i}), \zeta_i=1,\\
				K_i=O(N_i\log(2N_i)\log\tfrac{6N_iBH_i}{\delta})=O(\varepsilon^{-2d_i/s_i}\log^2\tfrac{2}{\varepsilon}), \kappa_i=O(N_iBH_i/\delta)=\exp\{O(\varepsilon^{-d_i/s_i}\log\tfrac{2}{\varepsilon})\}.
			\end{gathered}
		\end{equation}}
		These networks satisfy
		$\sum_{r_i=1}^{H_i}p_{i,r_i}(\bz_i)\le 1+\delta/(4B)\le 1+B^{-1}$ for every $\bz_i\in[-R_i,R_i]^{N_i}$.
		
		(2) A spline approximation $Q_{\ell_v}$ to $V$ as in
		Lemma~\ref{lemma_new_function_by_spline_network}, with index set $I_{\ell_v}$ and
		\begin{equation}\label{eq:main_output_count}
			N_v:=|I_{\ell_v}|
			\le C_v[1+(A_v/\delta_v)^{d_v/s_v}]
			=O(\varepsilon^{-d_v/s_v}),
		\end{equation}
		where $\ell_v$ is the smallest nonnegative integer satisfying
		$C_{Q,v}A_v2^{-\ell_vs_v}\le\delta_v/2$.
		Moreover, there exist a network class
		$\cF_v:=\cF(d_v,1,L_v,p_v,K_v,\kappa_v,\zeta_v)$ and networks
		$\{q_{\mathbf{m}}:\R^{d_v}\to[0,1]\}_{\mathbf{m}\in I_{\ell_v}}\subset\cF_v$
		with size
		\begin{equation}\label{eq:main_output_sizes}
			\color{black}
			L_v=O(\log\tfrac{2}{\delta_v})=O(\log\tfrac{2}{\varepsilon}), p_v=O(1), K_v=O(\log\tfrac{2}{\delta_v})=O(\log\tfrac{2}{\varepsilon}), \kappa_v=O(2^{\ell_v})=O(\varepsilon^{-1/s_v}), \zeta_v=1.
		\end{equation}
		For $\mathbf{m}\in I_{\ell_v}$, $q_{\mathbf{m}}$ approximates $B_{\ell_v,\mathbf{m}}$ with
		uniform error at most $\delta_v/(2J_vB_v)$ on $[0,1]^{d_v}$ and vanishes outside
		its support box.
		
		Define the network
		\begin{align}\label{eq:main_architecture}
			\cM_{\boldsymbol{\theta}}(\bu_1,\ldots,\bu_{N_{\rm in}})(\mathbf{y})
			= \sum_{\mathbf{m}\in I_{\ell_v}}
			\sum_{r_1=1}^{H_1}\cdots\sum_{r_{N_{\rm in}}=1}^{H_{N_{\rm in}}}
			c_{r_1,\ldots,r_{N_{\rm in}},\mathbf{m}} \cdot
			\left(\prod_{i=1}^{N_{\rm in}}p_{i,r_i}(\bu_i)\right)q_{\mathbf{m}}(\mathbf{y}),
		\end{align}
		where $ c_{r_1,\ldots,r_{N_{\rm in}},\mathbf{m}}:=
		\lambda_{\ell_v,\mathbf{m}}
		\bigl(M(u_{1,r_1},\ldots,u_{N_{\rm in},r_{N_{\rm in}}})\bigr).$
		\textcolor{black}{For $u_i\in U_i$, let $\bu_i:=(\lambda_{\ell_i,\mathbf{m}_i}(u_i))_{\mathbf{m}_i\in I_{\ell_i}}
		\in[-R_i,R_i]^{N_i}$ be its spline coefficient vector.}
		Then
		\[
		\sup_{u_1\in U_1}\cdots\sup_{u_{N_{\rm in}}\in U_{N_{\rm in}}}
		\sup_{\mathbf{y}\in[0,1]^{d_v}} \left|M(u_1,\ldots,u_{N_{\rm in}})(\mathbf{y})
		-\cM_{\boldsymbol{\theta}}(\bu_1,\ldots,\bu_{N_{\rm in}})(\mathbf{y})\right|
		\le\varepsilon.
		\]
		The coefficients satisfy
		$|c_{r_1,\ldots,r_{N_{\rm in}},\mathbf{m}}|\le C_{\lambda,v}A_v$.
		For fixed input classes, bounds, and accuracies, the functions
		$u_{i,r_i}$ and networks $p_{i,r_i},q_{\mathbf{m}}$ are common to every operator
		$M$ satisfying Assumption~\ref{assumption_multi_input_operator}; only the coefficients
		$c_{r_1,\ldots,r_{N_{\rm in}},\mathbf{m}}$ depend on $M$.
		Here $C_i,C_v$ depend only on the corresponding dimensions,
		smoothness, and spline orders, and $C$ is absolute.
		All implicit constants in the estimates expressed in terms of
		$\varepsilon$ may depend on the fixed problem data and $N_{\rm in}$, but
		not on $\varepsilon$.
	\end{theorem}
	
	\begin{proof}
		Fix $\delta,\delta_v\in(0,1)$ and set
		\begin{equation}\label{eq:main_induction_error}
			E_\eta:=\delta\sum_{j=0}^{\eta-1}(1+B^{-1})^j+(1+B^{-1})^\eta\delta_v,\quad 1\le\eta\le N_{\rm in}.
		\end{equation}
		Here $\delta$ is the functional approximation accuracy and
		$\delta_v$ is the output reconstruction accuracy.
		We prove by induction that every operator $M:\widetilde U_1\times\cdots\times\widetilde U_\eta\to V$ satisfying the stated
		assumptions on the first $\eta$ input spaces admits a network of the
		form \eqref{eq:main_architecture} with $\eta$ inputs and uniform error at most $E_\eta$ on $U_1\times\cdots\times U_\eta$.

		For each input $U_i$, apply Lemma~\ref{lemma_functional} to all functionals on
		$\widetilde U_i$ bounded by $B$ and having Lipschitz bound $\Gamma_i$,
		with accuracy $\delta$. It gives a spline approximation $Q_{\ell_i}$
		with index set $I_{\ell_i}$, representatives
		$\{u_{i,r_i}\}_{r_i=1}^{H_i}\subset\widetilde U_i$, and networks
		$\{p_{i,r_i}\}_{r_i=1}^{H_i}\subset\cF_i$. The counts
		$N_i=|I_{\ell_i}|$ and $H_i$ satisfy the bounds in terms
		of $\delta$ in \eqref{eq:main_input_count}--\eqref{eq:main_H}.
		The depth, width, parameter count, parameter bound, and output bound satisfy
		\eqref{eq:main_modality_sizes}, expressed in $N_i,H_i,\delta$.
		The functions $u_{i,r_i}$ and networks $p_{i,r_i}$ are fixed for each
		input space and are common to all these functionals.
		
		Similarly, Lemma~\ref{lemma_new_function_by_spline_network} gives $Q_{\ell_v}$ with
		$N_v=|I_{\ell_v}|$ bounded in terms of $\delta_v$ as in
		\eqref{eq:main_output_count}, and networks
		$\{q_{\mathbf{m}}\}_{\mathbf{m}\in I_{\ell_v}}\subset\cF_v$ with all five bounds
		in terms of $\delta_v,\ell_v$ in \eqref{eq:main_output_sizes}.
		The uniform conclusion of that lemma gives
		\begin{equation}\label{eq:main_output_reconstruction}
			\sup_{v\in V}\left\|v-\sum_{\mathbf{m}\in I_{\ell_v}}
			\lambda_{\ell_v,\mathbf{m}}(v)q_{\mathbf{m}}\right\|_\infty
			\le\delta_v.
		\end{equation}

		For $\eta=1$, let $G:\widetilde U_1\to V$ satisfy the assumptions.
		By \eqref{eq:main_output_reconstruction},
$		\left|G(u_1)(\mathbf{y})-\sum_{\mathbf{m}\in I_{\ell_v}}f_{\mathbf{m}}(u_1)q_{\mathbf{m}}(\mathbf{y})\right|
		\le\delta_v,
	 f_{\mathbf{m}}(u_1):=\lambda_{\ell_v,\mathbf{m}}(G(u_1)).$
		Consider the scaled coefficient functionals
		$\widetilde f_{\mathbf{m}}(u_1):=J_vf_{\mathbf{m}}(u_1)$, which satisfy
		$|\widetilde f_{\mathbf{m}}(u_1)|\le J_vC_{\lambda,v}A_v\le B$ and have
		Lipschitz bound $J_vC_{\lambda,v}\Lambda_1\le\Gamma_1$.
		Applying Lemma~\ref{lemma_functional} to $\widetilde f_{\mathbf{m}}$ with
		accuracy $\delta$ and dividing by $J_v$ shows that the fixed
		representatives $\{u_{1,r_1}\}_{r_1=1}^{H_1}\subset\widetilde U_1$
		and networks $\{p_{1,r_1}\}_{r_1=1}^{H_1}\subset\cF_1$ satisfy
\begin{align*}
    		\sup_{u_1\in U_1}\left|f_{\mathbf{m}}(u_1)-\sum_{r_1=1}^{H_1}
		\lambda_{\ell_v,\mathbf{m}}(G(u_{1,r_1}))p_{1,r_1}(\bu_1)\right|
		\le\frac{\delta}{J_v}.
\end{align*}
		Since $\sum_{\mathbf{m}\in I_{\ell_v}}q_{\mathbf{m}}(\mathbf{y})\le J_v$, the network
\begin{align*}
    		G_{\boldsymbol{\theta}}(\bu_1)(\mathbf{y}):=
		\sum_{\mathbf{m}\in I_{\ell_v}}\sum_{r_1=1}^{H_1}
		\lambda_{\ell_v,\mathbf{m}}(G(u_{1,r_1}))p_{1,r_1}(\bu_1)q_{\mathbf{m}}(\mathbf{y})
\end{align*}
		satisfies
$\left|\sum_{\mathbf{m}\in I_{\ell_v}}f_{\mathbf{m}}(u_1)q_{\mathbf{m}}(\mathbf{y})
		-G_{\boldsymbol{\theta}}(\bu_1)(\mathbf{y})\right|\le\delta.$
		Hence, by the triangle inequality,
$|G(u_1)(\mathbf{y})-G_{\boldsymbol{\theta}}(\bu_1)(\mathbf{y})|
		\le\delta_v+\delta
		\le\delta+(1+B^{-1})\delta_v=E_1.$
		This proves the one-input case. The representatives and scalar
		networks are the fixed choices above and are common to every
		such $G$.
		
		If $N_{\rm in}\ge2$, consider $\eta=2$. We apply Lemma~\ref{lemma_functional} with accuracy $\delta$
		to the functionals $u_2\mapsto M(u_1,u_2)(\mathbf{y})$, uniformly over fixed
		$u_1\in\widetilde U_1$ and $\mathbf{y}\in[0,1]^{d_v}$. The resulting
		representatives $\{u_{2,r_2}\}_{r_2=1}^{H_2}\subset\widetilde U_2$
		and networks $\{p_{2,r_2}\}_{r_2=1}^{H_2}\subset\cF_2$ are the
		fixed choices above for $i=2$. 
		For each $1\le r_2\le H_2$, define the operator
$G_{r_2}:\widetilde U_1\to V,
		G_{r_2}(u_1):=M(u_1,u_{2,r_2}).$
		Each $G_{r_2}$ satisfies the one-input hypotheses. The case just proved supplies networks
		$G_{\boldsymbol{\theta},r_2}(\bu_1)(\mathbf{y})$ with error at most $E_1$, using the same
		$p_{1,r_1}$ and $q_{\mathbf{m}}$ for every $r_2$.
		Define
		\[
		\begin{aligned}
			\cM_{\boldsymbol{\theta}}(\bu_1,\bu_2)(\mathbf{y})
			&:=\sum_{r_2=1}^{H_2}G_{\boldsymbol{\theta},r_2}(\bu_1)(\mathbf{y})p_{2,r_2}(\bu_2)\\
			&=\sum_{\mathbf{m}\in I_{\ell_v}}\sum_{r_1=1}^{H_1}\sum_{r_2=1}^{H_2}
			\lambda_{\ell_v,\mathbf{m}}(M(u_{1,r_1},u_{2,r_2}))
			p_{1,r_1}(\bu_1)p_{2,r_2}(\bu_2)q_{\mathbf{m}}(\mathbf{y}).
		\end{aligned}
		\]
		By the triangle inequality, for $u_1\in U_1$, $u_2\in U_2$,
		and $\mathbf{y}\in[0,1]^{d_v}$,
		\begin{align*}
			&|M(u_1,u_2)(\mathbf{y})-\cM_{\boldsymbol{\theta}}(\bu_1,\bu_2)(\mathbf{y})|\\
			\le&
			\left|M(u_1,u_2)(\mathbf{y})-\sum_{r_2=1}^{H_2}
			M(u_1,u_{2,r_2})(\mathbf{y})p_{2,r_2}(\bu_2)\right|+\sum_{r_2=1}^{H_2}
			|G_{r_2}(u_1)(\mathbf{y})-G_{\boldsymbol{\theta},r_2}(\bu_1)(\mathbf{y})|
			p_{2,r_2}(\bu_2)\\
			\le&\delta+E_1\sum_{r_2=1}^{H_2}p_{2,r_2}(\bu_2)
			\le\delta+(1+B^{-1})E_1=E_2.
		\end{align*}
		Here the first term is bounded by the functional approximation in
		$u_2$, the second uses the one-input error $E_1$, and the last
		inequality follows from \eqref{eq:functional_stability} in
		Lemma~\ref{lemma_functional}.
		This is the network form in Theorem~\ref{theorem_index_mol} with $u=u_1$ and $w=u_2$.
		Here the functional approximation is applied to the scaled
		coefficient functionals in the first input and to output evaluations
		in the second input; both families satisfy the common bounds used
		to choose the representatives and networks.
		
		Assume now that the assertion holds for $\eta-1$ inputs, where $3\le\eta\le N_{\rm in}$.
		Specifically, for every operator
		$G:\widetilde U_1\times\cdots\times\widetilde U_{\eta-1}\to V$
		with the output bound $A_v$ and separate Lipschitz bounds
		$\Lambda_1,\ldots,\Lambda_{\eta-1}$, there exists a network
		$G_{\boldsymbol{\theta}}(\bu_1,\ldots,\bu_{\eta-1})(\mathbf{y})$ of the form
		\eqref{eq:main_architecture} with $N_{\rm in}=\eta-1$, such that
		\begin{equation}\label{eq:induction_hypothesis}
			\sup_{u_1\in U_1}\cdots\sup_{u_{\eta-1}\in U_{\eta-1}}
			\sup_{\mathbf{y}\in[0,1]^{d_v}} |G(u_1,\ldots,u_{\eta-1})(\mathbf{y})
			-G_{\boldsymbol{\theta}}(\bu_1,\ldots,\bu_{\eta-1})(\mathbf{y})|\le E_{\eta-1}.
		\end{equation}
		The functions $u_{i,r_i}$ and scalar networks $p_{i,r_i},q_{\mathbf{m}}$ in \eqref{eq:main_architecture} are
		the fixed choices described above; only the coefficients
		$\lambda_{\ell_v,\mathbf{m}}(G(u_{1,r_1},\ldots,u_{\eta-1,r_{\eta-1}}))$
		depend on $G$. This is the assertion established for $\eta=1,2$.
		
		We now prove the assertion for $\eta$ inputs.
		For given fixed $u_j\in\widetilde U_j$, $1\le j\le \eta-1$, and
		$\mathbf{y}\in[0,1]^{d_v}$, define the functional
		$f_{u_1,\ldots,u_{\eta-1},\mathbf{y}}:\widetilde U_\eta\to\R$ by
		$f_{u_1,\ldots,u_{\eta-1},\mathbf{y}}(u_\eta):=M(u_1,\ldots,u_\eta)(\mathbf{y})$.
		We verify the hypotheses of Lemma~\ref{lemma_functional}.
		The output assumption gives
		$|f_{u_1,\ldots,u_{\eta-1},\mathbf{y}}(u_\eta)|\le A_v\le B$.
		Moreover, for $u_\eta,\widetilde u_\eta\in\widetilde U_\eta$,
		\textcolor{black}{$|f_{u_1,\ldots,u_{\eta-1},\mathbf{y}}(u_\eta) -f_{u_1,\ldots,u_{\eta-1},\mathbf{y}}(\widetilde u_\eta)| \le \norm{M(u_1,\ldots,u_{\eta-1},u_\eta) -M(u_1,\ldots,u_{\eta-1},\widetilde u_\eta)}_\infty \le \Lambda_\eta\norm{u_\eta-\widetilde u_\eta}_\infty$.}
		Since $\Lambda_\eta\le\Gamma_\eta$, all these functionals satisfy the hypotheses of Lemma~\ref{lemma_functional} on $\widetilde U_\eta$ with the common bounds $B,\Gamma_\eta$.
		Applying Lemma \ref{lemma_functional} with accuracy $\delta$ gives $Q_{\ell_\eta}$,
		$\{u_{\eta,r_\eta}\}_{r_\eta=1}^{H_\eta}\subset\widetilde U_\eta$, and
		$\{p_{\eta,r_\eta}:\R^{N_\eta}\to[0,1]\}_{r_\eta=1}^{H_\eta}\subset\cF_\eta$,
		with $N_\eta,H_\eta$ and
		$L_\eta,p_\eta,K_\eta,\kappa_\eta,\zeta_\eta$ satisfying the bounds in terms
		of $\delta$ in \eqref{eq:main_input_count}--\eqref{eq:main_modality_sizes}
		for $i=\eta$, such that
		\begin{align}\label{eq:nth_functional}
			\sup_{u_\eta\in U_\eta}
			\left|f_{u_1,\ldots,u_{\eta-1},\mathbf{y}}(u_\eta)
			-\sum_{r_\eta=1}^{H_\eta}f_{u_1,\ldots,u_{\eta-1},\mathbf{y}}(u_{\eta,r_\eta})
			p_{\eta,r_\eta}(\bu_\eta)\right|\le\delta,
		\end{align}
		where $\bu_\eta=(\lambda_{\ell_\eta,\mathbf{m}_\eta}(u_\eta))_{\mathbf{m}_\eta\in I_{\ell_\eta}}$.
		These are the functions and networks in part (1) of the theorem with $i=\eta$,
		common to all fixed $u_1,\ldots,u_{\eta-1},\mathbf{y}$.
		For each $1\le r_\eta\le H_\eta$, define
		\begin{align*}
			M_{r_\eta}:\widetilde U_1\times\cdots\times\widetilde U_{\eta-1}\to V,
			\quad
			M_{r_\eta}(u_1,\ldots,u_{\eta-1})
			:=M(u_1,\ldots,u_{\eta-1},u_{\eta,r_\eta}).
		\end{align*}
		Since $u_{\eta,r_\eta}\in\widetilde U_\eta$, Assumption~\ref{assumption_multi_input_operator}
		ensures that every $M_{r_\eta}$ has output bound $A_v$ and separate
		Lipschitz bounds $\Lambda_1,\ldots,\Lambda_{\eta-1}$.
		By the induction hypothesis \eqref{eq:induction_hypothesis}, applied
		to $G=M_{r_\eta}$, there exist networks
		$\cM_{\boldsymbol{\theta},r_\eta}(\bu_1,\ldots,\bu_{\eta-1})(\mathbf{y})$ satisfying
		\begin{align}\label{eq:frozen_error}
			\sup_{u_1\in U_1}\cdots\sup_{u_{\eta-1}\in U_{\eta-1}}
			\sup_{\mathbf{y}\in[0,1]^{d_v}} |M_{r_\eta}(u_1,\ldots,u_{\eta-1})(\mathbf{y})
			-\cM_{\boldsymbol{\theta},r_\eta}(\bu_1,\ldots,\bu_{\eta-1})(\mathbf{y})|
			\le E_{\eta-1}.
		\end{align}
		More precisely, the network according to the hypothesis is
		\begin{align}\label{eq:frozen_network}
			\cM_{\boldsymbol{\theta},r_\eta}(\bu_1,\ldots,\bu_{\eta-1})(\mathbf{y})
			= \sum_{\mathbf{m}\in I_{\ell_v}}
			\sum_{r_1=1}^{H_1}\cdots\sum_{r_{\eta-1}=1}^{H_{\eta-1}}
			c_{r_1,\ldots,r_\eta,\mathbf{m}} \cdot
			\left(\prod_{i=1}^{\eta-1}p_{i,r_i}(\bu_i)\right)q_{\mathbf{m}}(\mathbf{y}),
		\end{align}
		where $ c_{r_1,\ldots,r_\eta,\mathbf{m}}
		=\lambda_{\ell_v,\mathbf{m}}
		\bigl(M_{r_\eta}(u_{1,r_1},\ldots,u_{\eta-1,r_{\eta-1}})\bigr)=\lambda_{\ell_v,\mathbf{m}}\bigl(M(u_{1,r_1},\ldots,u_{\eta,r_\eta})\bigr).$
		The functions $u_{i,r_i}$ and networks $p_{i,r_i}$,
		$1\le i\le \eta-1$, and $q_{\mathbf{m}}$ are the same for all $r_\eta$, since the
		induction hypothesis uses the fixed choices for these input classes
		and bounds.
		
		Define the network for $\eta$ inputs by
		\[
		\cM_{\boldsymbol{\theta}}(\bu_1,\ldots,\bu_\eta)(\mathbf{y})
		:=\sum_{r_\eta=1}^{H_\eta}
		\cM_{\boldsymbol{\theta},r_\eta}(\bu_1,\ldots,\bu_{\eta-1})(\mathbf{y})p_{\eta,r_\eta}(\bu_\eta).
		\]
		Substituting \eqref{eq:frozen_network} and rearranging the finite sums
		and products gives
		\begin{align*}
			\cM_{\boldsymbol{\theta}}(\bu_1,\ldots,\bu_\eta)(\mathbf{y})& =\sum_{r_\eta=1}^{H_\eta}\sum_{\mathbf{m}\in I_{\ell_v}}
			\sum_{r_1=1}^{H_1}\cdots\sum_{r_{\eta-1}=1}^{H_{\eta-1}}
			c_{r_1,\ldots,r_\eta,\mathbf{m}}
			\left(\prod_{i=1}^{\eta-1}p_{i,r_i}(\bu_i)\right)
			p_{\eta,r_\eta}(\bu_\eta)q_{\mathbf{m}}(\mathbf{y})\\
			&=\sum_{\mathbf{m}\in I_{\ell_v}}
			\sum_{r_1=1}^{H_1}\cdots\sum_{r_\eta=1}^{H_\eta}
			c_{r_1,\ldots,r_\eta,\mathbf{m}}
			\left(\prod_{i=1}^{\eta}p_{i,r_i}(\bu_i)\right)q_{\mathbf{m}}(\mathbf{y}).
		\end{align*}
		This is \eqref{eq:main_architecture} with $N_{\rm in}=\eta$.
		
		It remains to estimate the error. For $u_i\in U_i$, $1\le i\le \eta$,
		and $\mathbf{y}\in[0,1]^{d_v}$, add and subtract
		$\sum_{r_\eta=1}^{H_\eta}M_{r_\eta}(u_1,\ldots,u_{\eta-1})(\mathbf{y})p_{\eta,r_\eta}(\bu_\eta)$.
		Since $M_{r_\eta}(u_1,\ldots,u_{\eta-1})(\mathbf{y})
		=f_{u_1,\ldots,u_{\eta-1},\mathbf{y}}(u_{\eta,r_\eta})$, the triangle inequality gives
		\textcolor{black}{$|M(u_1,\ldots,u_\eta)(\mathbf{y})-\cM_{\boldsymbol{\theta}}(\bu_1,\ldots,\bu_\eta)(\mathbf{y})| \le \bigl|f_{u_1,\ldots,u_{\eta-1},\mathbf{y}}(u_\eta) -{}$\hfil\break$\sum_{r_\eta=1}^{H_\eta}f_{u_1,\ldots,u_{\eta-1},\mathbf{y}}(u_{\eta,r_\eta}) p_{\eta,r_\eta}(\bu_\eta)\bigr|+\mathcal T_2$,}
		where
		\begin{align*}
			\mathcal T_2
			&:=\biggl|\sum_{r_\eta=1}^{H_\eta}p_{\eta,r_\eta}(\bu_\eta)
			\Bigl(M_{r_\eta}(u_1,\ldots,u_{\eta-1})(\mathbf{y})
			-\cM_{\boldsymbol{\theta},r_\eta}(\bu_1,\ldots,\bu_{\eta-1})(\mathbf{y})\Bigr)\biggr|\\
			&\le E_{\eta-1}\sum_{r_\eta=1}^{H_\eta}p_{\eta,r_\eta}(\bu_\eta)
			\le (1+B^{-1}) E_{\eta-1}.
		\end{align*}
		The last inequality follows from \eqref{eq:functional_stability}
		in Lemma~\ref{lemma_functional}, applied with $i=\eta$ and accuracy $\delta$:
		\textcolor{black}{$\sum_{r_\eta=1}^{H_\eta}p_{\eta,r_\eta}(\bu_\eta)\le1+\delta/(4B) \le 1+B^{-1}$.}
		The first term is the functional approximation error in the last
		input $u_\eta$, with $u_1,\ldots,u_{\eta-1},\mathbf{y}$ fixed, and is at most
		$\delta$ by \eqref{eq:nth_functional}. The estimate of $\mathcal T_2$
		uses \eqref{eq:frozen_error} and the nonnegativity and sum bound
		for $p_{\eta,r_\eta}$. The induction hypothesis supplies the error bound
		$E_{\eta-1}$ in \eqref{eq:frozen_error}, so the preceding estimates
		give a uniform error of at most $\delta+(1+B^{-1})E_{\eta-1}$.
		Using the definition of $E_{\eta-1}$ in \eqref{eq:main_induction_error}
		and shifting the summation index, we obtain
		\textcolor{black}{$\delta+(1+B^{-1})E_{\eta-1} =\delta+\delta\sum_{j=1}^{\eta-1}(1+B^{-1})^j +(1+B^{-1})^\eta\delta_v =\delta\sum_{j=0}^{\eta-1}(1+B^{-1})^j +(1+B^{-1})^\eta\delta_v=E_\eta$.}
		This proves the induction step. For $\eta=N_{\rm in}$, choose $\delta$ and
		$\delta_v$ as in \eqref{eq:accuracy_choice}. Then
\begin{align*}
    		E_{N_{\rm in}}
		=\delta\sum_{j=0}^{N_{\rm in}-1}(1+B^{-1})^j+(1+B^{-1})^{N_{\rm in}}\delta_v
		=\varepsilon/2+\varepsilon/2=\varepsilon.
\end{align*}
		The accuracy $\delta$ in every application of
		Lemma~\ref{lemma_functional}, including \eqref{eq:nth_functional},
		is a fixed multiple of $\varepsilon$, so
		$N_i=O(\varepsilon^{-d_i/s_i})$ by \eqref{eq:main_input_count}.
		Consequently,
		\textcolor{black}{$\log H_i=O(\varepsilon^{-d_i/s_i}\log(2/\varepsilon))$, $H_i=\exp\{O(\varepsilon^{-d_i/s_i}\log(2/\varepsilon))\}$.}
		It follows that $\log(2N_i)\log(6N_iBH_i/\delta)
		=O(\varepsilon^{-d_i/s_i}\log^2(2/\varepsilon))$.
		Substitution into the lemma's size bounds gives all five estimates
		for $L_i,p_i,K_i,\kappa_i,\zeta_i$ in
		\eqref{eq:main_modality_sizes}.
		Likewise, $\delta_v$ is a fixed multiple of $\varepsilon$.
		Lemma~\ref{lemma_new_function_by_spline_network} therefore gives
		$N_v=O(\varepsilon^{-d_v/s_v})$ and the five bounds for
		$L_v,p_v,K_v,\kappa_v,\zeta_v$ in \eqref{eq:main_output_sizes}, where
		$2^{\ell_v}=O(\varepsilon^{-1/s_v})$.
		Coefficient stability gives
		$|c_{r_1,\ldots,r_{N_{\rm in}},\mathbf{m}}|\le C_{\lambda,v}A_v$.
		This completes the proof.
	\end{proof}
	
	\begin{remark}[Tensor formulation and parameter count]
		\label{rem:tensor_formulation}
		For each input, collect the scalar network outputs into
		$\mathbf{p}_i(\bu_i):=(p_{i,r_i}(\bu_i))_{r_i=1}^{H_i}\in\R^{H_i}$,
		and write $\mathbf{q}(\mathbf{y}):=(q_{\mathbf{m}}(\mathbf{y}))_{\mathbf{m}\in I_{\ell_v}}\in\R^{N_v}$,
		using a fixed ordering of $I_{\ell_v}$.
		Let $\mathsf C:=(c_{r_1,\ldots,r_{N_{\rm in}},\mathbf{m}})
		\in\R^{H_1\times\cdots\times H_{N_{\rm in}}\times N_v}$ be the
		coefficient tensor. Then \eqref{eq:main_architecture} can be written as
		\[
		\cM_{\boldsymbol{\theta}}(\bu_1,\ldots,\bu_{N_{\rm in}})(\mathbf{y})
		=\left\langle\mathsf C,
		\mathbf{p}_1(\bu_1)\otimes\cdots\otimes\mathbf{p}_{N_{\rm in}}(\bu_{N_{\rm in}})
		\otimes\mathbf{q}(\mathbf{y})\right\rangle_F.
		\]
		Here the tensor product has entry
		$\bigl(\prod_{i=1}^{N_{\rm in}}p_{i,r_i}(\bu_i)\bigr)q_{\mathbf{m}}(\mathbf{y})$ at
		$(r_1,\ldots,r_{N_{\rm in}},\mathbf{m})$, and $\langle\cdot,\cdot\rangle_F$
		denotes the sum of products of corresponding entries.
		Thus the readout contracts the coefficient tensor with the tensor
		product of the feature vectors; no low-rank assumption is imposed
		on $\mathsf C$.
		
		The bounds in \eqref{eq:main_modality_sizes} and
		\eqref{eq:main_output_sizes} count all nonzero weights and
		biases of each scalar network. There are $H_i$ modality networks
		for input $i$ and $N_v$ output networks.
		The number $T:=N_v\prod_{i=1}^{N_{\rm in}}H_i$ counts both the scalar
		summands in \eqref{eq:main_architecture} and the entries of
		$\mathsf C$. Since $\log T=\log N_v+\sum_{i=1}^{N_{\rm in}}\log H_i
		=O[(\sum_{i=1}^{N_{\rm in}}\varepsilon^{-d_i/s_i})\log(2/\varepsilon)]$,
		we obtain $T\le\exp\{O[(\sum_{i=1}^{N_{\rm in}}
		\varepsilon^{-d_i/s_i})\log(2/\varepsilon)]\}$.
		Let $K_{\rm tot}$ denote the total number of nonzero network parameters and nonzero readout coefficients. Counting every component network once gives
		\[
		\begin{aligned}
			K_{\rm tot}
			&\le\sum_{i=1}^{N_{\rm in}}H_iK_i+N_vK_v+T \le\exp\left\{O\left[
			\left(\sum_{i=1}^{N_{\rm in}}\varepsilon^{-d_i/s_i}\right)
			\log(2/\varepsilon)\right]\right\}.
		\end{aligned}
		\]
		More explicitly, $K_i=O(\varepsilon^{-2d_i/s_i}\log^2(2/\varepsilon))$,
		$N_v=O(\varepsilon^{-d_v/s_v})$, and
		$K_v=O(\log(2/\varepsilon))$, whereas
		$H_i=\exp\{O(\varepsilon^{-d_i/s_i}\log(2/\varepsilon))\}$.
		Because $T\ge H_i$ and $T\ge N_v$, the upper bound
		$\sum_{i=1}^{N_{\rm in}}H_iK_i+N_vK_v+T$ lies between $T$ and
		$T(1+\sum_{i=1}^{N_{\rm in}}K_i+K_v)$.
		Here $T$ counts all entries of $\mathsf C$, including zeros,
		so it need not be a lower bound on the number of nonzero parameters.
		Thus $T$ controls the dominating exponential dependence, while
		the remaining factor is at most polynomial in $\varepsilon^{-1}$
		times powers of $\log(2/\varepsilon)$.
		
		If $N_{\rm in}\ge2$ and every $A_i>0$, the prescribed smallest spline
		levels satisfy $2^{\ell_i}\asymp\varepsilon^{-1/s_i}$ by minimality
		and the choice of $\delta$. Lemma~\ref{lemma_I_l_estimate} then gives
		$N_i\asymp\varepsilon^{-d_i/s_i}$, so each $H_i$
		grows faster than every fixed power of $\varepsilon^{-1}$.
		It follows that $H_iK_i/T=K_i/(N_v\prod_{j\ne i}H_j)\to0$
		and $N_vK_v/T=K_v/\prod_iH_i\to0$ as $\varepsilon\to0$.
		In this case, the coefficient count $T$ dominates all other
		terms in the upper bound and $K_{\rm tot}=O(T)$.
		This stronger conclusion need not hold for one input or when the
		input bounds vanish, so the general estimate retains all three
		contributions.
		For fixed $N_{\rm in}$, put $\alpha_*:=\max_{1\le i\le N_{\rm in}}d_i/s_i$.
		Since $\sum_i\varepsilon^{-d_i/s_i}\le N_{\rm in}\varepsilon^{-\alpha_*}$,
		the total count is bounded by
		$\exp\{O(\varepsilon^{-\alpha_*}\log(2/\varepsilon))\}$.
		Thus the largest ratio $d_i/s_i$ determines the dominating
		exponent in this upper bound.
	\end{remark}
	
	\begin{remark}[An indexing function and several inputs]
		\label{rem:indexed_many}
		Let $\cM(w)(u_1,\ldots,u_\eta)$ satisfy the preceding assumptions on
		$\widetilde W\times\widetilde U_1\times\cdots\times\widetilde U_\eta$,
		with the indexing Lipschitz bound
		\[
		\sup_{u_i\in\widetilde U_i,\,1\le i\le \eta}
		\norm{\cM(w)(u_1,\ldots,u_\eta)
			-\cM(\widetilde w)(u_1,\ldots,u_\eta)}_\infty
		\le \Lambda_0\norm{w-\widetilde w}_\infty.
		\]
		Apply Theorem~\ref{theorem_mimo_main} to
		$M(u_1,\ldots,u_\eta,w):=\cM(w)(u_1,\ldots,u_\eta)$, with the common
		input accuracy and output accuracy
$\delta:=\frac{\varepsilon}{2\sum_{j=0}^{\eta}(1+B^{-1})^j}, \delta_v:=\frac{\varepsilon}{2(1+B^{-1})^{\eta+1}}.$
		The resulting network is
		\[
		\begin{aligned}
			\cM_{\boldsymbol{\theta}}(\bw)(\bu_1,\ldots,\bu_\eta)(\mathbf{y})
			={}&\sum_{r_0=1}^{H_0}\sum_{\mathbf{m}\in I_{\ell_v}}
			\sum_{r_1=1}^{H_1}\cdots\sum_{r_\eta=1}^{H_\eta}
			c_{r_0,r_1,\ldots,r_\eta,\mathbf{m}} \cdot p_{0,r_0}(\bw)
			\left(\prod_{i=1}^{\eta}p_{i,r_i}(\bu_i)\right)q_{\mathbf{m}}(\mathbf{y}),
		\end{aligned}
		\]
		where
$	c_{r_0,r_1,\ldots,r_\eta,\mathbf{m}}
		:=\lambda_{\ell_v,\mathbf{m}}
		\bigl(\cM(w_{r_0})(u_{1,r_1},\ldots,u_{\eta,r_\eta})\bigr).$
		The error is at most
		$\delta\sum_{j=0}^{\eta}(1+B^{-1})^j+(1+B^{-1})^{\eta+1}\delta_v=\varepsilon$.
		All parameter estimates follow from Theorem~\ref{theorem_mimo_main}, with
		$w$ included as one additional input and $\Gamma_0:=\max\{1,J_v C_{\lambda,v}\}\Lambda_0$. The number of readout
		coefficients is $N_vH_0\prod_{i=1}^{\eta}H_i$.
	\end{remark}
	
	\begin{remark}
		The approximation is required on the smooth classes $U_i$ and $W$.
		The enlarged spaces ensure that the spline functions used in the
		coefficient formulas lie in the domains of the operators.
		The Lipschitz and output regularity bounds on these enlarged spaces
		are assumptions; they do not follow from the same bounds on the
		original smooth classes.
	\end{remark}

	\section{Generalization error}
	\label{sec:generalization_error}
	
	In this section, we study the generalization error of the multi-input neural operator architecture \eqref{eq:main_architecture} constructed in Theorem~\ref{theorem_mimo_main}. Unlike Sobolev training frameworks that incorporate derivative observations into the loss, we consider learning the target operator $M$ solely from noisy pointwise evaluations of the output functions.
	
	For each input modality $r=1,\ldots,N_{\rm in}$, let $\mu_r$ be a Borel probability measure supported on $U_r\subset C^{s_r}(\lbrack 0,1\rbrack^{d_r})$, and let $\mu_y$ be a Borel probability measure supported on the output domain $\lbrack 0,1\rbrack^{d_v}$. Given spline resolution levels $\ell_r\in\N\cup\{0\}$ with index sets $I_{\ell_r}$ and $N_r:=|I_{\ell_r}|$, we denote the spline coefficient encoding map for the $r$-th input by
	\[
	\boldsymbol{\lambda}_{\ell_r}(u_r):=\bigl(\lambda_{\ell_r,\mathbf{m}_r}(u_r)\bigr)_{\mathbf{m}_r\in I_{\ell_r}}\in\lbrack -R_r,R_r\rbrack^{N_r},
	\qquad u_r\in U_r,
	\]
	where $\lambda_{\ell_r,\mathbf{m}_r}$ are the local quasi-interpolant functionals from Lemma~\ref{lemma_de_boor} (which, by Remark~\ref{rem:explicit_spline_coefficients}, are determined by at most $k_r^{d_r}N_r$ point evaluations of $u_r$).
	
	\begin{setting}[$N_{\rm in}$-input hierarchical training setting]
		\label{setting:hierarchical_training}
		Let $M:U_1\times\cdots\times U_{N_{\rm in}}\to V\subset C^{s_v}(\lbrack 0,1\rbrack^{d_v})$ be an $N_{\rm in}$-input operator satisfying Assumptions~\ref{assumption_inputs} and~\ref{assumption_multi_input_operator}. Suppose that the training dataset $\mathcal S$ is generated hierarchically as follows:
		\begin{enumerate}
			\item \textbf{Hierarchical input sampling.} First, sample $n_1$ outer input functions independently from $\mu_1$:
			\[
			\bigl\{u_{i_1}^{(1)}\bigr\}_{i_1=1}^{n_1}\subset U_1,
			\qquad u_{i_1}^{(1)}\stackrel{\text{i.i.d.}}{\sim}\mu_1.
			\]
			For each $u_{i_1}^{(1)}$, sample $n_2$ input functions independently from $\mu_2$:
			\[
			\bigl\{u_{i_1,i_2}^{(2)}\bigr\}_{i_2=1}^{n_2}\subset U_2,
			\qquad u_{i_1,i_2}^{(2)}\stackrel{\text{i.i.d.}}{\sim}\mu_2.
			\]
			Proceeding recursively, for each $(r-1)$-tuple $\bigl(u_{i_1}^{(1)},\ldots,u_{i_1,\ldots,i_{r-1}}^{(r-1)}\bigr)$, sample $n_r$ input functions independently from $\mu_r$ (and independently across all tuples):
			\[
			\bigl\{u_{i_1,\ldots,i_r}^{(r)}\bigr\}_{i_r=1}^{n_r}\subset U_r,
			\qquad u_{i_1,\ldots,i_r}^{(r)}\stackrel{\text{i.i.d.}}{\sim}\mu_r,
			\qquad r=2,\ldots,N_{\rm in}.
			\]
			For each sampled input function $u_{i_1,\ldots,i_r}^{(r)}$, denote its encoded spline coefficient vector by
			\[
			\bu_{i_1,\ldots,i_r}^{(r)}:=\boldsymbol{\lambda}_{\ell_r}\!\left(u_{i_1,\ldots,i_r}^{(r)}\right)\in\lbrack -R_r,R_r\rbrack^{N_r},
			\qquad r=1,\ldots,N_{\rm in}.
			\]
			
			\item \textbf{Output location sampling and function-value observations.} For each sampled $N_{\rm in}$-tuple $\bigl(u_{i_1}^{(1)},u_{i_1,i_2}^{(2)},\ldots,u_{i_1,\ldots,i_{N_{\rm in}}}^{(N_{\rm in})}\bigr)$, sample $n_y$ output query locations independently from $\mu_y$ (and independently across all tuples):
			\[
			\bigl\{\mathbf{y}_{i_1,\ldots,i_{N_{\rm in}},j}\bigr\}_{j=1}^{n_y}\subset\lbrack 0,1\rbrack^{d_v},
			\qquad \mathbf{y}_{i_1,\ldots,i_{N_{\rm in}},j}\stackrel{\text{i.i.d.}}{\sim}\mu_y.
			\]
			The observed training labels are the noisy function evaluations
			\begin{equation}\label{eq:noisy_labels}
				v_{i_1,\ldots,i_{N_{\rm in}},j}
				= M\bigl(u_{i_1}^{(1)},u_{i_1,i_2}^{(2)},\ldots,u_{i_1,\ldots,i_{N_{\rm in}}}^{(N_{\rm in})}\bigr)\bigl(\mathbf{y}_{i_1,\ldots,i_{N_{\rm in}},j}\bigr)
				+ \xi_{i_1,\ldots,i_{N_{\rm in}},j},
			\end{equation}
			where the noise variables $\xi_{i_1,\ldots,i_{N_{\rm in}},j}$ are independent (and independent of the sampled inputs and output locations), mean-zero, and sub-Gaussian with variance proxy bounded by $\sigma^2\ge0$.
			
			\item \textbf{Empirical risk minimization.} Let
			\[
			n := n_y\prod_{r=1}^{N_{\rm in}} n_r
			\]
			denote the total number of training observations in $\mathcal S$. For a neural operator class $\cF_M$, define the empirical risk by
			\begin{equation}\label{eq:empirical_risk}
				\mathcal L_{\mathcal S}(\cM_{\boldsymbol{\theta}})
				:= \frac{1}{n}\sum_{i_1=1}^{n_1}\cdots\sum_{i_{N_{\rm in}}=1}^{n_{N_{\rm in}}}\sum_{j=1}^{n_y}
				\left|\cM_{\boldsymbol{\theta}}\bigl(\bu_{i_1}^{(1)},\bu_{i_1,i_2}^{(2)},\ldots,\bu_{i_1,\ldots,i_{N_{\rm in}}}^{(N_{\rm in})}\bigr)\bigl(\mathbf{y}_{i_1,\ldots,i_{N_{\rm in}},j}\bigr)
				- v_{i_1,\ldots,i_{N_{\rm in}},j}\right|^2.
			\end{equation}
			The empirical risk minimizer (ERM) is defined by
			\begin{equation}\label{eq:erm_definition}
				\widehat{\cM}_{\mathcal S} \in \operatorname*{arg\,min}_{\cM_{\boldsymbol{\theta}}\in\cF_M} \mathcal L_{\mathcal S}(\cM_{\boldsymbol{\theta}}).
			\end{equation}
		\end{enumerate}
	\end{setting}
	
	\begin{remark}[Motivation and population risk]
		\label{rem:hierarchical_motivation}
		Setting~\ref{setting:hierarchical_training} reflects common data-generation protocols in scientific computing. For example, in a parametric PDE where $u_1$ represents an underlying medium or material coefficient and $u_2,\ldots,u_{N_{\rm in}}$ represent source terms or boundary conditions, a numerical solver often factorizes or pre-conditions the differential operator once for each fixed $u_1$ and then solves the system for multiple realizations of $u_2,\ldots,u_{N_{\rm in}}$, evaluating each solution on a set of spatial query points $\mathbf{y}\in\lbrack 0,1\rbrack^{d_v}$.
		
		To evaluate the statistical performance of the empirical risk minimizer $\widehat{\cM}_{\mathcal S}$ on unseen test inputs $u_r\sim\mu_r$ ($1\le r\le N_{\rm in}$) and test query locations $\mathbf{y}\sim\mu_y$ (all mutually independent and independent of $\mathcal S$), we measure the squared $L^2$ generalization error (population excess risk) by
		\begin{equation}\label{eq:population_risk}
			\mathcal E(\widehat{\cM}_{\mathcal S})
			:= \mathbb E_{\mathcal S}\,\mathbb E_{\substack{u_r\sim\mu_r,\,1\le r\le N_{\rm in} \\ \mathbf{y}\sim\mu_y}}
			\left[\left|M(u_1,\ldots,u_{N_{\rm in}})(\mathbf{y})
			- \widehat{\cM}_{\mathcal S}\bigl(\boldsymbol{\lambda}_{\ell_1}(u_1),\ldots,\boldsymbol{\lambda}_{\ell_{N_{\rm in}}}(u_{N_{\rm in}})\bigr)(\mathbf{y})\right|^2\right].
		\end{equation}
	\end{remark}
	
	We next formally define the multi-input neural operator hypothesis class $\cF_M$ following the multilinear readout architecture \eqref{eq:main_architecture} in Theorem~\ref{theorem_mimo_main}.
	
	\begin{definition}[Multi-input neural operator class $\cF_M$]
		\label{def:mimo_hypothesis_class}
		Fix spline resolution levels $\ell_1,\ldots,\ell_{N_{\rm in}},\ell_v\in\N\cup\{0\}$ with index sets $I_{\ell_1},\ldots,I_{\ell_{N_{\rm in}}},I_{\ell_v}$ and cardinalities $N_i:=|I_{\ell_i}|$ ($1\le i\le N_{\rm in}$) and $N_v:=|I_{\ell_v}|$. Given positive integers $\{H_i,L_i,p_i,K_i\}_{i=1}^{N_{\rm in}}$ and $L_v,p_v,K_v$, together with parameter and output bounds $\{\kappa_i\}_{i=1}^{N_{\rm in}}$ ($\kappa_i\ge1$), $\kappa_v\ge1$, $\kappa_c:=\max\{1,C_{\lambda,v}A_v\}$, and $\zeta_M>0$, we define the multi-input neural operator class
		\[
		\cF_M := \cF_M\Bigl(\bigl\{(N_i,H_i,L_i,p_i,K_i,\kappa_i)\bigr\}_{i=1}^{N_{\rm in}},\, (d_v,N_v,L_v,p_v,K_v,\kappa_v),\, \kappa_c,\, \zeta_M\Bigr)
		\]
		as the family of all mappings $\cM_{\boldsymbol{\theta}}:\prod_{i=1}^{N_{\rm in}}\R^{N_i}\to C(\lbrack 0,1\rbrack^{d_v})$ of the form \eqref{eq:main_architecture}, namely,
		\begin{equation}\label{eq:hypothesis_class_arch}
			\cM_{\boldsymbol{\theta}}(\bu_1,\ldots,\bu_{N_{\rm in}})(\mathbf{y})
			= \sum_{\mathbf{m}\in I_{\ell_v}}
			\sum_{r_1=1}^{H_1}\cdots\sum_{r_{N_{\rm in}}=1}^{H_{N_{\rm in}}}
			c_{r_1,\ldots,r_{N_{\rm in}},\mathbf{m}} \cdot
			\left(\prod_{i=1}^{N_{\rm in}}p_{i,r_i}(\bu_i)\right)q_{\mathbf{m}}(\mathbf{y}),
			\qquad \mathbf{y}\in\lbrack 0,1\rbrack^{d_v},
		\end{equation}
		satisfying the following conditions:
		\begin{enumerate}
			\item \textbf{Modality networks.} For each input $i=1,\ldots,N_{\rm in}$ and each $r_i=1,\ldots,H_i$, the scalar network $p_{i,r_i}:\R^{N_i}\to\lbrack 0,1\rbrack$ belongs to the ReLU network class
			\[
			\cF_i := \cF(N_i,1,L_i,p_i,K_i,\kappa_i,1).
			\]
			\item \textbf{Output networks.} For each $\mathbf{m}\in I_{\ell_v}$, the scalar network $q_{\mathbf{m}}:\R^{d_v}\to\lbrack 0,1\rbrack$ belongs to the ReLU network class
			\[
			\cF_v := \cF(d_v,1,L_v,p_v,K_v,\kappa_v,1).
			\]
			\item \textbf{Readout coefficients and output bound.} The multilinear readout coefficients $\mathsf C=(c_{r_1,\ldots,r_{N_{\rm in}},\mathbf{m}})\in\R^{H_1\times\cdots\times H_{N_{\rm in}}\times N_v}$ satisfy
			\[
			|c_{r_1,\ldots,r_{N_{\rm in}},\mathbf{m}}| \le \kappa_c = \max\{1,C_{\lambda,v}A_v\}
			\qquad \forall\, 1\le r_i\le H_i,\ \mathbf{m}\in I_{\ell_v},
			\]
			and the operator output is uniformly bounded by $\zeta_M$ on the encoded input domain:
			\begin{equation}\label{eq:hypothesis_output_bound}
				\sup_{\bu_i\in\lbrack -R_i,R_i\rbrack^{N_i},\,1\le i\le N_{\rm in}}
				\sup_{\mathbf{y}\in\lbrack 0,1\rbrack^{d_v}}
				\left|\cM_{\boldsymbol{\theta}}(\bu_1,\ldots,\bu_{N_{\rm in}})(\mathbf{y})\right| \le \zeta_M.
			\end{equation}
		\end{enumerate}
		Here $\boldsymbol{\theta}$ collects all trainable parameters of the modality networks $\{p_{i,r_i}\}$, the output networks $\{q_{\mathbf{m}}\}$, and the readout coefficient tensor $\mathsf C$, with total number of nonzero parameters bounded by
		\begin{equation}\label{eq:hypothesis_K_tot}
			K_{\rm tot} \le \sum_{i=1}^{N_{\rm in}}H_iK_i + N_vK_v + T,
			\qquad T := N_v\prod_{i=1}^{N_{\rm in}}H_i.
		\end{equation}
	\end{definition}
	
	We now state the main generalization error guarantee for the empirical risk minimizer $\widehat{\cM}_{\mathcal S}$. To state the result concisely, recall from Remark~\ref{rem:tensor_formulation} that
	\begin{equation}\label{eq:alpha_star_def}
		\alpha_* := \max_{1\le i\le N_{\rm in}} \frac{d_i}{s_i}
	\end{equation}
	denotes the dominating dimension-to-smoothness ratio among the $N_{\rm in}$ input spaces.
	
	\begin{theorem}[Generalization error for multi-input neural operator learning]
		\label{theorem_generalization_main}
		Assume that Assumptions~\ref{assumption_inputs} and~\ref{assumption_multi_input_operator} hold, and let $k_i\ge\max\{2,s_i\}$ ($1\le i\le N_{\rm in}$) and $k_v\ge\max\{2,s_v\}$. Let the training dataset $\mathcal S$ of total size $n=n_y\prod_{r=1}^{N_{\rm in}}n_r$ be generated as in Setting~\ref{setting:hierarchical_training}. For sufficiently large outer sample size $n_1$, choose the target approximation accuracy
		\begin{equation}\label{eq:epsilon_choice_gen}
			\varepsilon := \left(\frac{c_0\log\log n_1}{\log n_1}\right)^{1/\alpha_*}\in(0,1),
		\end{equation}
		where $\alpha_*$ is defined in \eqref{eq:alpha_star_def} and $c_0>0$ is a constant depending only on the fixed problem data and $N_{\rm in}$. Let the spline resolution levels $\ell_1,\ldots,\ell_{N_{\rm in}},\ell_v$ and the architecture parameters of the hypothesis class $\cF_M$ in Definition~\ref{def:mimo_hypothesis_class} be chosen according to Theorem~\ref{theorem_mimo_main} for this $\varepsilon$, with output bound $\zeta_M:=A_v+1$. Then the hypothesis class $\cF_M$ has total number of nonzero parameters
		\begin{equation}\label{eq:main_gen_Ktot}
			K_{\rm tot} \le C' n_1^{1/2},
		\end{equation}
		and the empirical risk minimizer $\widehat{\cM}_{\mathcal S}\in\cF_M$ defined in \eqref{eq:erm_definition} satisfies
		\begin{equation}\label{eq:main_generalization_bound}
			\mathcal E(\widehat{\cM}_{\mathcal S})
			\le C\left(\frac{\log\log n_1}{\log n_1}\right)^{2/\alpha_*},
		\end{equation}
		where $C,C'>0$ are constants depending only on the fixed problem data, $N_{\rm in}$, and (for $C$) $\sigma$, and are independent of the sample sizes $n_1,\ldots,n_{N_{\rm in}},n_y$.
	\end{theorem}
	
	\begin{proof}
		For any operator $\cM_{\boldsymbol{\theta}}\in\cF_M$, define the global supremum norm on the encoded domain $\mathbf{\Omega}_{\rm enc}:=\bigl(\prod_{i=1}^{N_{\rm in}}\lbrack -R_i,R_i\rbrack^{N_i}\bigr)\times\lbrack 0,1\rbrack^{d_v}$ by
		\[
		\norm{\cM_{\boldsymbol{\theta}}}_{\infty,\infty}
		:= \sup_{\bu_i\in\lbrack -R_i,R_i\rbrack^{N_i},\,1\le i\le N_{\rm in}}
		\sup_{\mathbf{y}\in\lbrack 0,1\rbrack^{d_v}}
		\left|\cM_{\boldsymbol{\theta}}(\bu_1,\ldots,\bu_{N_{\rm in}})(\mathbf{y})\right|.
		\]
		For $\tau>0$, let $\mathcal N(\tau,\cF_M,\norm{\cdot}_{\infty,\infty})$ denote the $\tau$-covering number of $\cF_M$ with respect to $\norm{\cdot}_{\infty,\infty}$, i.e., the minimal cardinality of a subset $\cF_M^*\subset\cF_M$ such that for every $\cM_{\boldsymbol{\theta}}\in\cF_M$ there exists $\cM_{\boldsymbol{\theta}}^*\in\cF_M^*$ satisfying $\norm{\cM_{\boldsymbol{\theta}}-\cM_{\boldsymbol{\theta}}^*}_{\infty,\infty}\le\tau$.

		To analyze the generalization error $\mathcal E(\widehat{\cM}_{\mathcal S})$ in \eqref{eq:population_risk}, for any input tuple $\mathsf{u}=(u_1,\ldots,u_{N_{\rm in}})\in U_1\times\cdots\times U_{N_{\rm in}}$, denote its encoded spline coefficient tuple by $\boldsymbol{\lambda}(\mathsf{u}):=\bigl(\boldsymbol{\lambda}_{\ell_1}(u_1),\ldots,\boldsymbol{\lambda}_{\ell_{N_{\rm in}}}(u_{N_{\rm in}})\bigr)$. For each multi-index $\mathbf{i}=(i_1,\ldots,i_{N_{\rm in}})\in\prod_{r=1}^{N_{\rm in}}\{1,\ldots,n_r\}$ in the training dataset $\mathcal S$, write
		\[
		\mathsf{u}_{\mathbf{i}} := \bigl(u_{i_1}^{(1)},u_{i_1,i_2}^{(2)},\ldots,u_{i_1,\ldots,i_{N_{\rm in}}}^{(N_{\rm in})}\bigr),
		\qquad \mathbf{y}_{\mathbf{i},j} := \mathbf{y}_{i_1,\ldots,i_{N_{\rm in}},j},
		\qquad \xi_{\mathbf{i},j} := \xi_{i_1,\ldots,i_{N_{\rm in}},j},
		\qquad v_{\mathbf{i},j} := v_{i_1,\ldots,i_{N_{\rm in}},j}.
		\]
		Following the proof strategy of Theorem~7 in \cite{liu2026neural}, we decompose $\mathcal E(\widehat{\cM}_{\mathcal S})$ by adding and subtracting twice the noiseless empirical error:
		\begin{equation}\label{eq:gen_error_decomp}
			\mathcal E(\widehat{\cM}_{\mathcal S}) = \mathcal T_1 + \mathcal T_2,
		\end{equation}
		where
		\begin{align}
			\mathcal T_1 &:= 2\,\mathbb E_{\mathcal S}\left[\frac{1}{n}\sum_{\mathbf{i}}\sum_{j=1}^{n_y}
			\left|\widehat{\cM}_{\mathcal S}\bigl(\boldsymbol{\lambda}(\mathsf{u}_{\mathbf{i}})\bigr)(\mathbf{y}_{\mathbf{i},j})
			- M(\mathsf{u}_{\mathbf{i}})(\mathbf{y}_{\mathbf{i},j})\right|^2\right],\label{eq:def_T1_gen}\\
			\mathcal T_2 &:= \mathbb E_{\mathcal S}\,\mathbb E_{\mathsf{u},\mathbf{y}}\left[
			\left|\widehat{\cM}_{\mathcal S}\bigl(\boldsymbol{\lambda}(\mathsf{u})\bigr)(\mathbf{y})
			- M(\mathsf{u})(\mathbf{y})\right|^2\right]
			- 2\,\mathbb E_{\mathcal S}\left[\frac{1}{n}\sum_{\mathbf{i}}\sum_{j=1}^{n_y}
			\left|\widehat{\cM}_{\mathcal S}\bigl(\boldsymbol{\lambda}(\mathsf{u}_{\mathbf{i}})\bigr)(\mathbf{y}_{\mathbf{i},j})
			- M(\mathsf{u}_{\mathbf{i}})(\mathbf{y}_{\mathbf{i},j})\right|^2\right].\label{eq:def_T2_gen}
		\end{align}
		The following lemma provides an upper bound for $\mathcal T_1$. Its proof is presented in Section~\ref{app:proof_T1_bound}.
		\begin{lemma}[Upper bound for the empirical risk term $\mathcal T_1$]
			\label{lem:T1_bound}
			Under Setting~\ref{setting:hierarchical_training} and Definition~\ref{def:mimo_hypothesis_class}, let $\widehat{\cM}_{\mathcal S}\in\cF_M$ be the empirical risk minimizer in \eqref{eq:erm_definition}. Then for any $\tau\in(0,1)$, the term $\mathcal T_1$ defined in \eqref{eq:def_T1_gen} satisfies
			\begin{equation}\label{eq:T1_final_bound}
				\begin{aligned}
					\mathcal T_1 \le &4\inf_{\cM_{\boldsymbol{\theta}}\in\cF_M}\sup_{\mathsf{u}\in U_1\times\cdots\times U_{N_{\rm in}}}\sup_{\mathbf{y}\in\lbrack 0,1\rbrack^{d_v}}
					\left|\cM_{\boldsymbol{\theta}}\bigl(\boldsymbol{\lambda}(\mathsf{u})\bigr)(\mathbf{y}) - M(\mathsf{u})(\mathbf{y})\right|^2\\
					&+ \frac{48\sigma^2\bigl(\log\mathcal N(\tau,\cF_M,\norm{\cdot}_{\infty,\infty})+1\bigr)}{n}
					+ (8\sigma+4)\tau.
				\end{aligned}
			\end{equation}
		\end{lemma}
		Let $\varepsilon\in(0,1)$ be given as in \eqref{eq:epsilon_choice_gen} (with $c_0$ specified below), let the spline levels and architecture parameters of $\cF_M$ be chosen according to Theorem~\ref{theorem_mimo_main} with $\zeta_M=A_v+1$, and let $\cM_{\boldsymbol{\theta}}^*$ be the approximating operator constructed in Theorem~\ref{theorem_mimo_main}. By Theorem~\ref{theorem_mimo_main}, $\cM_{\boldsymbol{\theta}}^*$ has the architecture \eqref{eq:hypothesis_class_arch} with modality networks in $\cF_i$, output networks in $\cF_v$, coefficients bounded in magnitude by $C_{\lambda,v}A_v\le\kappa_c$, and satisfies
		\begin{equation}\label{eq:approx_star_bound}
			\sup_{\mathsf{u}\in U_1\times\cdots\times U_{N_{\rm in}}}\sup_{\mathbf{y}\in\lbrack 0,1\rbrack^{d_v}}
			\left|\cM_{\boldsymbol{\theta}}^*\bigl(\boldsymbol{\lambda}(\mathsf{u})\bigr)(\mathbf{y}) - M(\mathsf{u})(\mathbf{y})\right| \le \varepsilon.
		\end{equation}
		To verify that $\cM_{\boldsymbol{\theta}}^*$ also satisfies the uniform output bound \eqref{eq:hypothesis_output_bound} and thus belongs to $\cF_M$, note that by \eqref{eq:functional_stability} in Lemma~\ref{lemma_functional}, both the functional approximation bound $\sup_{\bz_i\in[-R_i,R_i]^{N_i}}|f(\mathcal R_{\ell_i}\bz_i)-f_{\boldsymbol{\theta}}(\bz_i)|\le\delta/2\le\delta$ and the sum bound $\sup_{\bz_i\in[-R_i,R_i]^{N_i}}\sum_{r_i=1}^{H_i}p_{i,r_i}(\bz_i)\le 1+B^{-1}$ hold on the entire encoded cube $[-R_i,R_i]^{N_i}$. Since $\mathcal R_{\ell_i}\bz_i\in\widetilde U_i$ for every $\bz_i\in[-R_i,R_i]^{N_i}$ (Definition~\ref{definition_enlarged_space_U}) and $M:\widetilde U_1\times\cdots\times\widetilde U_{N_{\rm in}}\to V$ (Assumption~\ref{assumption_multi_input_operator}), repeating the induction in the proof of Theorem~\ref{theorem_mimo_main} with $u_i$ replaced by $\mathcal R_{\ell_i}\bz_i$ (and $\bu_i$ by $\bz_i$) yields
		\[
		\sup_{\bz_i\in[-R_i,R_i]^{N_i},\,1\le i\le N_{\rm in}}\sup_{\mathbf{y}\in[0,1]^{d_v}}
		\left|M(\mathcal R_{\ell_1}\bz_1,\ldots,\mathcal R_{\ell_{N_{\rm in}}}\bz_{N_{\rm in}})(\mathbf{y})
		- \cM_{\boldsymbol{\theta}}^*(\bz_1,\ldots,\bz_{N_{\rm in}})(\mathbf{y})\right| \le \varepsilon.
		\]
		As $\norm{M(\mathcal R_{\ell_1}\bz_1,\ldots,\mathcal R_{\ell_{N_{\rm in}}}\bz_{N_{\rm in}})}_\infty\le A_v$, the triangle inequality gives $\norm{\cM_{\boldsymbol{\theta}}^*}_{\infty,\infty}\le A_v+\varepsilon<A_v+1=\zeta_M$, confirming that $\cM_{\boldsymbol{\theta}}^*\in\cF_M$. Substituting \eqref{eq:approx_star_bound} into Lemma~\ref{lem:T1_bound} therefore gives, for any $\tau\in(0,1)$,
		\begin{equation}\label{eq:T1_plugged}
			\mathcal T_1 \le 4\varepsilon^2
			+ \frac{48\sigma^2\bigl(\log\mathcal N(\tau,\cF_M,\norm{\cdot}_{\infty,\infty})+1\bigr)}{n}
			+ (8\sigma+4)\tau.
		\end{equation}
		
		The term $\mathcal T_2$ can be bounded by the following lemma (see a proof in Section~\ref{app:proof_T2_bound}).
		\begin{lemma}[Upper bound for the hierarchical concentration term $\mathcal T_2$]
			\label{lem:T2_bound}
			Under Setting~\ref{setting:hierarchical_training} and Definition~\ref{def:mimo_hypothesis_class}, assume that $\norm{M(\mathsf{u})}_\infty\le A_v$ for all $\mathsf{u}\in U_1\times\cdots\times U_{N_{\rm in}}$ and $\zeta_M+A_v\ge1$. Then for any $\tau\in(0,1)$, the term $\mathcal T_2$ defined in \eqref{eq:def_T2_gen} satisfies
			\begin{equation}\label{eq:T2_final_bound}
				\mathcal T_2
				\le \frac{28(\zeta_M+A_v)^2}{3}\,\frac{\log\mathcal N(\tau,\cF_M,\norm{\cdot}_{\infty,\infty})+1}{n_1}
				+ 6(\zeta_M+A_v)\tau.
			\end{equation}
		\end{lemma}
		By Assumption~\ref{assumption_multi_input_operator}, $\norm{M(\mathsf{u})}_\infty\le A_v$ for all $\mathsf{u}\in U_1\times\cdots\times U_{N_{\rm in}}$, and since $\zeta_M=A_v+1$, we have $\zeta_M+A_v=2A_v+1\ge1$. Thus Lemma~\ref{lem:T2_bound} gives, for any $\tau\in(0,1)$,
		\begin{equation}\label{eq:T2_plugged}
			\mathcal T_2 \le \frac{28(2A_v+1)^2}{3}\,\frac{\log\mathcal N(\tau,\cF_M,\norm{\cdot}_{\infty,\infty})+1}{n_1}
			+ 6(2A_v+1)\tau.
		\end{equation}
		Combining \eqref{eq:T1_plugged} and \eqref{eq:T2_plugged} in the decomposition \eqref{eq:gen_error_decomp}, and noting that $n=n_1n_y\prod_{r=2}^{N_{\rm in}}n_r\ge n_1$ (so that $n^{-1}\le n_1^{-1}$), we obtain for any $\tau\in(0,1)$,
		\begin{equation}\label{eq:combined_T1_T2}
			\mathcal E(\widehat{\cM}_{\mathcal S}) = \mathcal T_1 + \mathcal T_2
			\le 4\varepsilon^2 + C_3\left(\frac{\log\mathcal N(\tau,\cF_M,\norm{\cdot}_{\infty,\infty})+1}{n_1} + \tau\right),
		\end{equation}
		where $C_3:=\max\bigl\{48\sigma^2+\frac{28}{3}(2A_v+1)^2,\,8\sigma+4+6(2A_v+1)\bigr\}$ depends only on $A_v$ and $\sigma$.
		
		The following lemma provides an upper bound of the covering number (see a proof in Section~\ref{app:proof_mimo_covering_number}).
		\begin{lemma}[Covering number of the multi-input neural operator class $\cF_M$]
			\label{lem:mimo_covering_number}
			Let $\cF_M$ be the multi-input neural operator class in Definition~\ref{def:mimo_hypothesis_class} with $\kappa_i,\kappa_v,\kappa_c\ge1$. Set $T:=N_v\prod_{i=1}^{N_{\rm in}}H_i$, $\bar p_i:=\max\{p_i,N_i\}$ ($1\le i\le N_{\rm in}$), and $\bar p_v:=\max\{p_v,d_v\}$. Then for any $\tau\in(0,1)$,
			\begin{equation}\label{eq:mimo_covering_general}
				\begin{aligned}
					&\log\mathcal N(\tau,\cF_M,\norm{\cdot}_{\infty,\infty})\\
					\le& T\log\left(\frac{4T\kappa_c}{\tau}\right)
					+ \sum_{i=1}^{N_{\rm in}}H_iK_i\log\left(\frac{12(N_{\rm in}+1)T\kappa_cR_i(L_i+1)^2(\bar p_i+2)\kappa_i^{L_i+1}\bar p_i^{L_i+2}}{\tau}\right)\\
					&\quad + N_vK_v\log\left(\frac{12(N_{\rm in}+1)T\kappa_c(L_v+1)^2(\bar p_v+2)\kappa_v^{L_v+1}\bar p_v^{L_v+2}}{\tau}\right).
				\end{aligned}
			\end{equation}
			In particular, when the architecture parameters of $\cF_M$ are chosen according to Theorem~\ref{theorem_mimo_main} for a target accuracy $\varepsilon\in(0,1)$, there exists a constant $C_{\mathcal N}>0$ depending only on the fixed problem data and $N_{\rm in}$ (independent of $\varepsilon$ and $\tau$) such that
			\begin{equation}\label{eq:mimo_covering_eps}
				\log\mathcal N(\tau,\cF_M,\norm{\cdot}_{\infty,\infty})
				\le C_{\mathcal N}\exp\!\left\{C_{\mathcal N}\left(\sum_{i=1}^{N_{\rm in}}\varepsilon^{-d_i/s_i}\right)\log\frac{2}{\varepsilon}\right\}\log\frac{2}{\tau}
				\le C_{\mathcal N}\exp\!\left\{C_{\mathcal N}\varepsilon^{-\alpha_*}\log\frac{2}{\varepsilon}\right\}\log\frac{2}{\tau}.
			\end{equation}
			Moreover, the total number of nonzero parameters $K_{\rm tot}$ of $\cF_M$ in \eqref{eq:hypothesis_K_tot} satisfies
			\begin{equation}\label{eq:mimo_Ktot_eps}
				K_{\rm tot} \le \sum_{i=1}^{N_{\rm in}} H_i K_i + N_v K_v + T
				\le C_{\mathcal N}\exp\!\left\{C_{\mathcal N}\left(\sum_{i=1}^{N_{\rm in}}\varepsilon^{-d_i/s_i}\right)\log\frac{2}{\varepsilon}\right\}
				\le C_{\mathcal N}\exp\!\left\{C_{\mathcal N}\varepsilon^{-\alpha_*}\log\frac{2}{\varepsilon}\right\}.
			\end{equation}
		\end{lemma}
		
		Assume $n_1\ge3$ and set $\tau:=n_1^{-1}\in(0,1)$. Applying the covering-number estimate \eqref{eq:mimo_covering_eps} from Lemma~\ref{lem:mimo_covering_number} gives
		\[
		\log\mathcal N(n_1^{-1},\cF_M,\norm{\cdot}_{\infty,\infty})
		\le C_{\mathcal N}\exp\!\left\{C_{\mathcal N}\varepsilon^{-\alpha_*}\log\frac{2}{\varepsilon}\right\}\log(2n_1),
		\]
		and substituting this into \eqref{eq:combined_T1_T2} yields
		\begin{equation}\label{eq:tradeoff_before_choice}
			\mathcal E(\widehat{\cM}_{\mathcal S})
			\le 4\varepsilon^2
			+ C_4\,\frac{\exp\!\left\{C_{\mathcal N}\varepsilon^{-\alpha_*}\log(2/\varepsilon)\right\}\log(2n_1)}{n_1},
		\end{equation}
		where $C_4:=C_3(C_{\mathcal N}+2)$ depends only on the fixed problem data, $N_{\rm in}$, and $\sigma$.
		
		Now choose $c_0:=\frac{2C_{\mathcal N}}{\alpha_*}$ in \eqref{eq:epsilon_choice_gen}, so that
		\[
		\varepsilon = \left(\frac{2C_{\mathcal N}\log\log n_1}{\alpha_*\log n_1}\right)^{1/\alpha_*}.
		\]
		For sufficiently large $n_1$ (specifically, such that $\frac{2C_{\mathcal N}\log\log n_1}{\alpha_*\log n_1}<1$ and $\log\log n_1\ge\frac{2^{\alpha_*}\alpha_*}{2C_{\mathcal N}}$), we have $\varepsilon\in(0,1)$, $\varepsilon^{-\alpha_*}=\frac{\alpha_*\log n_1}{2C_{\mathcal N}\log\log n_1}$, and
		\[
		\log\frac{2}{\varepsilon}
		= \frac{1}{\alpha_*}\log\left(\frac{2^{\alpha_*}\alpha_*\log n_1}{2C_{\mathcal N}\log\log n_1}\right)
		\le \frac{1}{\alpha_*}\log\log n_1.
		\]
		Consequently,
		\[
		C_{\mathcal N}\varepsilon^{-\alpha_*}\log\frac{2}{\varepsilon}
		\le C_{\mathcal N}\cdot\frac{\alpha_*\log n_1}{2C_{\mathcal N}\log\log n_1}\cdot\frac{1}{\alpha_*}\log\log n_1
		= \frac{1}{2}\log n_1,
		\]
		so that
		\[
		\exp\!\left\{C_{\mathcal N}\varepsilon^{-\alpha_*}\log\frac{2}{\varepsilon}\right\} \le n_1^{1/2}.
		\]
		Substituting this bound into \eqref{eq:mimo_Ktot_eps} gives $K_{\rm tot}\le C_{\mathcal N}n_1^{1/2}$, proving \eqref{eq:main_gen_Ktot} with $C':=C_{\mathcal N}$. Substituting the same bound into \eqref{eq:tradeoff_before_choice} yields
		\[
		\mathcal E(\widehat{\cM}_{\mathcal S})
		\le 4\left(\frac{2C_{\mathcal N}\log\log n_1}{\alpha_*\log n_1}\right)^{2/\alpha_*}
		+ C_4\,\frac{\log(2n_1)}{n_1^{1/2}}
		\le C\left(\frac{\log\log n_1}{\log n_1}\right)^{2/\alpha_*},
		\]
		which proves \eqref{eq:main_generalization_bound}.
	\end{proof}

	\begin{remark}[Interpretation of Theorem~\ref{theorem_generalization_main}]
		\label{rem:generalization_discussion}
		We discuss how the input modalities, network size, and sampling scheme affect the bound in Theorem~\ref{theorem_generalization_main} and how it compares with earlier results.
		\begin{enumerate}
			\item \textbf{Effect of individual modalities.}
			Each input is encoded separately at a resolution determined by its
			domain dimension $d_i$ and smoothness $s_i$. For a fixed number of
			inputs, the largest term in $\sum_i\varepsilon^{-d_i/s_i}$
			determines the leading order of this sum as $\varepsilon\to0$.
			This explains why the exponent in \eqref{eq:main_generalization_bound}
			is $2/\alpha_*=2\min_i(s_i/d_i)$. Adding a modality with
			$d_i/s_i\le\alpha_*$ may increase the network size but leaves this
			exponent unchanged. The output ratio $d_v/s_v$ affects the number
			of output basis functions and enters the parameter bound only through
			a polynomial factor in $\varepsilon^{-1}$.

			\item \textbf{Network size and statistical accuracy.}
			The exponent $1/2$ in $K_{\rm tot}\le C'n_1^{1/2}$ is independent
			of $\alpha_*$ because the target accuracy in
			\eqref{eq:epsilon_choice_gen} already accounts for the input
			dimensions and smoothness. In fact, for any fixed $\beta\in(0,1)$,
			choosing $c_0$ sufficiently large in \eqref{eq:epsilon_choice_gen}
			gives $K_{\rm tot}=O(n_1^\beta)$. By
			\eqref{eq:tradeoff_before_choice}, the estimation term is then
			$O(n_1^{\beta-1}\log n_1)$, which decays faster than the squared
			approximation error bound $\varepsilon^2$. Thus the same logarithmic
			rate holds for each such $\beta$, with different constants.

			\item \textbf{Role of hierarchical sampling.}
			Observations sharing an outer input can be dependent.
			Consequently, the concentration bound for $\mathcal T_2$ in
			\eqref{eq:T2_plugged} uses the number $n_1$ of independent outer
			samples. By contrast, the noise contribution in
			\eqref{eq:T1_plugged} scales with $\sigma^2/n$, where
			$n=n_y\prod_{r=1}^{N_{\rm in}}n_r$ counts all observations.
			For example, evaluating each output at more spatial locations
			reduces the noise contribution but leaves the concentration
			bound unchanged at fixed $n_1$.

			\item \textbf{Comparison with prior work.}
			For a single input, the theorem recovers the rate in~\cite{liu2026neural}.
			For multiple inputs, each encoding requires only $O(N_i)$ point
			evaluations of input $i$ (Remark~\ref{rem:explicit_spline_coefficients}),
			and training uses noisy output values without derivative data.
			This corresponds to the case $\ell=0$ in~\cite{yang2026generalization}.
			The uniform stability of local B-spline quasi-interpolation
			(Lemma~\ref{lemma_de_boor}) avoids the additional logarithmic
			factors arising from the growth of the Lebesgue constant for
			global Chebyshev interpolation.
		\end{enumerate}
	\end{remark}

\section{Extension to general activation functions}
\label{sec:general_activation}

We now extend the approximation and generalization results of
Theorems~\ref{theorem_mimo_main} and~\ref{theorem_generalization_main}
to a broader class of activation functions. The spline encoding and
tensor-product fusion remain unchanged. To recover the approximation
bound, we construct networks with activation $\varphi$ that approximate
the input grid weights and output B-splines while controlling both
network size and weight magnitudes. We then show how the Lipschitz
constant of $\varphi$ enters the covering number estimate and use this
estimate to recover the same generalization rate.

\subsection{Neural network approximation of B-splines}
Write $\varphi$ for the activation and retain $\sigma^2$ for the noise variance proxy
in Setting~\ref{setting:hierarchical_training}. We use the following zeroth-order
version of the activation conditions in \cite{yang2025deep}.

\begin{assumption}\label{ass:ga_activation}
The function $\varphi:\R\to\R$ is continuous and is $C^4$ on a neighborhood
of a point $a$ with $\varphi''(a)\ne0$. For $H(t)=\mathbf 1_{\{t>0\}}$,
there is a function $g$ of one of the following forms, with fixed constants
$b_0,b_1$ and $b_1\ne0$:
\[
 g(t)=b_0+b_1\varphi(t)
 \qquad\text{or}\qquad
 g(t)=b_1\frac{\varphi(t)-\varphi(0)}{t},\quad t\ne0.
\]
In either case $|g(t)-H(t)|\le C_\varphi\min\{1,|t|^{-1}\}$ for $t\ne0$.
\end{assumption}
The first case includes the logistic sigmoid and an affine normalization of $\tanh$. GELU satisfies the second condition since $\varphi(t)/t$ is the standard normal distribution function. For further discussion, see \cite{yang2025deep}.

Under Assumption~\ref{ass:ga_activation}, we can approximate each B-spline
atom by a network with activation $\varphi$ whose size is independent of
the resolution level and the target accuracy. The weight bound depends
on both quantities.

\begin{lemma}[Uniform approximation of a B-spline atom]\label{lem:ga_atom}
Fix integers $d\ge1$ and $k\ge2$, and let $0<\eta<1$. For each level $\ell\ge0$ and
$\mathbf m\in I_\ell$, there is a $\varphi$-network $q_{\mathbf m}:[0,1]^d\to[0,1]$ satisfying
\[
 \norm{q_{\mathbf m}-B_{\ell,\mathbf m}}_{L^\infty([0,1]^d)}\le\eta,
 \qquad L,p,K\le C,\qquad \kappa\le C(2^\ell/\eta)^C,\qquad C=C_{\varphi,d,k}.
\]
\end{lemma}
The proof is given in Section~\ref{app:proof_ga_atom}.

\subsection{Approximation of multi-input operators}
Set $m=N_{\rm in}$. Let $\cF_M^\varphi$ denote the class in
Definition~\ref{def:mimo_hypothesis_class} with activation $\varphi$ and
scalar features valued in $[0,1]$ on their respective input boxes.

\begin{corollary}[Multi-input operator approximation]\label{cor:ga_mol}
Let $M$ be the $m$-input operator in
Assumption~\ref{assumption_multi_input_operator}.
Under Assumptions~\ref{assumption_inputs} and~\ref{ass:ga_activation},
for every $0<\varepsilon<1$, the architecture
\eqref{eq:main_architecture} admits a uniform approximant to $M$
with error at most $\varepsilon$ and
\[
 \zeta_M=A_v+1,\qquad
 K_{\rm tot}\le C\exp\!\left\{C\varepsilon^{-\alpha_*}\log(2/\varepsilon)\right\},
\]
where $\alpha_*$ is given by \eqref{eq:alpha_star_def}. For indexed MOL,
apply this to $M(u,w)=\cM(w)(u)$ as in Remark~\ref{rem:indexed_many}
under Assumption~\ref{assumption_indexing_mol}.
\end{corollary}

\begin{proof}
Use the levels, grid meshes $h_i$ and coefficients of Theorem~\ref{theorem_mimo_main}
at tolerance $c\varepsilon$. Set $T=N_v\prod_i H_i$ and
$b=\varepsilon/[2(m+1)\kappa_cT]$. For each nodal weight $P_{i,r}$,
approximate its $N_i$ hats to $b/(2N_i)$ and apply the product network $\Pi_{N_i,b/2}$ from Lemma~\ref{lem:ga_product} in Section~\ref{app:proof_ga_atom}.
By Lemmas~\ref{lem:ga_atom} and~\ref{lem:ga_product},
\[
 \norm{p_{i,r}-P_{i,r}}_\infty\le N_i\frac{b}{2N_i}+\frac b2=b,
 \qquad \norm{q_{\mathbf m}-B_{\ell_v,\mathbf m}}_\infty\le b .
\]
Convex grid interpolation, \eqref{eq:extended_lipschitz}, and telescoping
the $m+1$ factors in \eqref{eq:main_architecture} give, for all
$u_i\in\widetilde U_i$ and $\bz_i\in[-R_i,R_i]^{N_i}$,
\[
 \begin{aligned}
 \norm{M(u_1,\ldots,u_m)-\cM_{\boldsymbol\theta}(\bz_1,\ldots,\bz_m)}_\infty
 &\le C_{Q,v}A_v2^{-\ell_vs_v}+(m+1)\kappa_cTb \\
 &\quad+\sum_i\Lambda_i\bigl(\norm{u_i-\mathcal R_{\ell_i}\bz_i}_\infty+h_i\bigr).
 \end{aligned}
\]
Taking $\bz_i=\bu_i$ gives error at most $\varepsilon$ by
Lemma~\ref{lemma_spline_approx} for sufficiently small $c>0$.
Taking $u_i=\mathcal R_{\ell_i}\bz_i$ gives \eqref{eq:hypothesis_output_bound}
with $\zeta_M=A_v+1$.
The hat products have $L_i=O(\log(2N_i))$, $p_i,K_i=O(N_i)$ and
$\kappa_i\le C[(1+h_i^{-1})N_i/b]^C$.
With $K_v=O(1)$, the counts \eqref{eq:main_input_count}, \eqref{eq:main_H}
and \eqref{eq:main_output_count} give the claim by \eqref{eq:hypothesis_K_tot}.
\end{proof}

\begin{remark}[Sobolev approximation in the output variable]\label{rem:ga_sobolev}
Let $1\le r<s_v$ be an integer and $k_v\ge s_v+1$. Under the order-$r$
activation hypotheses of Yang and He~\cite[Theorem~3]{yang2025deep},
each output atom $B_{\ell_v,\mathbf m}\in W^{s_v,\infty}([0,1]^{d_v})$
admits arbitrarily accurate network approximations in $W^{r,\infty}$.
For $v,w\in V$, spline quasi-interpolation and interpolation of derivatives give
\begin{align*}
 \norm{v-Q_{\ell_v}v}_{W^{r,\infty}}
 &\le C A_v 2^{-\ell_v(s_v-r)},\\
 \norm{v-w}_{W^{r,\infty}}
 &\le C A_v^{r/s_v}\norm{v-w}_\infty^{1-r/s_v}.
\end{align*}
Together with \eqref{eq:extended_lipschitz}, these estimates extend the construction
of Corollary~\ref{cor:ga_mol} to arbitrarily small output error in
$W^{r,p}([0,1]^{d_v})$, $1\le p\le\infty$. At each fixed mesh, only the
output atoms require derivative control.
\end{remark}

\subsection{Generalization error}

Throughout this subsection, $\varphi$ denotes the activation function
in the branch and trunk subnetworks of \eqref{eq:main_architecture}.
Assume that $\varphi(0)=0$ and set
\[
 \Lambda:=1\vee\operatorname{Lip}(\varphi)<\infty.
\]
For every $A>0$, the rescaled activation
$\varphi_A(t)=A^{-1}\varphi(At)$ satisfies
$\operatorname{Lip}(\varphi_A)=\operatorname{Lip}(\varphi)$.
Any affine weights used to implement this rescaling are included
in the parameter bounds.

For each $\varepsilon$, equip $\cF_M^\varphi$ with the network sizes,
parameter bounds, and uniform output bound $A_v+1$ from
Corollary~\ref{cor:ga_mol}. We extend the ReLU covering bound in \eqref{eq:mimo_covering_general}
to the activation $\varphi$. Following the parameter discretization
argument of \cite[Lemma~17]{liu2026neural}, we track the factor $\Lambda$
at each hidden layer.

\begin{lemma}\label{lem:mol_lipschitz_entropy}
Let $P$ be the total number of scalar weights, biases, and output
coefficients in the architecture. Suppose that at most $K=K_{\rm tot}$
of these parameters are nonzero, where $1\le K\le P$.

Each of the $T=N_v\prod_{i=1}^m H_i$ summands in
\eqref{eq:main_architecture} contains one factor of each type
$j\in\mathcal J=\{1,\ldots,m,v\}$, where $1,\ldots,m$ index the
branches and $v$ indexes the trunk. A type-$j$ factor has $L_j$
affine layers, at most $w_j$ incoming weights per unit, and inputs
satisfying $\|x\|_\infty\le R_j$. Its weights and biases are bounded
in absolute value by $\kappa_j$, and the output coefficients are
bounded by $\kappa_c$. Write $\bar\kappa_j=\max\{1,\kappa_j\}$,
$\bar\kappa_c=\max\{1,\kappa_c\}$, and
$\Lambda=\max\{1,\operatorname{Lip}(\varphi)\}$. Set
\[
 a_j=(w_j+1)\bar\kappa_j,\qquad
 B_j=\max\{1,R_j\}\,a_j(\Lambda a_j)^{L_j-1}.
\]
Then, for every $\eta>0$,
\begin{equation}\label{eq:mol_lipschitz_entropy}
 \log\mathcal N(\eta,\cF_M^\varphi,\|\cdot\|_\infty)
 \le K\log\frac{eP}{K}
    +K\log\left(1+\frac{2C_\Lambda}{\eta}\right),
\end{equation}
where
\[
 C_\Lambda
 =T\bar\kappa_c
  \Bigl(1+\sum_{j\in\mathcal J}L_j\Bigr)
  \prod_{j\in\mathcal J}B_j .
\]
\end{lemma}
The proof is given in Section~\ref{app:proof_ga_entropy}.

Let $D=\sum_{j\in\mathcal J}(L_j-1)$ be the total number of hidden
layers across the factors in one summand. With the architecture and
parameter bounds fixed, $C_\Lambda=C_1\Lambda^D$, where $C_1$ is
the value at $\Lambda=1$. Thus the activation contributes at most
$KD\log\Lambda$ to the entropy bound, since
\[
 K\log\left(1+\frac{2C_\Lambda}{\eta}\right)
 \le K\log\left(1+\frac{2C_1}{\eta}\right)+KD\log\Lambda .
\]
For fixed $\Lambda$, substituting the size, depth, and weight bounds
from the proof of Corollary~\ref{cor:ga_mol} into
\eqref{eq:mol_lipschitz_entropy} gives the same order as in
\eqref{eq:mimo_covering_eps}. Hence, for $0<\varepsilon,\eta<1$,
\begin{equation}\label{eq:mol_gated_entropy_rate}
 H_\varepsilon(\eta)
 :=\log\!\bigl(2\mathcal N(\eta,\cF_M^\varphi,
                           \|\cdot\|_\infty)\bigr)
 \le
 C\exp\!\left\{C\varepsilon^{-\alpha_*}\log(2/\varepsilon)\right\}
 \log(2/\eta).
\end{equation}

Combining the entropy bound in \eqref{eq:mol_gated_entropy_rate} with the risk decomposition in the proof of Theorem~\ref{theorem_generalization_main} yields the following generalization bound.

\begin{corollary}
\label{thm:mol_gated_generalization}
Under the assumptions of Corollary~\ref{cor:ga_mol} and the sampling
and noise assumptions of Theorem~\ref{theorem_generalization_main},
let $\widehat{\cM}_{\mathcal S}$ be the empirical risk minimizer
defined by \eqref{eq:erm_definition} with $\cF_M$ replaced by
$\cF_M^\varphi$. We measure its generalization error by
\eqref{eq:population_risk}. As in Setting~\ref{setting:hierarchical_training},
$n_1$ denotes the number of independent outer samples,
$n=n_y\prod_{r=1}^{N_{\rm in}}n_r$ the total number of observations,
and $\sigma^2$ the noise variance proxy.
With $B=A_v+1$ and $0<\eta<1$,
\begin{equation}
 \label{eq:mol_gated_risk}
 \mathcal E(\widehat{\cM}_{\mathcal S})
 \le C\left[
   \varepsilon^2
   +\left(\frac{B^2}{n_1}+\frac{\sigma^2}{n}\right)
      H_\varepsilon(\eta)
   +(B+\sigma)\eta
 \right].
\end{equation}
In particular, choosing $\varepsilon$ as in \eqref{eq:epsilon_choice_gen}
with $c_0$ sufficiently large gives
\begin{equation}
 \label{eq:mol_gated_risk_rate}
 \mathcal E(\widehat{\cM}_{\mathcal S})
 \le C\left(\frac{\log\log n_1}{\log n_1}\right)^{2/\alpha_*}
\end{equation}
for all sufficiently large $n_1$.
\end{corollary}

\begin{proof}
Apply the risk decomposition from the proof of
Theorem~\ref{theorem_generalization_main} with the approximant and
output bound from Corollary~\ref{cor:ga_mol} to obtain
\eqref{eq:mol_gated_risk}; see also \cite[Lemmas~15--16]{liu2026neural}.
Taking $\eta=1/n_1$ and $c_0$ sufficiently large in
\eqref{eq:epsilon_choice_gen}, we obtain
$H_\varepsilon(1/n_1)\le n_1^{1/2}$ by \eqref{eq:mol_gated_entropy_rate}.
Since $n\ge n_1$, the estimation terms in \eqref{eq:mol_gated_risk}
are $O(n_1^{-1/2})=o(\varepsilon^2)$.
\end{proof}

\begin{remark}[Generalization beyond ReLU]
\label{rem:ga_rate}
Corollary~\ref{thm:mol_gated_generalization} gives the same
$O((\log\log n_1/\log n_1)^{2/\alpha_*})$ bound on the expected
squared $L^2$ error as Theorem~\ref{theorem_generalization_main}
for every fixed activation satisfying the assumptions of this section,
including $\tanh$ and GELU. The constants may depend on the activation.

Previous work established universal approximation for multi-input
operators ~\cite{jin2022mionet} (without showing the connection with multi-operator)
and quantitative approximation and generalization bounds for multi-input multi-operator ReLU
networks~\cite{yang2026generalization}. 
To the best of our knowledge,
this is the first result to establish a common generalization rate
for ReLU and a class of smooth activations in multi-input neural
operator learning from noisy, hierarchically sampled observations.
\end{remark}

	\section{Auxiliary lemmas and proofs}
	\label{app:concentration_proofs}
	\textcolor{black}{We first recall the standard product network construction~\cite{yarotsky2017error}.}
	\begin{lemma}[\textcolor{black}{ReLU product network}]
		\label{lem:yarotsky_product}
		Let \textcolor{black}{$D\ge1$} be an integer and let $\delta\in(0,1)$. There exists a
		ReLU network
		\[
		\mathrm{Mult}_{D,\delta}\in
		\cF(D,1,L_{\mathrm{mult}},p_{\mathrm{mult}},
		K_{\mathrm{mult}},\kappa_{\mathrm{mult}},\zeta_{\mathrm{mult}})
		\]
		such that
		\[
		\sup_{\mathbf{x}\in[0,1]^D}
		\left|\mathrm{Mult}_{D,\delta}(\mathbf{x})-\prod_{j=1}^D x_j\right|
		\le\delta,
		\quad 0\le\mathrm{Mult}_{D,\delta}(\mathbf{x})\le1,
		\]
		and $\mathrm{Mult}_{D,\delta}(\mathbf{x})=0$ for every $\mathbf{x}\in[0,1]^D$ such that
		$\prod_{j=1}^D x_j=0$. One may take
		\textcolor{black}{$L_{\mathrm{mult}}=O(\log(2D)\log(2D/\delta))$,
		$p_{\mathrm{mult}}=O(D)$,
		$K_{\mathrm{mult}}=O(D\log(2D)\log(2D/\delta))$,
		$\kappa_{\mathrm{mult}}=O(1)$, $\zeta_{\mathrm{mult}}=1$.}
		The implicit constants are absolute, and $K_{\mathrm{mult}}$ counts
		all nonzero weights and biases. \textcolor{black}{For $D=1$, we take $\mathrm{Mult}_{1,\delta}=\mathrm{Clip}_{(0,1)}$,
		which agrees with the identity on $[0,1]$.}
	\end{lemma}

	\subsection{Proof of Lemma~\ref{lemma_relu_approximation_to_spline}}
	\label{sec_proof_of_lemma_relu_approximation_to_spline}
	\begin{proof}
		\textcolor{black}{Set $\delta:=\varepsilon/(1+2dC_k)$. Applying
		Lemma~\ref{lem:yarotsky_product} with $D=r=k-1$, we define
		$\mathrm{Pow}_{r,\delta}(u):=\mathrm{Mult}_{r,\delta}(u,\ldots,u)$.
		In particular, $\mathrm{Pow}_{r,\delta}(0)=0$ and
		$\mathrm{Pow}_{1,\delta}(u)=u$ on $[0,1]$. Thus for $u\in[0,1]$,}
		\begin{equation}\label{eq:pow_err}
			\abs{\mathrm{Pow}_{r,\delta}(u)-u^r}\le \delta.
		\end{equation}
		
		For each $j\in\{0,1,\dots,k-1\}$ define
		$u_j(x):=\mathrm{Clip}_{(0,\,1-j/k)}\Bigl(\frac{x-j}{k}\Bigr).$
		Set $u_k(x):=0$. \textcolor{black}{Then $0\le u_j(x)\le1$ for all $x\in\R$, and
		$u_j(x)=0$ for $x\le0$.}
		Define
		$f(x):=\frac{1}{r!}\sum_{j=0}^k (-1)^j\binom{k}{j}\,k^{r}\,\mathrm{Pow}_{r,\delta}\bigl(u_j(x)\bigr).$
		Using \eqref{eq:defSn} and \eqref{eq:pow_err} together with $\ReLU(x-j)=k\,u_j(x)$ for $x\in[0,k]$, we obtain 
		\begin{align*}
			\abs{S_k(x)-f(x)}
			\leq & \frac{1}{r!}\sum_{j=0}^k \binom{k}{j}|k^{r}u_j^r(x) - k^r \mathrm{Pow}_{r,\delta}\bigl(u_j(x)\bigr)|
			\leq 
			\frac{1}{r!}\sum_{j=0}^k \binom{k}{j}\,k^{r} \delta
			= \frac{2^k k^{r}}{r!}\,\delta
			= C_k\,\delta.
		\end{align*}
		Hence
		\begin{equation}\label{eqn_Sk_to_f}
			\sup_{x\in[0,k]}\abs{S_k(x)-f(x)}\le C_k\,\delta.
		\end{equation}
		
		For $x\ge k$, each $u_j(x)$ saturates to the constant $1-j/k$, so $f(x)$ is constant. 
		Define
		\textcolor{black}{$\Delta:=f(k)$. Then $f(x)=\Delta$ for $x\ge k$ and $f(x)=0$
		for $x\le0$ since $\mathrm{Pow}_{r,\delta}(0)=0$.}
		Since $S_k(k)=0$, evaluating \eqref{eqn_Sk_to_f} at $x=k$ gives 
		$\abs{\Delta}\le C_k\,\delta.$

		Define 
		$\widetilde S_k(x):=\mathrm{Clip}_{(0,1)}\Bigl(f(x)-\frac{\Delta}{k}\,\mathrm{Clip}_{(0,k)}(x)\Bigr).$
		Then $\widetilde S_k(x)=0$ for $x\le 0$ and for $x\ge k$, hence $\supp(\widetilde S_k)\subset[0,k]$ and
		$0\le \widetilde S_k\le 1$.
		
		Moreover, for $x\in[0,k]$, we have $\mathrm{Clip}_{(0,k)}(x)=x$, hence
		$\widetilde S_k(x)=\mathrm{Clip}_{(0,1)}\Bigl(f(x)-\frac{\Delta}{k}x\Bigr).$
		Since $0\le S_k(x)\le 1$ on $[0,k]$, we also have $\mathrm{Clip}_{(0,1)}\bigl(S_k(x)\bigr)=S_k(x).$
		Therefore, since $\mathrm{Clip}_{(0,1)}$ is $1$-Lipschitz, for every $x\in[0,k]$,
		\[
		\begin{aligned}
			\abs{\widetilde S_k(x)-S_k(x)}
			&=
			\abs{
				\mathrm{Clip}_{(0,1)}\Bigl(f(x)-\frac{\Delta}{k}x\Bigr)
				-
				\mathrm{Clip}_{(0,1)}\bigl(S_k(x)\bigr)
			} \le
			\abs{f(x)-\frac{\Delta}{k}x-S_k(x)} \\
			&\le
			\abs{f(x)-S_k(x)}+\frac{x}{k}\abs{\Delta} \le
			C_k\delta+\abs{\Delta}
			\le 2C_k\delta.
		\end{aligned}
		\]
		Hence $\sup_{x\in\R}\abs{S_k(x)-\widetilde S_k(x)}\le 2C_k\delta.$
		Define $\widetilde S_{\ell,t,k}(x):=\widetilde S_k(2^\ell(x-t))$. Since $x\mapsto 2^\ell(x-t)$ is a bijection of $\R$,
		\[
		\sup_{x\in\R}\abs{S_{\ell,t,k}(x)-\widetilde S_{\ell,t,k}(x)}
		=
		\sup_{y\in\R}\abs{S_k(y)-\widetilde S_k(y)}
		\le 2C_k\delta.
		\]
		The function $\widetilde S_{\ell,t,k}$ vanishes outside $[t,t+kh]$ and satisfies $0\le\widetilde S_{\ell,t,k}\le1$ on $\R$.
		
		For $\mathbf{x}=(x_1,\dots,x_d)\in\R^d$, define $F_{\ell,\mathbf{t}}(\mathbf{x}):=\prod_{i=1}^d \widetilde S_{\ell,t_i,k}(x_i).$
		Then $F_{\ell,\mathbf{t}}=0$ outside $\prod_{i=1}^d[t_i,t_i+kh]$ and for $a_i,b_i\in[0,1]$,
		$\abs{\prod_{i=1}^d a_i-\prod_{i=1}^d b_i}\le \sum_{i=1}^d \abs{a_i-b_i},$
		hence
		$\sup_{\mathbf{x}\in\R^d}\abs{S_{\ell,\mathbf{t},k}^d(\mathbf{x})-F_{\ell,\mathbf{t}}(\mathbf{x})}\le 2d\,C_k\delta.$
		Now apply Lemma \ref{lem:yarotsky_product} with $D=d$ (using the identity convention when $d=1$) to define $H_{\ell,\mathbf{t}}(\mathbf{x}):=\mathrm{Mult}_{d,\delta}\bigl(\widetilde S_{\ell,t_1,k}(x_1),\dots,\widetilde S_{\ell,t_d,k}(x_d)\bigr)$ and 
		$\widehat S_{\ell,\mathbf{t},k}^d(\mathbf{x}):=\mathrm{Clip}_{(0,1)}\bigl(H_{\ell,\mathbf{t}}(\mathbf{x})\bigr).$
		
		Then $\sup_{\mathbf{x}\in\R^d}\abs{H_{\ell,\mathbf{t}}(\mathbf{x})-F_{\ell,\mathbf{t}}(\mathbf{x})}\le \delta$ and $H_{\ell,\mathbf{t}}=0$ whenever any factor is zero, hence
		$\widehat S_{\ell,\mathbf{t},k}^d$ vanishes outside the same support box. Finally,
		\[
		\sup_{\mathbf{x}\in\R^d}\abs{S_{\ell,\mathbf{t},k}^d(\mathbf{x})-\widehat S_{\ell,\mathbf{t},k}^d(\mathbf{x})}
		\le 2dC_k\delta + \delta
		=(1+2dC_k)\delta
		=\varepsilon.
		\]
		For fixed $d,k$, there are only finitely many power networks,
		all at accuracy $\delta=\varepsilon/(1+2dC_k)$. Lemma~\ref{lem:yarotsky_product}
		therefore gives depth $O(1+\log(\varepsilon^{-1}))$, width $O(1)$, and weights and biases bounded by $O(1)$.
		\textcolor{black}{The nonnegative value $\mathrm{Clip}_{(0,k)}(x)$ can be passed
		through the power network layers by one ReLU unit per layer.
		The spline combination and support correction then require only
		a constant number of additional layers of bounded width.}
		Their coefficients are bounded in terms of $k$, since
		$|\Delta|\le C_k\delta\le C_k$. The affine changes of variables contribute
		weights and biases bounded by $2^\ell(1+\norm{\mathbf{t}}_\infty)\ge 1$.
		Counting all nonzero weights and biases gives the stated $K_0$ and
		$\kappa_0$ bounds, and the final clipping gives $\zeta_0=1$.
	\end{proof}
	
	\subsection{Proof of Lemma~\ref{lemma_I_l_estimate}}
	\label{sec_proof_of_lemma_I_l_estimate}
	\begin{proof}
		Recall that $B_{\ell,\mathbf{m}}(\mathbf{x})=S^d_{\ell,h\mathbf{m},k}(\mathbf{x})$ with $h=2^{-\ell}$, and each $B_{\ell,\mathbf{m}}$ is supported in $\supp(B_{\ell,\mathbf{m}})\subset \prod_{i=1}^d [hm_i,\,hm_i+kh]$.
		
		\medskip
		
		We first estimate the cardinality of $I_\ell$. 
		By definition, $I_\ell=\{\mathbf{m}\in\Z^d:\ \supp(B_{\ell,\mathbf{m}})\cap [0,1]^d\neq\emptyset\}$. If $\mathbf{m}=(m_1,\dots,m_d)\in I_\ell$, then for each coordinate $i=1,\dots,d$, the interval $[hm_i,\,hm_i+kh]$ must intersect $[0,1]$. 
		Hence we must have $hm_i\le 1$ and $hm_i+kh\ge 0$. Since $h=2^{-\ell}$, this is equivalent to $m_i\le 2^\ell$ and $m_i\ge -k$. 
		Therefore, $m_i\in\{-k,-k+1,\dots,2^\ell\}$, so $|I_\ell|\le (2^\ell+k+1)^d$.
		Thus there exists a constant $C_I=C_I(d,k)>0$ such that $|I_\ell|\le C_I\,2^{\ell d}$ for all $\ell\in\N\cup\{0\}$.
		Conversely, $S_k$ is positive on $(0,1)$ by \eqref{eq:defSn}.
		Hence $\{0,\ldots,2^\ell-1\}^d\subset I_\ell$, which gives the lower bound.
		
		\medskip
		
		Next, fix \textcolor{black}{$\mathbf{x}=(x_1,\dots,x_d)\in\R^d$}. If $\mathbf{x}$ lies in the support box $\prod_{i=1}^d[hm_i,hm_i+kh]$, then necessarily $hm_i\le x_i\le hm_i+kh$ for every coordinate. Dividing by $h$ gives $m_i\le \frac{x_i}{h}\le m_i+k$, or equivalently, $\frac{x_i}{h}-k\le m_i\le \frac{x_i}{h}$. Hence $m_i$ must be an integer lying in a closed interval of length $k$, so there are at most $k+1$ possible choices for $m_i$. Since this holds for each of the $d$ coordinates, it follows that at most $(k+1)^d$ support boxes contain $\mathbf{x}$. Therefore one may take $J=(k+1)^d$.
		
		\medskip
		
		Finally, the shifted cardinal $B$-splines form a partition of unity on $\R^d$. Hence $\sum_{\mathbf{m}\in\Z^d} B_{\ell,\mathbf{m}}(\mathbf{x})=1$ for all $\mathbf{x}\in\R^d$. Now let $\mathbf{x}\in[0,1]^d$. If $B_{\ell,\mathbf{m}}(\mathbf{x})\neq 0$, then $\mathbf{x}\in \supp(B_{\ell,\mathbf{m}})$, so by definition of $I_\ell$ we must have $\mathbf{m}\in I_\ell$. Therefore all nonzero terms in the above sum are indexed by $I_\ell$, and so $\sum_{\mathbf{m}\in I_\ell} B_{\ell,\mathbf{m}}(\mathbf{x})=1$ for all $\mathbf{x}\in[0,1]^d$. This proves the lemma.
	\end{proof}

	\subsection{Proof of Lemma~\ref{lemma_new_function_by_spline_network}}
	\label{sec_proof_of_lemma_function}
	
	\begin{proof}
		Let $Q_\ell f$ be a local quasi-interpolant as in Lemma~\ref{lemma_de_boor}
		with $\ell$ to be specified later.
		\begin{equation}\label{eq:split_req}
			\norm{f-\mathcal N_\varepsilon}_{L^\infty([0,1]^d)}
			\le\norm{f-Q_\ell f}_{L^\infty([0,1]^d)}
			+\norm{Q_\ell f-\mathcal N_\varepsilon}_{L^\infty([0,1]^d)}.
		\end{equation}
		We choose $\ell$ and require each term to be at most $\varepsilon/2$.
		Let us first estimate the first term.
		Lemma~\ref{lemma_spline_approx} yields
		\[
		\norm{f-Q_\ell f}_{L^\infty([0,1]^d)}
		\le C_Q(2^{-\ell})^sA.
		\]
		\textcolor{black}{With $\ell$ chosen as in \eqref{eq:ell_choice_where}, we thus have
		$\norm{f-Q_\ell f}_{L^\infty([0,1]^d)}\le\varepsilon/2$.}
		With this $\ell$, let $I_\ell$ be as in Definition~\ref{def_B_lm_notation}
		and $N=|I_\ell|$. Lemma~\ref{lemma_I_l_estimate} gives
		$N\le C_I2^{\ell d}$.
		The minimality of $\ell$ gives
		$ 2^\ell\le2\max\left\{1,(2C_QA\varepsilon^{-1})^{1/s}\right\},$
		\textcolor{black}{so $N\le C_N[1+(A/\varepsilon)^{d/s}]=O(\varepsilon^{-d/s})$.}
		
		We now estimate the second term. We have
		$ (Q_\ell f)(\mathbf{x})=\sum_{\mathbf{m}\in I_\ell}c_{\mathbf{m}}B_{\ell,\mathbf{m}}(\mathbf{x}),
		c_{\mathbf{m}}:=\lambda_{\ell,\mathbf{m}}(f), \mathbf{x}\in[0,1]^d.$
		By \eqref{eqn_stab_Ql},
		$|c_{\mathbf{m}}|\le C_\lambda\norm{f}_{L^\infty([0,1]^d)}\le C_\lambda A$.
		For each $\mathbf{m}\in I_\ell$, apply Lemma~\ref{lemma_relu_approximation_to_spline}
		to the spline function $B_{\ell,\mathbf{m}}(\mathbf{x})=S_{\ell,h\mathbf{m},k}^d(\mathbf{x})$
		with target accuracy $\tau_\varepsilon$.
		This produces a network $\widehat B_{\ell,\mathbf{m}}$ such that
		\begin{equation}\label{eqn_spline_net_properties}
			\norm{B_{\ell,\mathbf{m}}-\widehat B_{\ell,\mathbf{m}}}_{L^\infty(\R^d)}
			\le\tau_\varepsilon,
			0\le\widehat B_{\ell,\mathbf{m}}\le1,
			\widehat B_{\ell,\mathbf{m}}\in\cF(d,1,L_0,p_0,K_0,\kappa_0,\zeta_0).
		\end{equation}
		Moreover,
		$\operatorname{supp}(\widehat B_{\ell,\mathbf{m}})
		\subset\prod_{i=1}^d[hm_i,hm_i+kh]$.
		Now we define the network $\mathcal N_\varepsilon$ as
		$ \mathcal N_\varepsilon(\mathbf{x}):=\sum_{\mathbf{m}\in I_\ell}c_{\mathbf{m}}\widehat B_{\ell,\mathbf{m}}(\mathbf{x}).$
		For $\mathbf{x}\in[0,1]^d$, let
		\[
		\mathcal I_\ell(\mathbf{x}):=
		\left\{\mathbf{m}=(m_1,\dots,m_d)\in I_\ell:\mathbf{x}\in\prod_{i=1}^d[hm_i,hm_i+kh]\right\}.
		\]
		By Lemma~\ref{lemma_I_l_estimate}, $|\mathcal I_\ell(\mathbf{x})| \le (k+1)^d$.
		Since both $B_{\ell,\mathbf{m}}$ and $\widehat B_{\ell,\mathbf{m}}$ vanish outside the same support box, both $B_{\ell,\mathbf{m}}(\mathbf{x})$ and $\widehat B_{\ell,\mathbf{m}}(\mathbf{x})$ vanish when
		$\mathbf{m}\notin\mathcal I_\ell(\mathbf{x})$. Therefore
		\begin{align*}
			|(Q_\ell f)(\mathbf{x})-\mathcal N_\varepsilon(\mathbf{x})|
			&\le\sum_{\mathbf{m}\in\mathcal I_\ell(\mathbf{x})}
			|c_{\mathbf{m}}|\,|B_{\ell,\mathbf{m}}(\mathbf{x})-\widehat B_{\ell,\mathbf{m}}(\mathbf{x})|\\
			&\le (k+1)^dC_\lambda A\tau_\varepsilon
			\le \varepsilon/2.
		\end{align*}
		Thus $ \norm{Q_\ell f-\mathcal N_\varepsilon}_{L^\infty([0,1]^d)}
		\le\varepsilon/2.$
		Combining two estimates gives
		$\norm{f-\mathcal N_\varepsilon}_{L^\infty([0,1]^d)}\le\varepsilon$.
		
		We finally estimate the complexity.
		Substituting $\tau_\varepsilon$ into the network estimates of
		Lemma~\ref{lemma_relu_approximation_to_spline} gives the stated depth, width,
		parameter count, and output bound $\zeta_0=1$ for each $\widehat B_{\ell,\mathbf{m}}$.
		Placing the $N$ networks $\widehat B_{\ell,\mathbf{m}}$ in parallel, retaining
		their nonnegative scalar outputs in one additional ReLU layer, and
		taking the final affine combination gives depth $O(1+\log(\tau_\varepsilon^{-1}))$
		and width $O(N)$. \textcolor{black}{Counting all nonzero weights and biases
		in the $N$ parallel subnetworks and the $N$ weights in the final sum gives
		$K_\varepsilon\le N(K_0+1)=O(N\log(2/\tau_\varepsilon))$,}
		as in \eqref{eq:Lpk_where}.
		
		From Lemma~\ref{lemma_relu_approximation_to_spline}, each scalar network satisfies
		$ \kappa_{\ell,\mathbf{m}}
		=O\bigl(2^\ell(1+\norm{h\mathbf{m}}_\infty)\bigr).$
		If $\mathbf{m}\in I_\ell$, its support box intersects $[0,1]^d$, which implies
		$\norm{h\mathbf{m}}_\infty\le1+k$ and hence $1+\norm{h\mathbf{m}}_\infty\le2+k$.
		\textcolor{black}{Thus $\kappa_0:=\max_{\mathbf{m}\in I_\ell}\kappa_{\ell,\mathbf{m}}=O(2^\ell)$.}
		The final affine layer uses coefficients $c_{\mathbf{m}}$ with
		$|c_{\mathbf{m}}|\le C_\lambda A$, \textcolor{black}{and by Lemma~\ref{lemma_I_l_estimate}, for every $\mathbf{x}\in\R^d$ at most $(k+1)^d$}
		terms $\widehat B_{\ell,\mathbf{m}}(\mathbf{x})\in[0,1]$ are nonzero, so
		\textcolor{black}{$|\mathcal N_\varepsilon(\mathbf{x})|\le(k+1)^d C_\lambda A$.
		We may therefore choose $\zeta_\varepsilon=(k+1)^d(1\vv C_\lambda A)$
		and $\kappa_\varepsilon=\max\{\kappa_0,C_\lambda A\}$.
		Since $2^\ell=O(\varepsilon^{-1/s})$ and $\tau_\varepsilon$ is a
		fixed multiple of $\varepsilon$, this proves \eqref{eq:Lpk_where}.}
		The level $\ell$, the tolerance $\tau_\varepsilon$, and the networks
		$\widehat B_{\ell,\mathbf{m}}$ depend only on $A,d,k,s,\varepsilon$,
		so the same choices apply to all $f$ with $\norm{f}_{C^s}\le A$.
	\end{proof}
	
	\subsection{Proof of Lemma~\ref{lemma_functional}}
	\label{sec_functional_proof}
	\textcolor{black}{We use the following version of the uniform grid approximation
	in~\cite[Appendix~B]{liu2026neural}.}
	\begin{lemma}
		\label{lemma_function_approx}
		Let $N\ge1$ be an integer, let $R,B\ge1$, and let $\Lambda_g\ge0$.
		\textcolor{black}{Let $\mathcal S_f$ be a class of real-valued functions on $[-R,R]^N$
		such that every $g\in\mathcal S_f$ satisfies
		$\norm{g}_{L^\infty([-R,R]^N)}\le B$ and
		$|g(\bz)-g(\widetilde\bz)|\le\Lambda_g\norm{\bz-\widetilde\bz}_\infty$
		for all $\bz,\widetilde\bz\in[-R,R]^N$.}
		For any $\delta\in(0,1)$, set
		$H:=\left(\left\lceil\frac{3R(1\vv\Lambda_g)\sqrt N}{\delta}\right\rceil+1\right)^N.$
		Let $\{\bz_r\}_{r=1}^H$ be the uniform grid on $[-R,R]^N$ with
		$\lceil 3R(1\vv\Lambda_g)\sqrt N/\delta\rceil$ subintervals in each coordinate. There exist a network class
		$\cF(N,1,L,p,K,\kappa,\zeta)$ and networks
		$\{p_r:\R^N\to[0,1]\}_{r=1}^H\subset\cF$ such that, for every
		$g\in\mathcal S_f$,
		$ \sup_{\bz\in[-R,R]^N}
		\left|g(\bz)-\sum_{r=1}^H g(\bz_r)p_r(\bz)\right|
		\le\delta.$
		\textcolor{black}{One may take
		{$L=O(\log(2N)\log(3NBH/\delta))$, $p=O(N)$,
		$K=O(N\log(2N)\log(3NBH/\delta))$, $\kappa=O(NBH/\delta)$, $\zeta=1$},
		where the implicit constants are absolute.} Moreover,
		\begin{equation}\label{eq:grid_stability}
			\sup_{\bz\in\R^N}\sum_{r=1}^Hp_r(\bz)
			\le1+\frac{\delta}{2B}.
		\end{equation}
		These size estimates apply to each scalar network $p_r$ and count
		all nonzero weights and biases.
	\end{lemma}
	
	\begin{remark}
		The same grid and networks can be chosen for any functions with
		common bounds $B$ and $\Lambda_g$. The basic idea is first to
		approximate each function using a partition of unity on a uniform
		grid. The grid size is determined by the common Lipschitz bound.
		Second, approximate the partition-of-unity functions by networks;
		this part does not depend on the particular function $g$.
		Consequently, the networks $p_r$ are the same for all
		$g\in\mathcal S_f$, and only the values $g(\bz_r)$ depend on $g$.
	\end{remark}

	We now give the proof of Lemma \ref{lemma_functional}
	
	\begin{proof}
		Fix $\delta\in(0,1)$ and $f\in\mathcal H$.
		For $u\in U$, by Lemma~\ref{lemma_spline_approx}, we have the spline approximation
		\[
		Q_{\ell}u=
		\sum_{\mathbf{m}\in I_{\ell}}
		\lambda_{\ell,\mathbf{m}}(u)B_{\ell,\mathbf{m}}
		\]
		satisfying
		\[
		\norm{u-Q_{\ell}u}_\infty
		\le C_{Q}A2^{-\ell s},
		\bu:=
		\bigl(\lambda_{\ell,\mathbf{m}}(u)\bigr)_{\mathbf{m}\in I_{\ell}},
		\]
		where $\ell$ is as defined in the lemma.
		Both $u$ and
		$Q_{\ell}u$ belong to $\widetilde U$ by
		Definition~\ref{definition_enlarged_space_U}. Therefore, the Lipschitz continuity
		of $f$ implies
		\begin{align}\label{eq:functional_encoding_error}
			|f(u)-f(Q_{\ell}u)| \le \Lambda\norm{u-Q_{\ell}u}_\infty \le \Lambda C_{Q}A2^{-\ell s}\le\delta/2.
		\end{align}
		Minimality of $\ell$ and
		$|I_{\ell}|\le C_{I}2^{\ell d}$ give
		\eqref{eq:functional_counts}.
		Coefficient stability also gives
		$\bu\in[-R,R]^{N}$.
		
		For $\bz\in[-R,R]^{N}$, the reconstruction
		$\mathcal R_{\ell}\bz$ belongs to $\widetilde U$.
		We may thus define
		$ g_f:[-R,R]^{N}\to\R,
		g_f(\bz):=f(\mathcal R_{\ell}\bz).$
		This function satisfies $|g_f(\bz)|\le B$ and, by the nonnegative
		partition of unity,
		\begin{align*}
			|g_f(\bz)-g_f(\widetilde\bz)|
			&\le \Lambda\norm{\mathcal R_{\ell}\bz
				-\mathcal R_{\ell}\widetilde\bz}_\infty\\
			&\le \Lambda\left\|
			\sum_{\mathbf{m}\in I_{\ell}}
			(z_{\mathbf{m}}-\widetilde z_{\mathbf{m}})B_{\ell,\mathbf{m}}
			\right\|_\infty\\
			&\le \Lambda\norm{\bz-\widetilde\bz}_\infty.
		\end{align*}
		Consequently, Lemma~\ref{lemma_function_approx}, \textcolor{black}{applied to $\mathcal S_f=\{g_f:f\in\mathcal H\}$ with}
		$\Lambda_g=\Lambda$
		and accuracy $\delta/2$ in place of $\delta$, shows that there exist
		grid points $\bz_{r}\in[-R,R]^{N}$ and networks $p_{r}:\R^{N}\to[0,1]$ with
		$p_{r}\in\cF_u$ satisfying \eqref{eq:functional_sizes} and
		the sum bound in \eqref{eq:functional_stability}, such that
		\[
		\sup_{\bz\in[-R,R]^{N}}
		\left|g_f(\bz)-\sum_{r=1}^{H}
		g_f(\bz_{r})p_{r}(\bz)\right|
		\le\frac{\delta}{2}.
		\]
		The construction depends only on the common bounds of
		$\mathcal H$, so the same grid and networks work for all
		$f\in\mathcal H$. \textcolor{black}{In particular, \eqref{eq:grid_stability} gives
		$\sup_{\bz\in\R^N}\sum_{r=1}^{H}p_r(\bz)\le1+\delta/(4B)$.
		By \eqref{eq:functional_counts} and Remark~\ref{rem:functional_accuracy},
		$\log(2N)=O(\log(2/\delta))$ and
		$\log(6NBH/\delta)=O(\delta^{-d/s}\log(2/\delta))$.
		Substitution yields \eqref{eq:functional_sizes}.}
		
		Define $u_{r}:=\mathcal R_{\ell}\bz_{r}$.
		Then $u_{r}\in\widetilde U$,
		$g_f(\bz_{r})=f(u_{r})$, and
		$g_f(\bu)=f(Q_{\ell}u)$. The preceding estimate is therefore the
		second inequality in \eqref{eq:functional_stability}. Combining this estimate
		with \eqref{eq:functional_encoding_error}, we obtain
		\begin{align*}
			|f(u)-f_{\boldsymbol{\theta}}(\bu)|
			&\le |f(u)-f(Q_{\ell}u)|
			+\left|g_f(\bu)-\sum_{r=1}^{H}
			g_f(\bz_{r})p_{r}(\bu)\right|\\
			&\le\frac{\delta}{2}+\frac{\delta}{2}=\delta.
		\end{align*}
		Taking the supremum over $u\in U$ completes the proof.
	\end{proof}	
	\subsection{Proof of Lemma~\ref{lem:T1_bound}}
	\label{app:proof_T1_bound}
	
	\begin{proof}[Proof of Lemma~\ref{lem:T1_bound}]
		Let $\cM_{\boldsymbol{\theta}}^*\in\cF_M$ be any fixed deterministic operator in $\cF_M$. Substituting $v_{\mathbf{i},j}=M(\mathsf{u}_{\mathbf{i}})(\mathbf{y}_{\mathbf{i},j})+\xi_{\mathbf{i},j}$ into the empirical risk \eqref{eq:empirical_risk}, for any $\cM_{\boldsymbol{\theta}}\in\cF_M$ we expand the squared residual as
		\[
		\begin{aligned}
			\mathcal L_{\mathcal S}(\cM_{\boldsymbol{\theta}})
			&= \frac{1}{n}\sum_{\mathbf{i}}\sum_{j=1}^{n_y}
			\left|\Bigl(\cM_{\boldsymbol{\theta}}\bigl(\boldsymbol{\lambda}(\mathsf{u}_{\mathbf{i}})\bigr)(\mathbf{y}_{\mathbf{i},j}) - M(\mathsf{u}_{\mathbf{i}})(\mathbf{y}_{\mathbf{i},j})\Bigr) - \xi_{\mathbf{i},j}\right|^2\\
			&= \frac{1}{n}\sum_{\mathbf{i}}\sum_{j=1}^{n_y}
			\left|\cM_{\boldsymbol{\theta}}\bigl(\boldsymbol{\lambda}(\mathsf{u}_{\mathbf{i}})\bigr)(\mathbf{y}_{\mathbf{i},j}) - M(\mathsf{u}_{\mathbf{i}})(\mathbf{y}_{\mathbf{i},j})\right|^2\\
			&\quad - \frac{2}{n}\sum_{\mathbf{i}}\sum_{j=1}^{n_y}
			\xi_{\mathbf{i},j}\Bigl(\cM_{\boldsymbol{\theta}}\bigl(\boldsymbol{\lambda}(\mathsf{u}_{\mathbf{i}})\bigr)(\mathbf{y}_{\mathbf{i},j}) - M(\mathsf{u}_{\mathbf{i}})(\mathbf{y}_{\mathbf{i},j})\Bigr)
			+ \frac{1}{n}\sum_{\mathbf{i}}\sum_{j=1}^{n_y}\xi_{\mathbf{i},j}^2.
		\end{aligned}
		\]
		By definition of the empirical risk minimizer $\widehat{\cM}_{\mathcal S}\in\cF_M$ in \eqref{eq:erm_definition}, we have $\mathcal L_{\mathcal S}(\widehat{\cM}_{\mathcal S})\le\mathcal L_{\mathcal S}(\cM_{\boldsymbol{\theta}}^*)$. Substituting the expansion above into both sides of $\mathcal L_{\mathcal S}(\widehat{\cM}_{\mathcal S})\le\mathcal L_{\mathcal S}(\cM_{\boldsymbol{\theta}}^*)$ and canceling the common term $\frac{1}{n}\sum_{\mathbf{i}}\sum_{j=1}^{n_y}\xi_{\mathbf{i},j}^2$ gives, pointwise on $\mathcal S$,
		\[
		\begin{aligned}
			&\frac{1}{n}\sum_{\mathbf{i}}\sum_{j=1}^{n_y}
			\left|\widehat{\cM}_{\mathcal S}\bigl(\boldsymbol{\lambda}(\mathsf{u}_{\mathbf{i}})\bigr)(\mathbf{y}_{\mathbf{i},j}) - M(\mathsf{u}_{\mathbf{i}})(\mathbf{y}_{\mathbf{i},j})\right|^2\\
			&\quad\le \frac{1}{n}\sum_{\mathbf{i}}\sum_{j=1}^{n_y}
			\left|\cM_{\boldsymbol{\theta}}^*\bigl(\boldsymbol{\lambda}(\mathsf{u}_{\mathbf{i}})\bigr)(\mathbf{y}_{\mathbf{i},j}) - M(\mathsf{u}_{\mathbf{i}})(\mathbf{y}_{\mathbf{i},j})\right|^2\\
			&\qquad + \frac{2}{n}\sum_{\mathbf{i}}\sum_{j=1}^{n_y}
			\xi_{\mathbf{i},j}\Bigl(\widehat{\cM}_{\mathcal S}\bigl(\boldsymbol{\lambda}(\mathsf{u}_{\mathbf{i}})\bigr)(\mathbf{y}_{\mathbf{i},j}) - M(\mathsf{u}_{\mathbf{i}})(\mathbf{y}_{\mathbf{i},j})\Bigr)\\
			&\qquad - \frac{2}{n}\sum_{\mathbf{i}}\sum_{j=1}^{n_y}
			\xi_{\mathbf{i},j}\Bigl(\cM_{\boldsymbol{\theta}}^*\bigl(\boldsymbol{\lambda}(\mathsf{u}_{\mathbf{i}})\bigr)(\mathbf{y}_{\mathbf{i},j}) - M(\mathsf{u}_{\mathbf{i}})(\mathbf{y}_{\mathbf{i},j})\Bigr).
		\end{aligned}
		\]
		Since $\cM_{\boldsymbol{\theta}}^*$ is deterministic and the noise variables $\xi_{\mathbf{i},j}$ are independent of $(\mathsf{u}_{\mathbf{i}},\mathbf{y}_{\mathbf{i},j})$ with $\mathbb E[\xi_{\mathbf{i},j}]=0$, we have
		\[
		\mathbb E_{\mathcal S}\left[\xi_{\mathbf{i},j}\Bigl(\cM_{\boldsymbol{\theta}}^*\bigl(\boldsymbol{\lambda}(\mathsf{u}_{\mathbf{i}})\bigr)(\mathbf{y}_{\mathbf{i},j}) - M(\mathsf{u}_{\mathbf{i}})(\mathbf{y}_{\mathbf{i},j})\Bigr)\right]
		=  0.
		\]
		Multiplying the inequality by $2$ and taking expectation $\mathbb E_{\mathcal S}$ yields
		\begin{equation}\label{eq:T1_initial_split}
			\begin{aligned}
				\mathcal T_1 &\le 2\,\mathbb E_{\mathcal S}\left[\frac{1}{n}\sum_{\mathbf{i}}\sum_{j=1}^{n_y}
				\left|\cM_{\boldsymbol{\theta}}^*\bigl(\boldsymbol{\lambda}(\mathsf{u}_{\mathbf{i}})\bigr)(\mathbf{y}_{\mathbf{i},j}) - M(\mathsf{u}_{\mathbf{i}})(\mathbf{y}_{\mathbf{i},j})\right|^2\right]\\
				&\quad + 4\,\mathbb E_{\mathcal S}\left[\frac{1}{n}\sum_{\mathbf{i}}\sum_{j=1}^{n_y}
				\xi_{\mathbf{i},j}\Bigl(\widehat{\cM}_{\mathcal S}\bigl(\boldsymbol{\lambda}(\mathsf{u}_{\mathbf{i}})\bigr)(\mathbf{y}_{\mathbf{i},j})
				- M(\mathsf{u}_{\mathbf{i}})(\mathbf{y}_{\mathbf{i},j})\Bigr)\right]\\
				&\le 2\sup_{\mathsf{u}\in U_1\times\cdots\times U_{N_{\rm in}}}\sup_{\mathbf{y}\in\lbrack 0,1\rbrack^{d_v}}
				\left|\cM_{\boldsymbol{\theta}}^*\bigl(\boldsymbol{\lambda}(\mathsf{u})\bigr)(\mathbf{y}) - M(\mathsf{u})(\mathbf{y})\right|^2\\
				&\quad + 4\,\mathbb E_{\mathcal S}\left[\frac{1}{n}\sum_{\mathbf{i}}\sum_{j=1}^{n_y}
				\xi_{\mathbf{i},j}\Bigl(\widehat{\cM}_{\mathcal S}\bigl(\boldsymbol{\lambda}(\mathsf{u}_{\mathbf{i}})\bigr)(\mathbf{y}_{\mathbf{i},j})
				- M(\mathsf{u}_{\mathbf{i}})(\mathbf{y}_{\mathbf{i},j})\Bigr)\right].
			\end{aligned}
		\end{equation}
		
		To bound the second term on the right-hand side of \eqref{eq:T1_initial_split}, fix $\tau\in(0,1)$ and let $\cF_M^*=\{\cM_1,\ldots,\cM_{\mathcal N}\}\subset\cF_M$ be a minimal $\tau$-cover of $\cF_M$ with respect to $\norm{\cdot}_{\infty,\infty}$, where $\mathcal N:=\mathcal N(\tau,\cF_M,\norm{\cdot}_{\infty,\infty})$. For each realization of $\mathcal S$, since $\widehat{\cM}_{\mathcal S}\in\cF_M$, there exists an index $\hat k\in\{1,\ldots,\mathcal N\}$ (depending on $\mathcal S$) such that
		\begin{equation}\label{eq:T1_cover_approx}
			\norm{\widehat{\cM}_{\mathcal S}-\cM_{\hat k}}_{\infty,\infty}\le\tau.
		\end{equation}
		Adding and subtracting $\cM_{\hat k}\bigl(\boldsymbol{\lambda}(\mathsf{u}_{\mathbf{i}})\bigr)(\mathbf{y}_{\mathbf{i},j})$, we decompose the noise inner product as
		\begin{equation}\label{eq:T1_noise_decomp}
			\begin{aligned}
				&4\,\mathbb E_{\mathcal S}\left[\frac{1}{n}\sum_{\mathbf{i}}\sum_{j=1}^{n_y}
				\xi_{\mathbf{i},j}\Bigl(\widehat{\cM}_{\mathcal S}\bigl(\boldsymbol{\lambda}(\mathsf{u}_{\mathbf{i}})\bigr)(\mathbf{y}_{\mathbf{i},j})
				- M(\mathsf{u}_{\mathbf{i}})(\mathbf{y}_{\mathbf{i},j})\Bigr)\right]\\
				&\quad = 4\,\mathbb E_{\mathcal S}\left[\frac{1}{n}\sum_{\mathbf{i}}\sum_{j=1}^{n_y}
				\xi_{\mathbf{i},j}\Bigl(\widehat{\cM}_{\mathcal S}\bigl(\boldsymbol{\lambda}(\mathsf{u}_{\mathbf{i}})\bigr)(\mathbf{y}_{\mathbf{i},j})
				- \cM_{\hat k}\bigl(\boldsymbol{\lambda}(\mathsf{u}_{\mathbf{i}})\bigr)(\mathbf{y}_{\mathbf{i},j})\Bigr)\right]\\
				&\qquad + 4\,\mathbb E_{\mathcal S}\left[\frac{1}{n}\sum_{\mathbf{i}}\sum_{j=1}^{n_y}
				\xi_{\mathbf{i},j}\Bigl(\cM_{\hat k}\bigl(\boldsymbol{\lambda}(\mathsf{u}_{\mathbf{i}})\bigr)(\mathbf{y}_{\mathbf{i},j})
				- M(\mathsf{u}_{\mathbf{i}})(\mathbf{y}_{\mathbf{i},j})\Bigr)\right]
				=: \mathcal I_{1,a} + \mathcal I_{1,b}.
			\end{aligned}
		\end{equation}
		For $\mathcal I_{1,a}$, using \eqref{eq:T1_cover_approx} and the sub-Gaussian moment bound $\mathbb E[|\xi_{\mathbf{i},j}|]\le\bigl(\mathbb E[\xi_{\mathbf{i},j}^2]\bigr)^{1/2}\le\sigma$, we obtain
		\begin{equation}\label{eq:I1a_bound}
			\mathcal I_{1,a}
			\le 4\,\mathbb E_{\mathcal S}\left[\frac{1}{n}\sum_{\mathbf{i}}\sum_{j=1}^{n_y}
			|\xi_{\mathbf{i},j}|\,\norm{\widehat{\cM}_{\mathcal S}-\cM_{\hat k}}_{\infty,\infty}\right]
			\le \frac{4\tau}{n}\sum_{\mathbf{i}}\sum_{j=1}^{n_y}\mathbb E[|\xi_{\mathbf{i},j}|]
			\le 4\sigma\tau.
		\end{equation}
		For $\mathcal I_{1,b}$, let $\mathcal S_{u,y}:=\{(\mathsf{u}_{\mathbf{i}},\mathbf{y}_{\mathbf{i},j})\}$ denote all sampled inputs and output locations in $\mathcal S$, and for any $\cM_{\boldsymbol{\theta}}\in\cF_M$ define the empirical $L^2(\mathcal S_{u,y})$ semi-norm
		\[
		d_n(\cM_{\boldsymbol{\theta}},M)
		:= \left(\frac{1}{n}\sum_{\mathbf{i}}\sum_{j=1}^{n_y}
		\left|\cM_{\boldsymbol{\theta}}\bigl(\boldsymbol{\lambda}(\mathsf{u}_{\mathbf{i}})\bigr)(\mathbf{y}_{\mathbf{i},j}) - M(\mathsf{u}_{\mathbf{i}})(\mathbf{y}_{\mathbf{i},j})\right|^2\right)^{1/2},
		\]
		so that $\mathcal T_1 = 2\,\mathbb E_{\mathcal S}\bigl[d_n(\widehat{\cM}_{\mathcal S},M)^2\bigr]$. By the triangle inequality and \eqref{eq:T1_cover_approx},
		\begin{equation}\label{eq:dn_triangle}
			d_n(\cM_{\hat k},M)
			\le d_n(\widehat{\cM}_{\mathcal S},M) + d_n(\cM_{\hat k},\widehat{\cM}_{\mathcal S})
			\le d_n(\widehat{\cM}_{\mathcal S},M) + \norm{\cM_{\hat k}-\widehat{\cM}_{\mathcal S}}_{\infty,\infty}
			\le d_n(\widehat{\cM}_{\mathcal S},M) + \tau.
		\end{equation}
		For each fixed $k\in\{1,\ldots,\mathcal N\}$, define the normalized random variable
		\[
		\Phi_k :=
		\begin{cases}
			\displaystyle\frac{\frac{1}{\sqrt{n}}\sum_{\mathbf{i}}\sum_{j=1}^{n_y}\xi_{\mathbf{i},j}\Bigl(\cM_k\bigl(\boldsymbol{\lambda}(\mathsf{u}_{\mathbf{i}})\bigr)(\mathbf{y}_{\mathbf{i},j}) - M(\mathsf{u}_{\mathbf{i}})(\mathbf{y}_{\mathbf{i},j})\Bigr)}{d_n(\cM_k,M)}, & \text{if } d_n(\cM_k,M)>0,\\[10pt]
			0, & \text{if } d_n(\cM_k,M)=0.
		\end{cases}
		\]
		By definition of $\Phi_{\hat k}$ and \eqref{eq:dn_triangle}, we have pointwise on $\mathcal S$:
		\[
		\begin{aligned}
			4\,\frac{1}{n}\sum_{\mathbf{i}}\sum_{j=1}^{n_y}
			\xi_{\mathbf{i},j}\Bigl(\cM_{\hat k}\bigl(\boldsymbol{\lambda}(\mathsf{u}_{\mathbf{i}})\bigr)(\mathbf{y}_{\mathbf{i},j})
			- M(\mathsf{u}_{\mathbf{i}})(\mathbf{y}_{\mathbf{i},j})\Bigr)
			&= \frac{4}{\sqrt{n}}\,d_n(\cM_{\hat k},M)\,\Phi_{\hat k}\\
			&\le \frac{4}{\sqrt{n}}\bigl(d_n(\widehat{\cM}_{\mathcal S},M)+\tau\bigr)\max_{1\le k\le\mathcal N}|\Phi_k|.
		\end{aligned}
		\]
		Applying Young's inequality $2ab\le a^2+b^2$ to both products---namely,
		\[
		\frac{4}{\sqrt{n}}\,d_n(\widehat{\cM}_{\mathcal S},M)\max_{1\le k\le\mathcal N}|\Phi_k|
		\le d_n(\widehat{\cM}_{\mathcal S},M)^2 + \frac{4}{n}\max_{1\le k\le\mathcal N}\Phi_k^2
		\]
		and
		\[
		\frac{4\tau}{\sqrt{n}}\max_{1\le k\le\mathcal N}|\Phi_k|
		\le 2\tau^2 + \frac{2}{n}\max_{1\le k\le\mathcal N}\Phi_k^2,
		\]
		and taking expectation $\mathbb E_{\mathcal S}$ yields
		\begin{equation}\label{eq:I1b_young}
			\begin{aligned}
				\mathcal I_{1,b}
				&\le \mathbb E_{\mathcal S}\bigl[d_n(\widehat{\cM}_{\mathcal S},M)^2\bigr]
				+ \frac{6}{n}\,\mathbb E_{\mathcal S}\left[\max_{1\le k\le\mathcal N}\Phi_k^2\right] + 2\tau^2\\
				&= \frac{1}{2}\mathcal T_1
				+ \frac{6}{n}\,\mathbb E_{\mathcal S}\left[\max_{1\le k\le\mathcal N}\Phi_k^2\right] + 2\tau^2.
			\end{aligned}
		\end{equation}
		To bound $\mathbb E_{\mathcal S}\bigl[\max_{1\le k\le\mathcal N}\Phi_k^2\bigr]$, note first that if $\sigma=0$, then $\xi_{\mathbf{i},j}=0$ almost surely, so $\Phi_k=0$ and $\mathbb E_{\mathcal S}\bigl[\max_{1\le k\le\mathcal N}\Phi_k^2\bigr]=0$. Assume now that $\sigma>0$ and condition on $\mathcal S_{u,y}$. For each fixed $k\in\{1,\ldots,\mathcal N\}$ with $d_n(\cM_k,M)>0$, the deterministic weights
		\[
		w_{\mathbf{i},j}^{(k)} := \frac{\cM_k\bigl(\boldsymbol{\lambda}(\mathsf{u}_{\mathbf{i}})\bigr)(\mathbf{y}_{\mathbf{i},j}) - M(\mathsf{u}_{\mathbf{i}})(\mathbf{y}_{\mathbf{i},j})}{\sqrt{n}\,d_n(\cM_k,M)}
		\]
		satisfy $\sum_{\mathbf{i}}\sum_{j=1}^{n_y}\bigl(w_{\mathbf{i},j}^{(k)}\bigr)^2 = 1$. Since $\{\xi_{\mathbf{i},j}\}$ are independent, mean-zero, and sub-Gaussian with variance proxy $\sigma^2$ conditioned on $\mathcal S_{u,y}$, the linear combination $\Phi_k = \sum_{\mathbf{i}}\sum_{j=1}^{n_y}w_{\mathbf{i},j}^{(k)}\xi_{\mathbf{i},j}$ is also sub-Gaussian with variance proxy $\sigma^2$ conditioned on $\mathcal S_{u,y}$. In particular, for any $t>0$,
		\[
		\mathbb P\bigl(\Phi_k^2 \ge t \mid \mathcal S_{u,y}\bigr)
		= \mathbb P\bigl(|\Phi_k| \ge \sqrt{t} \mid \mathcal S_{u,y}\bigr)
		\le 2\exp\!\left(-\frac{t}{2\sigma^2}\right).
		\]
		For any threshold $t_0>0$, integrating the tail probability via the union bound over $k=1,\ldots,\mathcal N$ gives
		\[
		\begin{aligned}
			\mathbb E\left[\max_{1\le k\le\mathcal N}\Phi_k^2 \,\middle|\, \mathcal S_{u,y}\right]
			&= \int_0^\infty \mathbb P\left(\max_{1\le k\le\mathcal N}\Phi_k^2 \ge t \,\middle|\, \mathcal S_{u,y}\right) dt\\
			&\le t_0 + \sum_{k=1}^{\mathcal N}\int_{t_0}^\infty \mathbb P\bigl(\Phi_k^2 \ge t \mid \mathcal S_{u,y}\bigr)\,dt\\
			&\le t_0 + 2\mathcal N\int_{t_0}^\infty \exp\!\left(-\frac{t}{2\sigma^2}\right) dt
			= t_0 + 4\sigma^2\mathcal N\exp\!\left(-\frac{t_0}{2\sigma^2}\right).
		\end{aligned}
		\]
		Setting $t_0:=2\sigma^2\log(2\mathcal N)$ yields (for both $\sigma>0$ and $\sigma=0$)
		\begin{equation}\label{eq:max_Phi_bound}
			\mathbb E\left[\max_{1\le k\le\mathcal N}\Phi_k^2 \,\middle|\, \mathcal S_{u,y}\right]
			\le 2\sigma^2\log(2\mathcal N) + 2\sigma^2
			\le 4\sigma^2(\log\mathcal N + 1).
		\end{equation}
		Taking the outer expectation over $\mathcal S_{u,y}$ and substituting \eqref{eq:max_Phi_bound}, \eqref{eq:I1b_young}, and \eqref{eq:I1a_bound} into \eqref{eq:T1_noise_decomp} and \eqref{eq:T1_initial_split} (noting $\tau^2\le\tau$ for $\tau\in(0,1)$), we obtain
		\[
		\mathcal T_1 \le 2\sup_{\mathsf{u},\mathbf{y}}\left|\cM_{\boldsymbol{\theta}}^*\bigl(\boldsymbol{\lambda}(\mathsf{u})\bigr)(\mathbf{y}) - M(\mathsf{u})(\mathbf{y})\right|^2
		+ \frac{1}{2}\mathcal T_1 + \frac{24\sigma^2(\log\mathcal N + 1)}{n} + (4\sigma+2)\tau.
		\]
		Subtracting $\frac{1}{2}\mathcal T_1$ from both sides, multiplying by $2$, and taking the infimum over $\cM_{\boldsymbol{\theta}}^*\in\cF_M$ yields \eqref{eq:T1_final_bound}.
	\end{proof}
	
	\subsection{Proof of Lemma~\ref{lem:T2_bound}}
	\label{app:proof_T2_bound}
	
	\begin{proof}[Proof of Lemma~\ref{lem:T2_bound}]
		For any operator $\cM_{\boldsymbol{\theta}}\in\cF_M$, denote its population risk by
		\[
		\mathcal R(\cM_{\boldsymbol{\theta}})
		:= \mathbb E_{\mathsf{u},\mathbf{y}}\left[\left|\cM_{\boldsymbol{\theta}}\bigl(\boldsymbol{\lambda}(\mathsf{u})\bigr)(\mathbf{y}) - M(\mathsf{u})(\mathbf{y})\right|^2\right],
		\]
		and for each outer sample index $i_1\in\{1,\ldots,n_1\}$, define the outer-block empirical average
		\[
		g_{\cM_{\boldsymbol{\theta}}}(i_1)
		:= \frac{1}{n_y\prod_{r=2}^{N_{\rm in}}n_r}
		\sum_{i_2=1}^{n_2}\cdots\sum_{i_{N_{\rm in}}=1}^{n_{N_{\rm in}}}\sum_{j=1}^{n_y}
		\left|\cM_{\boldsymbol{\theta}}\bigl(\boldsymbol{\lambda}(\mathsf{u}_{\mathbf{i}})\bigr)(\mathbf{y}_{\mathbf{i},j})
		- M(\mathsf{u}_{\mathbf{i}})(\mathbf{y}_{\mathbf{i},j})\right|^2.
		\]
		Since $n=n_1n_y\prod_{r=2}^{N_{\rm in}}n_r$, the full empirical average equals $\frac{1}{n_1}\sum_{i_1=1}^{n_1}g_{\cM_{\boldsymbol{\theta}}}(i_1)$, so $\mathcal T_2$ in \eqref{eq:def_T2_gen} can be written as
		\begin{equation}\label{eq:T2_block_form}
			\mathcal T_2
			= \mathbb E_{\mathcal S}\left[\mathcal R(\widehat{\cM}_{\mathcal S})
			- \frac{2}{n_1}\sum_{i_1=1}^{n_1}g_{\widehat{\cM}_{\mathcal S}}(i_1)\right].
		\end{equation}
		Under the hierarchical sampling protocol of Setting~\ref{setting:hierarchical_training}, for any fixed deterministic $\cM_{\boldsymbol{\theta}}\in\cF_M$, the $n_1$ outer-block variables $\{g_{\cM_{\boldsymbol{\theta}}}(i_1)\}_{i_1=1}^{n_1}$ depend on disjoint subtrees of independently sampled functions and query points, and are therefore independent and identically distributed across $i_1=1,\ldots,n_1$ with mean $\mathbb E_{\mathcal S}[g_{\cM_{\boldsymbol{\theta}}}(i_1)]=\mathcal R(\cM_{\boldsymbol{\theta}})$.
		Moreover, since $\norm{\cM_{\boldsymbol{\theta}}}_{\infty,\infty}\le\zeta_M$ for every $\cM_{\boldsymbol{\theta}}\in\cF_M$ and $\norm{M(\mathsf{u})}_\infty\le A_v$, each pointwise error is bounded in magnitude by $\zeta_M+A_v$. Setting $B_M:=(\zeta_M+A_v)^2\ge1$, we have the almost sure bound
		\[
		0 \le g_{\cM_{\boldsymbol{\theta}}}(i_1) \le B_M,
		\]
		which yields the self-bounding variance estimate
		\begin{equation}\label{eq:g_variance_bound}
			\operatorname{Var}\bigl(g_{\cM_{\boldsymbol{\theta}}}(i_1)\bigr)
			\le \mathbb E_{\mathcal S}\bigl[g_{\cM_{\boldsymbol{\theta}}}(i_1)^2\bigr]
			\le B_M\,\mathbb E_{\mathcal S}\bigl[g_{\cM_{\boldsymbol{\theta}}}(i_1)\bigr]
			= B_M\,\mathcal R(\cM_{\boldsymbol{\theta}}).
		\end{equation}
		
		Next, we discretize \eqref{eq:T2_block_form} over a minimal internal $\tau$-cover $\cF_M^*=\{\cM_1,\ldots,\cM_{\mathcal N}\}\subset\cF_M$ of $\cF_M$ with respect to $\norm{\cdot}_{\infty,\infty}$, where $\mathcal N:=\mathcal N(\tau,\cF_M,\norm{\cdot}_{\infty,\infty})$. For any two operators $\cM_{\boldsymbol{\theta}},\widetilde{\cM}_{\widetilde{\boldsymbol{\theta}}}\in\cF_M$ and any $(\mathsf{u},\mathbf{y})$, using $|a^2-b^2|=|a-b|\,|a+b|\le 2(\zeta_M+A_v)|a-b|=2\sqrt{B_M}|a-b|$, we have
		\[
		\begin{aligned}
			&\left|\left|\cM_{\boldsymbol{\theta}}\bigl(\boldsymbol{\lambda}(\mathsf{u})\bigr)(\mathbf{y})-M(\mathsf{u})(\mathbf{y})\right|^2
			- \left|\widetilde{\cM}_{\widetilde{\boldsymbol{\theta}}}\bigl(\boldsymbol{\lambda}(\mathsf{u})\bigr)(\mathbf{y})-M(\mathsf{u})(\mathbf{y})\right|^2\right|\\
			&\quad\le 2\sqrt{B_M}\left|\cM_{\boldsymbol{\theta}}\bigl(\boldsymbol{\lambda}(\mathsf{u})\bigr)(\mathbf{y})
			- \widetilde{\cM}_{\widetilde{\boldsymbol{\theta}}}\bigl(\boldsymbol{\lambda}(\mathsf{u})\bigr)(\mathbf{y})\right|
			\le 2\sqrt{B_M}\,\norm{\cM_{\boldsymbol{\theta}}-\widetilde{\cM}_{\widetilde{\boldsymbol{\theta}}}}_{\infty,\infty}.
		\end{aligned}
		\]
		Taking expectation over $(\mathsf{u},\mathbf{y})$ and averaging over the inner samples in block $i_1$, we obtain for the cover element $\cM_{\hat k}\in\cF_M^*$ satisfying $\norm{\widehat{\cM}_{\mathcal S}-\cM_{\hat k}}_{\infty,\infty}\le\tau$:
		\[
		\left|\mathcal R(\widehat{\cM}_{\mathcal S})-\mathcal R(\cM_{\hat k})\right| \le 2\sqrt{B_M}\tau
		\qquad\text{and}\qquad
		\left|g_{\widehat{\cM}_{\mathcal S}}(i_1)-g_{\cM_{\hat k}}(i_1)\right| \le 2\sqrt{B_M}\tau,
		\quad 1\le i_1\le n_1.
		\]
		Consequently, pointwise on $\mathcal S$,
		\begin{equation}\label{eq:T2_discretized}
			\begin{aligned}
				\mathcal R(\widehat{\cM}_{\mathcal S}) - \frac{2}{n_1}\sum_{i_1=1}^{n_1}g_{\widehat{\cM}_{\mathcal S}}(i_1)
				&\le \mathcal R(\cM_{\hat k}) - \frac{2}{n_1}\sum_{i_1=1}^{n_1}g_{\cM_{\hat k}}(i_1) + 6\sqrt{B_M}\tau\\
				&\le \max_{1\le k\le\mathcal N}\left\{\mathcal R(\cM_k) - \frac{2}{n_1}\sum_{i_1=1}^{n_1}g_{\cM_k}(i_1)\right\} + 6\sqrt{B_M}\tau.
			\end{aligned}
		\end{equation}
		
		To bound the expectation of the maximum in \eqref{eq:T2_discretized}, fix any $k\in\{1,\ldots,\mathcal N\}$ (noting $\cM_k\in\cF_M$) and define the centered i.i.d.\ random variables
		\[
		Z_{k,i_1} := \mathcal R(\cM_k) - g_{\cM_k}(i_1),
		\qquad i_1=1,\ldots,n_1.
		\]
		Then $\mathbb E_{\mathcal S}[Z_{k,i_1}]=0$, $|Z_{k,i_1}|\le B_M$ almost surely, and $\operatorname{Var}(Z_{k,i_1})=\operatorname{Var}(g_{\cM_k}(i_1))\le B_M\mathcal R(\cM_k)$ by \eqref{eq:g_variance_bound}. Rewriting the event of interest as
		\[
		\mathcal R(\cM_k) - \frac{2}{n_1}\sum_{i_1=1}^{n_1}g_{\cM_k}(i_1) \ge t
		\quad\Longleftrightarrow\quad
		\frac{1}{n_1}\sum_{i_1=1}^{n_1}Z_{k,i_1} \ge \frac{t+\mathcal R(\cM_k)}{2},
		\]
		we apply Bernstein's inequality for bounded independent random variables to obtain, for any $t>0$,
		\[
		\begin{aligned}
			\mathbb P\left(\mathcal R(\cM_k) - \frac{2}{n_1}\sum_{i_1=1}^{n_1}g_{\cM_k}(i_1) \ge t\right)
			&= \mathbb P\left(\frac{1}{n_1}\sum_{i_1=1}^{n_1}Z_{k,i_1} \ge \frac{t+\mathcal R(\cM_k)}{2}\right)\\
			&\le \exp\!\left(-\frac{\frac{1}{2}n_1\bigl(\frac{t+\mathcal R(\cM_k)}{2}\bigr)^2}{B_M\mathcal R(\cM_k) + \frac{1}{3}B_M\bigl(\frac{t+\mathcal R(\cM_k)}{2}\bigr)}\right).
		\end{aligned}
		\]
		Since $\mathcal R(\cM_k)\le t+\mathcal R(\cM_k)$, the denominator in the exponent satisfies
		\[
		B_M\mathcal R(\cM_k) + \frac{1}{3}B_M\left(\frac{t+\mathcal R(\cM_k)}{2}\right)
		\le B_M\bigl(t+\mathcal R(\cM_k)\bigr) + \frac{1}{6}B_M\bigl(t+\mathcal R(\cM_k)\bigr)
		= \frac{7}{6}B_M\bigl(t+\mathcal R(\cM_k)\bigr).
		\]
		Therefore, canceling $t+\mathcal R(\cM_k)>0$ in the fraction gives
		\begin{equation}\label{eq:T2_bernstein_tail}
			\begin{aligned}
				\mathbb P\left(\mathcal R(\cM_k) - \frac{2}{n_1}\sum_{i_1=1}^{n_1}g_{\cM_k}(i_1) \ge t\right)
				&\le \exp\!\left(-\frac{\frac{1}{8}n_1\bigl(t+\mathcal R(\cM_k)\bigr)^2}{\frac{7}{6}B_M\bigl(t+\mathcal R(\cM_k)\bigr)}\right)\\
				&= \exp\!\left(-\frac{3n_1\bigl(t+\mathcal R(\cM_k)\bigr)}{28B_M}\right)
				\le \exp\!\left(-\frac{3n_1t}{28B_M}\right).
			\end{aligned}
		\end{equation}
		Let $W:=\max_{1\le k\le\mathcal N}\bigl\{\mathcal R(\cM_k)-\frac{2}{n_1}\sum_{i_1=1}^{n_1}g_{\cM_k}(i_1)\bigr\}$. For any threshold $t_1\ge0$, integrating the tail probability via the union bound over $k=1,\ldots,\mathcal N$ and using \eqref{eq:T2_bernstein_tail} gives
		\[
		\begin{aligned}
			\mathbb E_{\mathcal S}[W]
			\le \mathbb E_{\mathcal S}\bigl[\max\{W,0\}\bigr]
			&= \int_0^\infty \mathbb P(W\ge t)\,dt\\
			&\le t_1 + \sum_{k=1}^{\mathcal N}\int_{t_1}^\infty \mathbb P\left(\mathcal R(\cM_k) - \frac{2}{n_1}\sum_{i_1=1}^{n_1}g_{\cM_k}(i_1) \ge t\right) dt\\
			&\le t_1 + \mathcal N\int_{t_1}^\infty \exp\!\left(-\frac{3n_1t}{28B_M}\right) dt
			= t_1 + \frac{28B_M}{3n_1}\mathcal N\exp\!\left(-\frac{3n_1t_1}{28B_M}\right).
		\end{aligned}
		\]
		Choosing $t_1:=\frac{28B_M}{3n_1}\log\mathcal N\ge0$ yields
		\[
		\mathbb E_{\mathcal S}[W] \le \frac{28B_M}{3n_1}(\log\mathcal N + 1).
		\]
		Taking expectation $\mathbb E_{\mathcal S}$ in \eqref{eq:T2_discretized} and recalling $B_M=(\zeta_M+A_v)^2$, we obtain \eqref{eq:T2_final_bound}.
	\end{proof}
	
	\subsection{Proof of Lemma~\ref{lem:mimo_covering_number}}
	\label{app:proof_mimo_covering_number}
	We first recall the covering-number bound for feedforward ReLU networks from Lemma~5.3 of \cite{chen2022nonparametric} (adapted to our convention where $L$ denotes the maximum number of hidden layers, i.e., at most $L+1$ affine layers, and $\bar p:=\max\{p,d_{\rm in}\}$).
	
	\begin{lemma}[Covering number of ReLU network classes, Lemma~5.3 of \cite{chen2022nonparametric}]
		\label{lem:relu_covering_number}
		Let $\cF=\cF(d_{\rm in},1,L,p,K,\kappa,\zeta)$ be a ReLU network class evaluated on $\lbrack -R,R\rbrack^{d_{\rm in}}$ with $R\ge1$ and $\kappa\ge1$, and set $\bar p:=\max\{p,d_{\rm in}\}$. Then for any $\tau\in(0,1)$, the $\tau$-covering number of $\cF$ with respect to the $L^\infty(\lbrack -R,R\rbrack^{d_{\rm in}})$ norm satisfies
		\begin{equation}\label{eq:relu_covering}
			\mathcal N\bigl(\tau,\cF,\norm{\cdot}_{L^\infty(\lbrack -R,R\rbrack^{d_{\rm in}})}\bigr)
			\le \left(\frac{2R(L+1)^2(\bar p+2)\kappa^{L+1}\bar p^{L+2}}{\tau}\right)^K.
		\end{equation}
	\end{lemma}
	
	Using Lemma~\ref{lem:relu_covering_number} and the multilinear structure \eqref{eq:hypothesis_class_arch}, we obtain the covering-number estimate in Lemma~\ref{lem:mimo_covering_number} for the multi-input neural operator class $\cF_M$.
	
	\begin{proof}[Proof of Lemma~\ref{lem:mimo_covering_number}]
		Let $\cM_{\boldsymbol{\theta}}\in\cF_M$ have coefficients $c_{r_1,\ldots,r_{N_{\rm in}},\mathbf{m}}\in\lbrack -\kappa_c,\kappa_c\rbrack$, modality networks $p_{i,r_i}\in\cF_i$, and output networks $q_{\mathbf{m}}\in\cF_v$, and let $\widetilde{\cM}_{\widetilde{\boldsymbol{\theta}}}$ be any operator of the same form \eqref{eq:hypothesis_class_arch} with $\widetilde c_{r_1,\ldots,r_{N_{\rm in}},\mathbf{m}}\in\lbrack -\kappa_c,\kappa_c\rbrack$, $\widetilde p_{i,r_i}\in\cF_i$, and $\widetilde q_{\mathbf{m}}\in\cF_v$. Since all networks in $\cF_i$ and $\cF_v$ have outputs bounded in absolute value by $1$ and $|\widetilde c_{r_1,\ldots,r_{N_{\rm in}},\mathbf{m}}|\le\kappa_c$, the telescoping identity for products on $\lbrack -1,1\rbrack$ yields, for every $(\bu_1,\ldots,\bu_{N_{\rm in}},\mathbf{y})\in\mathbf{\Omega}_{\rm enc}$ and every index tuple $(r_1,\ldots,r_{N_{\rm in}},\mathbf{m})$,
		\[
		\begin{aligned}
			&\left|c_{r_1,\ldots,r_{N_{\rm in}},\mathbf{m}}\left(\prod_{i=1}^{N_{\rm in}}p_{i,r_i}(\bu_i)\right)q_{\mathbf{m}}(\mathbf{y})
			- \widetilde c_{r_1,\ldots,r_{N_{\rm in}},\mathbf{m}}\left(\prod_{i=1}^{N_{\rm in}}\widetilde p_{i,r_i}(\bu_i)\right)\widetilde q_{\mathbf{m}}(\mathbf{y})\right|\\
			&\quad\le \left|c_{r_1,\ldots,r_{N_{\rm in}},\mathbf{m}}-\widetilde c_{r_1,\ldots,r_{N_{\rm in}},\mathbf{m}}\right|
			+ \kappa_c\left(\sum_{i=1}^{N_{\rm in}}\norm{p_{i,r_i}-\widetilde p_{i,r_i}}_{L^\infty(\lbrack -R_i,R_i\rbrack^{N_i})}
			+ \norm{q_{\mathbf{m}}-\widetilde q_{\mathbf{m}}}_{L^\infty(\lbrack 0,1\rbrack^{d_v})}\right).
		\end{aligned}
		\]
		Summing over all $T=N_v\prod_{i=1}^{N_{\rm in}}H_i$ tuples $(r_1,\ldots,r_{N_{\rm in}},\mathbf{m})$, we see that if $|c_{r_1,\ldots,r_{N_{\rm in}},\mathbf{m}}-\widetilde c_{r_1,\ldots,r_{N_{\rm in}},\mathbf{m}}|\le\tau_c$, $\norm{p_{i,r_i}-\widetilde p_{i,r_i}}_{L^\infty(\lbrack -R_i,R_i\rbrack^{N_i})}\le\tau_i$, and $\norm{q_{\mathbf{m}}-\widetilde q_{\mathbf{m}}}_{L^\infty(\lbrack 0,1\rbrack^{d_v})}\le\tau_v$, then
		\[
		\norm{\cM_{\boldsymbol{\theta}}-\widetilde{\cM}_{\widetilde{\boldsymbol{\theta}}}}_{\infty,\infty}
		\le T\tau_c + T\kappa_c\left(\sum_{i=1}^{N_{\rm in}}\tau_i + \tau_v\right).
		\]
		Choose $\tau_c:=\frac{\tau}{3T}$ and $\tau_i=\tau_v:=\frac{\tau}{6(N_{\rm in}+1)T\kappa_c}$. Then $\norm{\cM_{\boldsymbol{\theta}}-\widetilde{\cM}_{\widetilde{\boldsymbol{\theta}}}}_{\infty,\infty}\le\frac{\tau}{3}+\frac{\tau}{6}=\frac{\tau}{2}$.
		Since $T\ge1$, $\kappa_c\ge1$, and $\tau\in(0,1)$, the interval $\lbrack -\kappa_c,\kappa_c\rbrack$ admits a $\tau_c$-cover of closed intervals of radius $\tau_c$ of cardinality at most $\lceil 2\kappa_c/(2\tau_c)\rceil=\lceil 3T\kappa_c/\tau\rceil\le 3T\kappa_c/\tau+1\le 4T\kappa_c/\tau$. Forming the Cartesian product of these coefficient covers over all $T$ entries, together with $\tau_i$-covers of $\cF_i$ on $\lbrack -R_i,R_i\rbrack^{N_i}$ ($R_i\ge1$) for each of the $H_i$ modality networks ($1\le i\le N_{\rm in}$) and $\tau_v$-covers of $\cF_v$ on $\lbrack 0,1\rbrack^{d_v}\subset\lbrack -1,1\rbrack^{d_v}$ for each of the $N_v$ output networks, produces an external $(\tau/2)$-cover $\widetilde{\cF}_M$ of $\cF_M$ with respect to $\norm{\cdot}_{\infty,\infty}$. Since the internal $\tau$-covering number is bounded above by the external $(\tau/2)$-covering number (by selecting one representative in $\cF_M$ from each $(\tau/2)$-ball intersecting $\cF_M$ and applying the triangle inequality), Lemma~\ref{lem:relu_covering_number} yields \eqref{eq:mimo_covering_general}.
		
		Finally, substituting the size estimates \eqref{eq:main_input_count}--\eqref{eq:main_output_sizes} from Theorem~\ref{theorem_mimo_main} into \eqref{eq:mimo_covering_general}, we have
		\[
		\begin{gathered}
			T=\exp\bigl\{O\bigl((\textstyle\sum_{i=1}^{N_{\rm in}}\varepsilon^{-d_i/s_i})\log(2/\varepsilon)\bigr)\bigr\},\quad H_i=\exp\{O(\varepsilon^{-d_i/s_i}\log(2/\varepsilon))\},\\
			L_i=O(\varepsilon^{-d_i/s_i}\log^2\tfrac{2}{\varepsilon}),\quad \bar p_i=O(\varepsilon^{-d_i/s_i}),\quad K_i=O(\varepsilon^{-2d_i/s_i}\log^2\tfrac{2}{\varepsilon}),\quad \log\kappa_i=O(\varepsilon^{-d_i/s_i}\log\tfrac{2}{\varepsilon}),\\
			N_v=O(\varepsilon^{-d_v/s_v}),\quad L_v,K_v=O(\log(2/\varepsilon)),\quad \bar p_v=O(1),\quad \kappa_v=O(\varepsilon^{-1/s_v}).
		\end{gathered}
		\]
		Thus $(L_i+1)\log\kappa_i+(L_i+2)\log\bar p_i=O(\varepsilon^{-2d_i/s_i}\log^3(2/\varepsilon))$ and $\log T=O\bigl((\sum_{i=1}^{N_{\rm in}}\varepsilon^{-d_i/s_i})\log(2/\varepsilon)\bigr)$ grow at most polynomially in $\varepsilon^{-1}$, as does $N_vK_v$, so all polynomial factors are absorbed into $\exp\bigl\{C_{\mathcal N}(\sum_{i=1}^{N_{\rm in}}\varepsilon^{-d_i/s_i})\log(2/\varepsilon)\bigr\}$. Using $\log(1/\tau)\le\log(2/\tau)$ and $\sum_{i=1}^{N_{\rm in}}\varepsilon^{-d_i/s_i}\le N_{\rm in}\varepsilon^{-\alpha_*}$ yields \eqref{eq:mimo_covering_eps}.
		
		In addition, evaluating the upper bound on the right-hand side of \eqref{eq:mimo_covering_general} at $\tau:=2/e\in(0,1)$ (where $\log(2/\tau)=1$ and every logarithmic factor multiplying $T$, $H_iK_i$, and $N_vK_v$ exceeds $1$) directly yields \eqref{eq:mimo_Ktot_eps}.
	\end{proof}

	\subsection{Proof of Lemma~\ref{lem:ga_atom}}
\label{app:proof_ga_atom}
We first construct networks for squaring and multiplication. We then
approximate ReLU and its powers to obtain the univariate splines in
the tensor-product representation of $B_{\ell,\mathbf m}$.

Throughout this subsection, Assumption~\ref{ass:ga_activation} holds,
$0<\eta<1$, and all networks use $\varphi$ in their hidden layers.
For $s\ge0$ we shall use the affine readout
\begin{equation}\label{eq:ga_range}
 J_s(z):=\frac{z+s}{1+2s},\qquad
 f\in[0,1],\quad |z-f|\le s
 \quad\Longrightarrow\quad J_s(z)\in[0,1],\quad |J_s(z)-f|\le2s .
\end{equation}

\begin{lemma}[Square]\label{lem:ga_square}
For $D\ge1$ there is a one-hidden-layer network $Q_\eta$ of width two with
$\sup_{|t|\le D}|Q_\eta(t)-t^2|\le\eta$ and parameter bound $C_{\varphi,D}/\eta$.
\end{lemma}
\begin{proof}
Choose $r>0$ with $\varphi\in C^4([a-r,a+r])$ and set
$M_4=\sup_{|z-a|\le r}|\varphi^{(4)}(z)|$. Taylor's formula gives
\[
 Q_\eta(t):=\frac{\varphi(a+ht)+\varphi(a-ht)-2\varphi(a)}
                   {h^2\varphi''(a)},\qquad
 |Q_\eta(t)-t^2|\le\frac{M_4 h^2 |t|^4}{12|\varphi''(a)|}.
\]
Take $h=c\sqrt\eta$, where $cD\le r$ and $M_4 c^2D^4\le12|\varphi''(a)|$.
The output weights are $O_{\varphi,D}(h^{-2})$.
\end{proof}

\begin{figure}[htb]
\centering
\begingroup
\setlength{\unitlength}{1mm}
\begin{picture}(93,33)(0,0)
  \small
  \linethickness{0.48pt}

  \newcommand{\mtreegate}[2]{%
    \put(#1,#2){\oval(9,5)}%
    \put(#1,#2){\makebox(0,0){$G_\nu$}}}

  \newcommand{\mtreeinput}[2]{%
    \put(#1,3){\makebox(0,0){$x_{#2}$}}}

  \newcommand{\mtreepad}[1]{%
    \put(#1,3){\makebox(0,0){\dashbox{0.7}(7,5){$1$}}}}

  \mtreeinput{4}{1}
  \mtreeinput{16}{2}
  \mtreeinput{28}{3}
  \mtreeinput{40}{4}
  \mtreeinput{52}{5}
  \mtreepad{64}
  \mtreepad{76}
  \mtreepad{88}

  \multiput(4,5.5)(24,0){4}{\line(3,2){6}}
  \multiput(16,5.5)(24,0){4}{\line(-3,2){6}}
  \mtreegate{10}{12}
  \mtreegate{34}{12}
  \mtreegate{58}{12}
  \mtreegate{82}{12}

  \multiput(10,14.5)(48,0){2}{\line(3,1){12}}
  \multiput(34,14.5)(48,0){2}{\line(-3,1){12}}
  \mtreegate{22}{21}
  \mtreegate{70}{21}

  \put(22,23.5){\line(6,1){24}}
  \put(70,23.5){\line(-6,1){24}}
  \mtreegate{46}{30}
  \put(50.5,30){\vector(1,0){5}}
  \put(57,30){\makebox(0,0)[l]{$\Pi_{5,\eta}(\mathbf{x})$}}
\end{picture}%
\endgroup
\caption{Balanced multiplication tree for $q=5$. Three constant leaves pad the
inputs to eight. Each gate computes $G_\nu$, with $\nu=\eta/10$.}
\label{fig:ga_product_tree}
\end{figure}
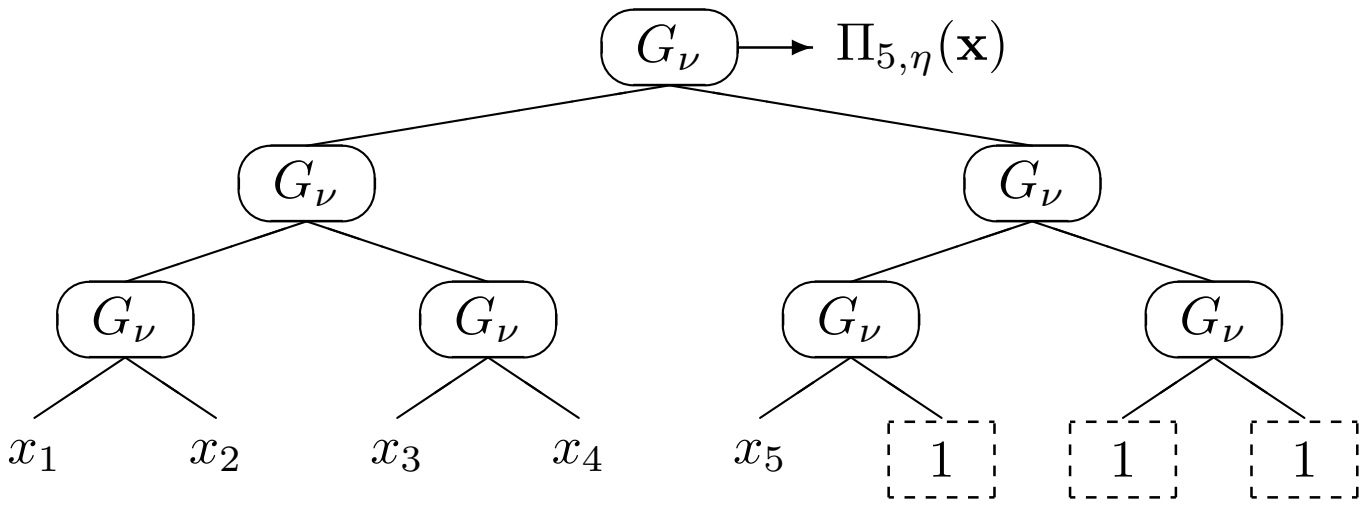

\begin{lemma}[Multiplication]\label{lem:ga_product}
For every $q\ge1$ there is also a network $\Pi_{q,\eta}:[0,1]^q\to[0,1]$ with
\[
 \sup_{\mathbf x\in[0,1]^q}
 \left|\Pi_{q,\eta}(\mathbf x)-\prod_{j=1}^q x_j\right|\le\eta,
 \qquad L=O(\log(2q)),\quad p,K=O(q),\quad \kappa\le C_\varphi(q/\eta)^2 .
\]
\end{lemma}
\begin{proof}
Apply Lemma~\ref{lem:ga_square} on $[-2D,2D]$. Polarization gives
\[
 P_\eta(x,y):=\tfrac14\{Q_\eta(x+y)-Q_\eta(x-y)\},
 \qquad |P_\eta(x,y)-xy|\le\eta/2.
\]
For $q=1$ take the identity. For $q\ge2$, let $d=\lceil\log_2 q\rceil$, $\nu=\eta/(2q)$, and $G_\nu=J_{\nu/2}\circ P_{\nu/2}$ on $[0,1]^2$, where $J_{\nu/2}$ is defined in \eqref{eq:ga_range}. Append $2^d-q$ ones and apply $G_\nu$ to each pair at each level (Figure~\ref{fig:ga_product_tree}). Each gate maps into $[0,1]$ by \eqref{eq:ga_range} and has error at most $\nu$. Since $|xy-x'y'|\le |x-x'|+|y-y'|$ on this box, the maximum
error $e_j$ after level $j$ satisfies
\[
 e_0=0,\qquad e_{j+1}\le 2e_j+\nu,\qquad
 e_d\le(2^d-1)\nu\le\eta .
\]
The tree has $2^d-1$ width-four gates. Composing adjacent affine maps gives $\kappa=O_\varphi(\nu^{-2})$.
\end{proof}

\begin{lemma}[ReLU]\label{lem:ga_relu}
There is a network $R_\eta:[-1,1]\to[0,1]$ with
$\sup_{|t|\le1}|R_\eta(t)-\operatorname{ReLU}(t)|\le\eta$,
$L,p,K=O_\varphi(1)$ and $\kappa\le C_\varphi\eta^{-C_\varphi}$.
\end{lemma}
\begin{proof}
For any $A>0$, set $G_A(0)=0$ and $G_A(t)=t g(At)$ for $t\ne0$. Here $g$ is defined in Assumption~\ref{ass:ga_activation}. Since $\operatorname{ReLU}(t)=tH(t)=tH(At)$,
\[
 |G_A(t)-\operatorname{ReLU}(t)|\le C_\varphi |t|\min\{1,|At|^{-1}\}\le C_\varphi/A \qquad(t\ne0).
\]
Choose $A=\max\{1,4C_\varphi/\eta\}$, $\nu=\eta/[4(2+C_\varphi)]$, and $D=2+C_\varphi$ in Lemma~\ref{lem:ga_product}. Put
$I_\nu(t)=P_\nu(t,1)$ and define
\[
 Z(t)=
 \begin{cases}
 P_\nu\bigl(I_\nu(t),b_0+b_1\varphi(At)\bigr),
    & g(t)=b_0+b_1\varphi(t),\\[2pt]
 b_1\bigl(\varphi(At)-\varphi(0)\bigr)/A,
    & g(t)=b_1\bigl(\varphi(t)-\varphi(0)\bigr)/t .
 \end{cases}
\]
In the first case $|I_\nu(t)|\le2$, $|g(At)|\le1+C_\varphi$, and
$|Z-G_A|\le\nu+|g(At)|\nu$. In the second case $Z=G_A$.
Consequently $\sup_{|t|\le1}|Z(t)-\operatorname{ReLU}(t)|\le\eta/2$, and
$R_\eta:=J_{\eta/2}\circ Z$ satisfies the claim by \eqref{eq:ga_range}.
The construction has at most two hidden layers and $A,\nu^{-1}=O_\varphi(\eta^{-1})$.
\end{proof}

\begin{lemma}[Truncated powers]\label{lem:ga_power}
For each fixed integer $j\ge1$ there is a network
$T_{j,\eta}:[-1,1]\to[0,1]$ with
$\sup_{|t|\le1}|T_{j,\eta}(t)-(\operatorname{ReLU}(t))^j|\le\eta$,
$L,p,K=O_{\varphi,j}(1)$ and $\kappa\le C_{\varphi,j}\eta^{-C_{\varphi,j}}$.
\end{lemma}
\begin{proof}
With $e=\eta/(2j)$, apply Lemmas~\ref{lem:ga_product} and~\ref{lem:ga_relu}:
\[
 T_{j,\eta}(t):=\Pi_{j,\eta/2}\bigl(R_e(t),\ldots,R_e(t)\bigr),\qquad
 |T_{j,\eta}(t)-(\operatorname{ReLU}(t))^j|
 \le\tfrac\eta2+j|R_e(t)-\operatorname{ReLU}(t)|\le\eta ,
\]
where $|u^j-v^j|\le j|u-v|$ for $u,v\in[0,1]$.
\end{proof}

\begin{proof}[Proof of Lemma~\ref{lem:ga_atom}]
Set $j=k-1$, $D_\ell=2^\ell+2k$, $s=\eta/(4d)$ and
$\delta=\min\{1/2,sj!/(2^kD_\ell^j)\}$. Since $-k\le m_i\le2^\ell$,
$|2^\ell x_i-m_i-b|\le D_\ell$ for $0\le b\le k$ and $0\le x_i\le1$.
By \eqref{eq:defSn} and Lemma~\ref{lem:ga_power},
\begin{align*}
 &\widehat S_i(x_i)
 :=\frac{D_\ell^j}{j!}\sum_{b=0}^k(-1)^b\binom{k}{b}
     T_{j,\delta}\!\left(\frac{2^\ell x_i-m_i-b}{D_\ell}\right),\\
 &\sup_{x_i\in[0,1]}|\widehat S_i(x_i)-S_k(2^\ell x_i-m_i)|
 \le\frac{2^kD_\ell^j}{j!}\delta\le s .
\end{align*}
Put $V_i=J_s\circ\widehat S_i$. By \eqref{eq:ga_range}, $0\le V_i\le1$
and each factor has error at most $2s$. Lemma~\ref{lem:ga_product} and
Definition~\ref{def_B_lm_notation} give
\[
 q_{\mathbf m}(\mathbf x):=\Pi_{d,\eta/2}\bigl(V_1(x_1),\ldots,V_d(x_d)\bigr),
 \qquad |q_{\mathbf m}(\mathbf x)-B_{\ell,\mathbf m}(\mathbf x)|
 \le\tfrac\eta2+2ds=\eta .
\]
For fixed $d,k$, the number of modules is bounded and
$\delta^{-1}\le C_{d,k}D_\ell^j/\eta$. The parameter bounds in the preceding
lemmas therefore give $\kappa\le C(2^\ell/\eta)^C$ after affine composition.
\end{proof}

\subsection{Proof of Lemma~\ref{lem:mol_lipschitz_entropy}}
\label{app:proof_ga_entropy}
\begin{proof}
Following the parameter discretization in \cite[Lemma~17]{liu2026neural},
fix a set of $K$ positions containing all nonzero parameters.
For $\rho>0$, partition the range $[-\bar\kappa,\bar\kappa]$ of
each selected parameter into $\lceil 2/\rho\rceil$ equal intervals.
Two parameter choices in the same cell therefore differ by at most
$\rho\bar\kappa$ in that coordinate.

Consider the corresponding type-$j$ factors $f_j$ and $\widetilde f_j$.
For $\|h\|_\infty\le U$ with $U\ge1$, each affine layer satisfies
\[
 \|Wh+b\|_\infty\le a_j U,
 \qquad
 \|(W-\widetilde W)h+(b-\widetilde b)\|_\infty
 \le \rho a_j U .
\]
Since $\varphi(0)=0$, each hidden activation increases the bound by
at most a factor $\Lambda$. There are $L_j$ affine layers and
$L_j-1$ hidden activations, so
\[
 \|f_j\|_\infty,\ \|\widetilde f_j\|_\infty\le B_j .
\]

Replace the affine layers of $f_j$ by those of $\widetilde f_j$
one at a time. Replacing layer $\ell$ changes the final output
by at most
\[
 \underbrace{\max\{1,R_j\}(\Lambda a_j)^{\ell-1}}_{
     \text{input bound at layer }\ell}
 \cdot \rho a_j \cdot
 \underbrace{(\Lambda a_j)^{L_j-\ell}}_{
     \text{propagation to the output}}
 =\rho B_j .
\]
Summing over the $L_j$ replacements gives
\[
 \|f_j-\widetilde f_j\|_\infty\le L_j\rho B_j .
\]

Now consider one summand $c\prod_{j\in\mathcal J}f_j$ in
\eqref{eq:main_architecture}. Replacing the coefficient and then
each factor in turn gives
\[
 \left\|c\prod_j f_j-\widetilde c\prod_j\widetilde f_j\right\|_\infty
 \le
 \rho\bar\kappa_c\prod_j B_j
 +\bar\kappa_c\sum_j(L_j\rho B_j)\prod_{k\ne j}B_k .
\]
Summing over all $T$ terms yields
$\|F_\theta-F_{\widetilde\theta}\|_\infty\le C_\Lambda\rho$.

Take $\rho=\eta/C_\Lambda$. One admissible network from each occupied
cell gives an $\eta$-cover. Counting the choices of parameter positions
and the cells on each such set gives
\[
 \mathcal N(\eta,\cF_M^\varphi,\|\cdot\|_\infty)
 \le \binom PK\lceil 2/\rho\rceil^K
 \le \left[
       \frac{eP}{K}\left(1+\frac{2C_\Lambda}{\eta}\right)
     \right]^K .
 \qedhere
\]
\end{proof}

	\section{Conclusion}
	\label{sec:conclusion}

	We analyzed multi-input neural operators that combine local B-spline
	quasi-interpolation with tensor-product fusion. The largest
	dimension-to-smoothness ratio $\alpha_*=\max_i d_i/s_i$ among the inputs
	determines the leading exponents in our bounds on network size and
	generalization error. ReLU and a broader class of activations, including
	$\tanh$ and GELU, yield the same order of parameter complexity and the
	same expected squared $L^2$ error bound of
	$O((\log\log n_1/\log n_1)^{2/\alpha_*})$. Under hierarchical sampling,
	$n_1$ counts independent outer samples, while all $n$ observations
	contribute to averaging out measurement noise.

	The number of coefficients in the tensor-product representation can
	grow rapidly with the number of modalities. A natural direction for
	future work is to investigate how dependencies among modalities can
	reduce the network size required for a given approximation accuracy.

	\section*{Declaration of AI use}
	The authors developed the research ideas and mathematical proofs.
	They used ChatGPT to help organize the manuscript, draft and revise
	text, search the literature, prepare figures, and check proofs.
	The authors take responsibility for the content of the manuscript.

	\bibliographystyle{plain}
	\bibliography{references}
	
\end{document}